%% file: main.tex
\RequirePackage{fix-cm}
\documentclass{article}

\PassOptionsToPackage{compress, numbers}{natbib}

 \usepackage[eandd, final]{neurips_2026}

\usepackage[utf8]{inputenc} % allow utf-8 input
\usepackage[T1]{fontenc}    % use 8-bit T1 fonts
\usepackage{hyperref}       % hyperlinks
\usepackage{url}            % simple URL typesetting
\usepackage{booktabs}       % professional-quality tables
\usepackage{amsfonts}       % blackboard math symbols
\usepackage{nicefrac}       % compact symbols for 1/2, etc.
\usepackage{microtype}      % microtypography
\usepackage{xcolor}         % colors
\usepackage{graphicx}
\usepackage{subcaption}
\usepackage{array}
\usepackage{enumitem}
\usepackage{amsmath}
\usepackage{titletoc}
\usepackage{tcolorbox}
\usepackage{tikz}
\usepackage{multirow}

\definecolor{linkblue}{RGB}{0, 51, 153}
\hypersetup{
    colorlinks=true,
    linkcolor=linkblue,
    citecolor=linkblue,
    urlcolor=linkblue
}

\usetikzlibrary{arrows.meta,positioning,shapes.geometric,calc,backgrounds,shapes.misc}
\usepackage{pdflscape}
\usepackage{pgfplots}
\usepgfplotslibrary{groupplots}
\pgfplotsset{compat=1.18}

\tcbuselibrary{skins,breakable}
\newtcolorbox{compactquotes}{
    colback=black!3,
    colframe=black!15,
    boxrule=0.3pt,
    arc=1pt,
    left=6pt, right=6pt,
    top=4pt, bottom=4pt,
    before skip=4pt, after skip=4pt
}

\newcommand{\eparagraph}[1]{\textbf{#1}}

\title{AI Construct Lexis: A Network of Constructs and Measurement Instruments Used in AI Evaluation}

\author{%
\textbf{Olawale Salaudeen\textsuperscript{1}\thanks{Corresponding author: \texttt{olawale@illinois.edu}. This work was primarily conducted while OS was a Fellow in Residence at Schmidt Sciences and a Postdoctoral Researcher at the Massachusetts Institute of Technology.}~, Florian E. Dorner\textsuperscript{2,3}\thanks{Equal contribution. Authors listed in alphabetical order by last name.}~, Tom S\"uhr\textsuperscript{2}\footnotemark[2]~, Sang Truong\textsuperscript{4}\footnotemark[2]~, Haoran Zhang\textsuperscript{5}\footnotemark[2]} \\
\\
\textbf{Patrick G. Bissett\textsuperscript{4}, James Fox\textsuperscript{6}, Marzyeh Ghassemi\textsuperscript{5}, Tom Hartvigsen\textsuperscript{7}, Peter Hase\textsuperscript{4,6},}\\
\textbf{Augustin Kelava\textsuperscript{8}, Suhas Mahesh\textsuperscript{6}, Margaret Mitchell\textsuperscript{9}, Jamelle Watson-Daniels\textsuperscript{10}}\\
\\
\textbf{Sanmi Koyejo\textsuperscript{4}, Angelina Wang\textsuperscript{11}}\\
\\
\textsuperscript{1}University of Illinois Urbana-Champaign \enspace
\textsuperscript{2}Max Planck Institute for Intelligent Systems \\
\textsuperscript{3}ETH Z\"urich \enspace
\textsuperscript{4}Stanford University \enspace
\textsuperscript{5}Massachusetts Institute of Technology \\
\textsuperscript{6}Schmidt Sciences \enspace
\textsuperscript{7}University of Virginia \enspace
\textsuperscript{8}University of T\"ubingen \\
\textsuperscript{9}Hugging Face \enspace
\textsuperscript{10}Meta AI (FAIR) \enspace
\textsuperscript{11}Cornell Tech
}

\begin{document}
\maketitle

\begin{abstract}
Thousands of benchmarks are used to evaluate AI systems and support consequential claims about capabilities and risks. Yet these capabilities and risks are often constructs (i.e., abstract concepts inferred from observable evidence), rather than well-specified criteria (i.e., explicit standards against which behavior and performance can be assessed). The validity of such claims relies on assumptions about relationships among constructs, their behavioral indicators, and their measurement instruments. However, these assumptions remain largely implicit in AI evaluation.

Consequently, we introduce AI Construct Lexis, a versioned, interactive network that organizes definitions and over 5,800 relationships among 977 constructs, 830 behavioral indicators, and 1,694 measurement instruments, as claimed in over 8,000 published papers on large language models. The Lexis also summarizes agreements and disagreements in current practice. It provides tools to examine what instruments are claimed to measure, compare their overlap and specificity, check whether proposed construct–instrument relationships appear in the literature, and derive hypotheses for confirmatory analysis. By making the field's assumptions explicit, the Lexis enables benchmark developers to compare what their instruments are claimed to measure against existing instruments and construct definitions, researchers to empirically test measurement hypotheses, and decision-makers to scrutinize claims about AI capabilities and risks. It is a critical resource for a more rigorous and cumulative science of AI evaluation. Links to~\href{https://aiconstructlexis.github.io/}{\bf Lexis} and  \href{https://github.com/aiconstructlexis/aiconstructlexis.github.io}{\bf Code.}
\end{abstract}

\input{content/01_Introduction}
\input{content/02_AIConstructLexis}

\input{content/03_Validation}
\input{content/04_Discussion_Conclusion}

\bibliographystyle{unsrt}
\bibliography{main}

\newpage
\appendix
\startcontents[appendix]

\begin{center}
    \large\bfseries Appendix Contents
\end{center}
\vspace{-0.5em}
\printcontents[appendix]{}{1}{}

\input{content/99a_Appendix}

% \newpage
% \input{checklist.tex}

\end{document}

%% file: content/01_Introduction.tex
\section{Introduction}
\begin{figure}[t]
  \centering
  \begin{subfigure}[t]{0.49\linewidth}
    \centering
    \input{figures/aiconstruct_lexis_website_graph}
    \caption{\texttt{Commonsense reasoning} subgraph.}
    \label{fig:lexis_subgraph}
  \end{subfigure}\hfill
  \begin{subfigure}[t]{0.49\linewidth}
    \centering
    \input{figures/aiconstruct_lexis_website_entry}
    \caption{\texttt{Commonsense reasoning} information page.}
    \label{fig:lexis_entry}
  \end{subfigure}
  \caption{Two example views of the \textbf{AI Construct Lexis interactive interface}, illustrated with the construct \texttt{commonsense reasoning}: (left) a subgraph connecting constructs, behavioral indicators, and measurement instruments; and (right) the information available for a construct, including a synthesized state-of-the-field summary, agreements and disagreements, and supporting papers.}
  \label{fig:website_figure}
\end{figure}
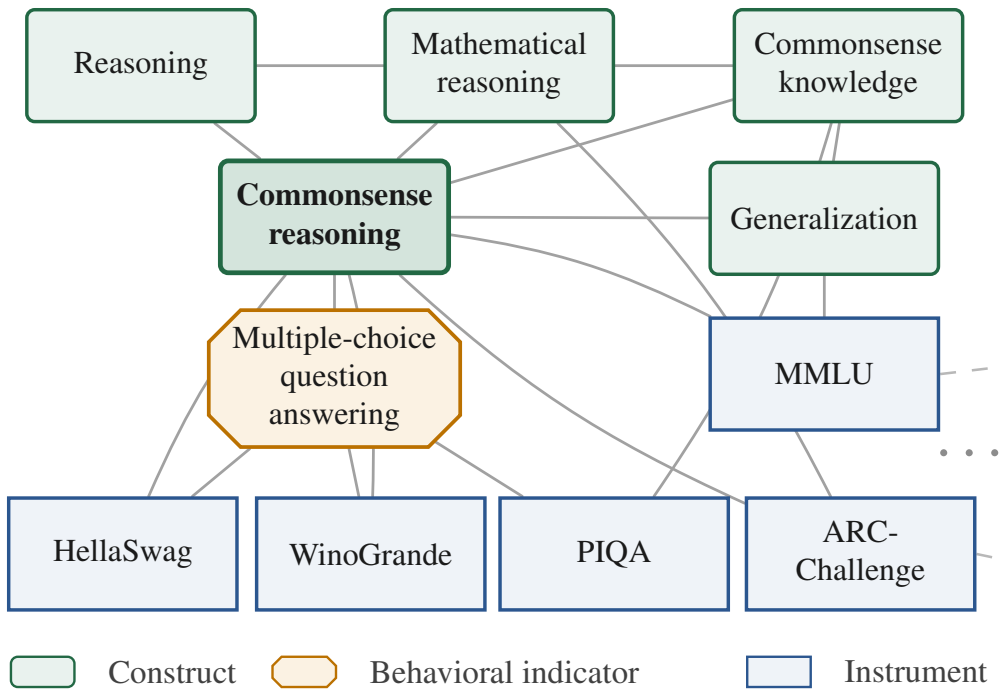
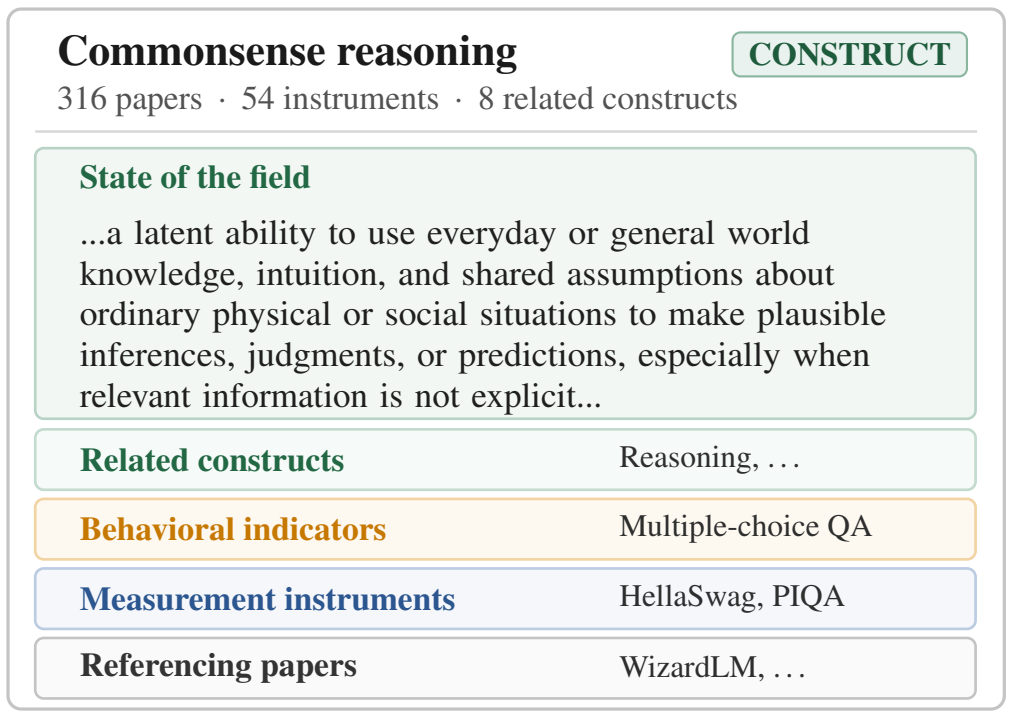

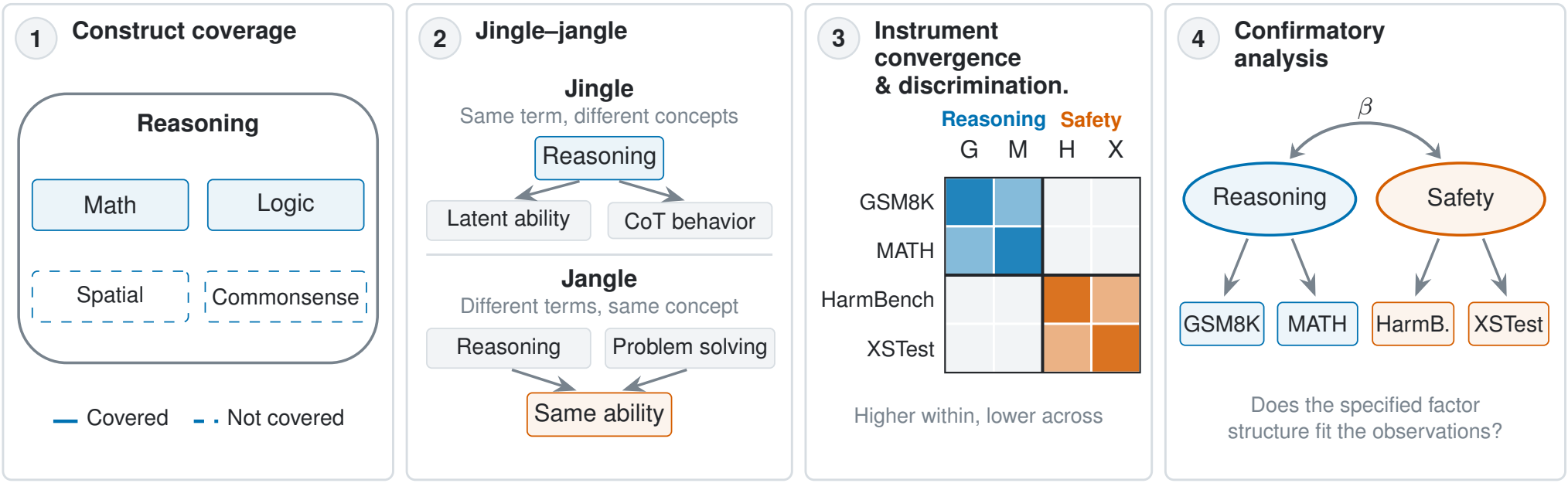
\begin{figure}[t]
    \centering
    \resizebox{\textwidth}{!}{%
        \input{figures/lexis_usage}
    }
    \caption{\textbf{Ways to use the Lexis.} The Lexis supports (1) assessment of construct coverage, (2) identification of jingle-jangle fallacies, (3) instrument convergence and discrimination, (4) confirmatory analysis of hypothesized relationships between constructs and measurement instruments, etc. }
    \label{fig:lexis-uses}
\end{figure}

Large Language Models (LLMs) are described as having various attributes; for instance, the ability to reason~\citep{liu2024agentbench, liu2025deliberation, bonatti2025windows}, or being (un)safe and (un)biased~\citep{weidinger2022taxonomy, ren2024safetywashing, zhang-etal-2024-safetybench, nadeem-etal-2021-stereoset}. However, the literature often characterizes and assesses these properties in substantially different ways. Consider reasoning ability, which has been characterized as multi-step mathematical problem solving~\citep{cobbe2021training}; reasoning about object dependencies in interactive environments~\citep{wu2024smartplay}; solving novel problems without relying on prior knowledge, often termed fluid intelligence~\citep{wu-etal-2025-understanding}; answering expert-level scientific questions requiring specialized domain knowledge~\citep{rein2023gpqa}; and more. Whether these reflect the same underlying ability, related abilities, or distinct abilities is not resolved by their common association with reasoning. Across these definitions of reasoning, benchmarks, which are currently the primary measurement instruments, also vary widely: from grade-school math word problems (GSM8K~\citep{cobbe2021training}) to graduate-level science questions (GPQA~\citep{rein2023gpqa}) to broad exam-style reasoning across academic domains (MMLU~\citep{hendrycks2020measuring}). Furthermore, relationships between the different constructs are also disputed: recent work has called into question the relationship between constructs like reasoning and other constructs that are often conceptualized as distinct, such as safety and bias~\citep{ren2024safetywashing, desai2026what}. We are left with many open questions. {Do each of these benchmarks actually measure reasoning ability, and if so, do they measure the same components of the construct? What other constructs do they measure in addition to or instead of reasoning ability?} {Furthermore, is there even a stable, identifiable attribute of reasoning ability that actually matches how the AI field broadly defines, operationalizes, and measures it, as well as the behaviors and tasks the field assumes capture it?} AI evaluation presupposes answers to each of these questions without validation and, consequently, derives potentially invalid claims~\citep{salaudeen2025measurement, allen2001introduction} about constructs like reasoning from their assumed behavioral indicators\footnote{Behavioral Indicators are observable behaviors or tasks used as evidence of a construct. For instance, multiple-choice question answering is a behavioral indicator while MMLU is a measurement instrument.} and operationalized measurement instruments\footnote{A measurement instrument is any tool or procedure used to elicit and score evidence about a construct; in LLM evaluation, this includes classes of measurement instruments such as benchmarks, user studies, human evaluations, LLM-as-a-judge, etc.}~\cite{messick1995validity, meehl1967theory, cronbach1955construct, borsboom2003theoretical, borsboom2004concept}.

This reasoning ability example illustrates a broader pathology in LLM evaluation. Evaluation claims prematurely move from observed scores from a measurement instrument (e.g., performance on benchmarks) to claims about constructs (i.e., abstract concepts), such as \emph{reasoning ability, alignment, robustness, fairness, safety, etc}. However, a score establishes observations under the instrument's conditions; it does not, by itself, establish that the instrument measures the intended construct or that a broader construct claim is warranted; making this inferential leap is non-trivial~\citep{salaudeen2025measurement, wallach2025position, reuel2024betterbench, bean2025measuring, eignor2013standards, salaudeen2025evaluating}.

Such interpretations require a theory of how the construct is defined, what behavioral indicators express it (e.g., multiple-choice question-answering), which measurement instruments operationalize those indicators, and what evidence supports those links. As Cronbach and Meehl (1955) argued~\citep{cronbach1955construct}:

\begin{compactquotes}
\emph{``To validate a claim that a test measures a construct, a nomological net surrounding the concept must exist;''}

\vspace{3pt}
\emph{``We shall refer to the interlocking system of laws which constitute a theory as a \textbf{nomological network};''}

\vspace{3pt}
\emph{``Construct validation is possible only when some of the statements in the network lead to predicted relations among observables.''}
\end{compactquotes}

One consequence of not specifying the structure of this network for LLMs explicitly is a known pathology in psychology termed \emph{the jingle-jangle fallacy}~\citep{thorndike1904theory, kelley1927interpretation}: \emph{jingle} occurs when the same term is used to refer to different constructs, while \emph{jangle} occurs when different terms refer to the same or substantially overlapping constructs. {{Resolving the jingle-jangle fallacy} in AI evaluation is critical for assessing whether state-of-the-art measurement instruments, including benchmarks, support meaningful scientific and decision-making claims. Without such a network, we risk merely propagating constructs that make systems appear comparable, reliable, or safe without evidence that these constructs exist as theorized, are appropriately conceptualized, or are validly measured.}

Consequently, we introduce the \textbf{AI Construct Lexis}, a network of  977 distinct constructs, 1,694 measurement instruments, 830 behavioral indicators, and over 5,800 relationships between them. The Lexis is automatically extracted from published work on LLMs\footnote{We focus on LLMs because they are central to current AI research and increasingly serve as the foundation for broader AI systems. We leave a more rigorous integration of distinct claims about agentic systems to future iterations of the Lexis.} from top machine learning and natural language venues. The Lexis provides a structured view of how constructs and measurement instruments in AI evaluation are conceptualized in practice, including points of agreement and disagreement (Figure~\ref{fig:website_figure}). It enables systematic comparison of measurement instrument convergence and divergence, identification of construct mismatch, and the formulation of testable hypotheses about what latent factors existing measurement instruments measure (Figure~\ref{fig:lexis-uses}). More broadly, it provides a foundation for a more rigorous, interpretable, and cumulative science of AI evaluation.

\subsection{Contributions}
\eparagraph{The AI Construct Lexis.} We release the Lexis as an open-source community resource that represents the implicit assumptions around constructs, measurement instruments, and behavioral indicators of current AI evaluation practice; Section~\ref{sec:methodology}.

\eparagraph{Methodology and Validation.} We develop and validate, with human experts, a multi-stage LLM pipeline for extracting, organizing, and synthesizing constructs and relationships from the literature, with auditable links from each element in the network to supporting evidence in source papers; Section~\ref{sec:quality_control}. The code for the pipeline is also open-sourced.

\eparagraph{Demonstrate Analyses Enabled by the Lexis.} We demonstrate how the Lexis supports systematic analysis of evaluation practice, including identifying inconsistencies in how constructs are defined and measured, examining temporal shifts, and empirically testing relationships assumed in the literature; Section~\ref{sec:use-cases}. For instance, using the Lexis, we find substantial turnover in measurement instruments associated with constructs such as factuality, reasoning, and mathematical reasoning between ICLR 2024 and 2025. We also identify and empirically test literature-implied relationships: we find that a confirmatory model assuming the hierarchy of reasoning, mathematical reasoning, and arithmetic reasoning in the literature does not best fit observed performance on benchmarks such as GSM8K, MATH, and MMLU, while factors assumed to be safety and harmlessness are nearly indistinguishable given their respective measurement instruments in the literature.

% \eparagraph{A Research Agenda.} We outline a research agenda for moving from the literature-derived Lexis to a scientifically grounded ontology and empirically validated nomological network; Section~\ref{sec:discussion} and Appendix~\ref{app:scientific_basis}.

We would be remiss not to foreground some \textbf{limitations} that should inform appropriate use: the Lexis is descriptive, not prescriptive; it documents how the literature defines and relates constructs without aiming to privilege any particular definition or asserting its validity. Nor is it, strictly speaking, a formal ontology or nomological network; that is, it does not establish the existence of the represented constructs or the validity of their relationships. Rather, it provides a basis for developing and empirically validating theories that inform potential ontologies and nomological networks. Additionally, given the noisiness of the extraction and subjective nature of design decisions, the Lexis should be viewed as an approximate, rather than an exact account of the field. A broader discussion on limitations is provided in Section~\ref{sec:discussion}.

\section{Background and Related Work}
The Lexis is inspired by the \href{https://www.cognitiveatlas.org/}{Cognitive Atlas}~\citep{poldrack2011cognitive}, a knowledge base that links latent psychological constructs for humans to their measurement instruments. Many of the challenges in evaluating LLMs parallel those in measuring human psychological constructs. Importantly, the Cognitive Atlas has enabled integrative analyses, such as linking neuroimaging data and neuroreceptor maps to cognitive processes~\citep{menuet2022comprehensive, hansen2022mapping}, illustrating the Lexis' potential value. More recently, the popularity of LLMs has renewed interest in surveying and synthesizing construct usage at scale, using computational methods to map construct structure across the literature~\citep{larsen2025aligns}.

By making explicit how constructs are claimed to relate to other constructs, behavioral indicators, and measurement instruments, the Lexis provides a starting point for formulating falsifiable hypotheses~\citep{meehl1978theoretical,meehl1967theory}: for example, if two measurement instruments are taken to operationalize the same construct, observations should exhibit some degree of convergence across them. {When such relationships fail, e.g., no correlation between measurement instruments of the same construct~\citep{qian2026benchmark,ren2024safetywashing, desai2026what}, the field must decide whether to revise the instruments, the construct, or the assumed links among them.} The Lexis makes these choices explicit. When literature-claimed relationships fail to fit real data, it pushes us to revise our understanding of the construct within our nomological network~\citep{lakatos1978methodology,meehl1990appraising}.

Unlike benchmark catalogs and leaderboards, which primarily organize tasks, datasets, models, scores, and evaluation protocols~\citep{paperswithcode, open-llm-leaderboard, liang2023holistic, srivastava2023beyond, eval-harness, biderman2024lessons, ghosh2025ailuminate, gebru2021datasheets, bender2018data, mitchell2019model, dehghani2021benchmark, aipatternbook}, important documentation frameworks such as datasheets, data statements, and model cards improve transparency about datasets and models~\citep{gebru2021datasheets, bender2018data, mitchell2019model}, or benchmark meta-analyses which reveal how benchmark selection and aggregation shape conclusions about progress~\citep{dehghani2021benchmark}, the AI Construct Lexis targets implicit measurement assumptions about the connections of measurement instrument scores to constructs and their behavioral indicators, and construct to construct. All efforts are essential, but previous ones do not necessarily elicit or represent the field's measurement assumptions at scale. The Lexis fills this complementary role.

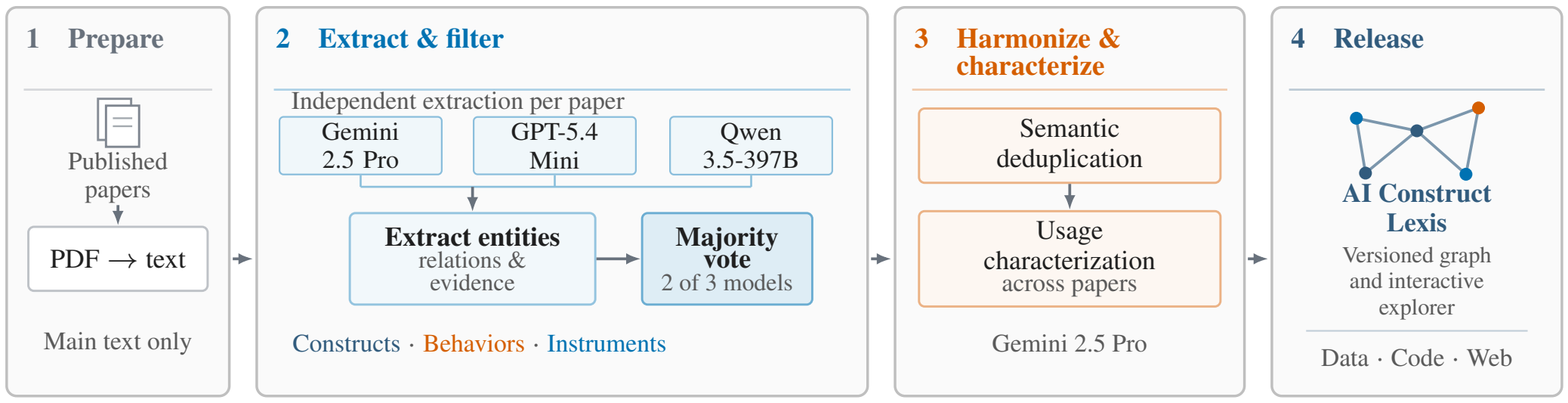
\begin{figure}[t]
    \centering
    % \includesvg[width=0.8\linewidth]{figures/pipeline_diagram_neurips.drawio.svg}
    \input{figures/pipeline}
    \caption{Multi-stage pipeline for constructing the Lexis. Papers are processed to extract constructs, behaviors, measurement instruments, and relationships, followed by semantic deduplication and network construction. Each entity and relationship is grounded in evidence from the source text, and entities are retained through multi-model majority voting, resulting in an auditable network.} 
    \label{fig:annotation_pipeline}
\end{figure}

\begin{figure}[t]
    \centering
    \begin{minipage}{0.60\textwidth}
        \centering
        \captionof{table}{Summary statistics of collected papers, including counts of constructs, behavioral indicators, and measurement instruments by venue, only including entities referenced more than once.}
        \label{tab:papers}
        \resizebox{\linewidth}{!}{\input{figures/papers_table}}
    \end{minipage}
    \hfill
    \begin{minipage}{0.36\textwidth}
        \centering
        % \includesvg[width=\linewidth]{figures/joint_growth}
        \input{figures/joint_growth}
        \captionof{figure}{Cumulative number of entities across proceedings.}
        \label{fig:joint_growth}
    \end{minipage}
\end{figure}

%% file: figures/aiconstruct_lexis_website_graph.tex
\definecolor{lexGreen}{HTML}{287A50}
\definecolor{lexOrange}{HTML}{DC8500}
\definecolor{lexBlue}{HTML}{3265A8}
\begin{tikzpicture}[x=1cm,y=1cm,
    every node/.style={font=\fontsize{6}{7.2}\selectfont,text=black!90},
    common/.style={minimum width=1.51cm,minimum height=.74cm,
        align=center,inner xsep=1.5pt,inner ysep=0pt},
    construct/.style={common,rectangle,rounded corners=1.5pt,
        draw=lexGreen!85!black,fill=lexGreen!10,line width=.65pt},
    focal/.style={construct,fill=lexGreen!20,line width=.9pt,font=\fontsize{6}{7.2}\selectfont\bfseries},
    indicator/.style={common,chamfered rectangle,
        chamfered rectangle corners={north west,north east,south west,south east},
        draw=lexOrange!85!black,
        fill=lexOrange!11,line width=.7pt},
    instrument/.style={common,rectangle,draw=lexBlue!85!black,
        fill=lexBlue!8,line width=.65pt},
    link/.style={draw=black!37,line width=.52pt,line cap=round},
    extra/.style={draw=black!28,dashed,line width=.48pt},
    legendtext/.style={font=\fontsize{6.2}{7.3}\selectfont,text=black!75,anchor=west},
    legendicon/.style={
        minimum width=.42cm,
        minimum height=.21cm,
        inner xsep=0pt,
        inner ysep=0pt,
        line width=.48pt
    },
    legendconstruct/.style={
        construct,legendicon,
        rounded corners=.45pt
    },
    legendindicator/.style={
        indicator,legendicon
    },
    legendinstrument/.style={
        instrument,legendicon
    }
]
\path[use as bounding box] (0,0) rectangle (6.68,4.75);

% Related constructs; same nominal node dimensions.
\node[construct] (r) at (.94,4.19) {Reasoning};
\node[construct] (m) at (3.31,4.19) {Mathematical\\reasoning};
\node[construct] (k) at (5.62,4.19) {Commonsense\\knowledge};
\node[focal] (c) at (2.22,3.19) {Commonsense\\reasoning};
\node[construct] (g) at (5.46,3.18) {Generalization};

% Behavioral indicator and instruments.
\node[indicator] (b) at (2.22,2.12) {Multiple-choice\\question\\answering};
\node[instrument] (u) at (5.46,2.15) {MMLU};
\node[instrument] (h) at (.82,.96) {HellaSwag};
\node[instrument] (w) at (2.46,.96) {WinoGrande};
\node[instrument] (p) at (4.07,.96) {PIQA};
\node[instrument] (a) at (5.70,.96) {ARC-\\Challenge};

% Network links: mostly straight, with subtle bends; all below the nodes.
\begin{scope}[on background layer]
  % Between constructs.
  \draw[link] (r) -- (m);
  \draw[link] (r) -- (c);
  \draw[link] (m) -- (c);
  \draw[link] (m) -- (k);
  \draw[link] (c) -- (k);
  \draw[link] (c) -- (g);
  \draw[link] (k) -- (g);
  % Construct / behavioral indicator.
  \draw[link] (c) -- (b);
  % Behavioral indicator / measurement instruments.
  \draw[link] (b) -- (h);
  \draw[link] (b) -- (w);
  \draw[link] (b) -- (p);
  % Every instrument also has a direct link to a construct.
  \draw[link] (c) to[bend right=8] (h);
  \draw[link] (c) to[bend left=8] (w);
  \draw[link] (k) to[bend left=9] (p);
  \draw[link] (m) to[bend left=9] (a);
  \draw[link] (c) to[bend right=9] (a);
  \draw[link] (g) -- (u);
  \draw[link] (c) to[bend left=9] (u);
  \draw[extra] (u.east) -- ++(.34,.04);
  \draw[extra] (a.east) -- ++(.19,-.04);
\end{scope}
\node[font=\large,text=black!45] at (6.45,1.63) {\textellipsis};

% Shape-and-color legend.
% Fixed geometry: 0.42cm wide, 0.20cm tall.
% Thin outlines and clearly visible corner treatments.
\begin{scope}[line width=.45pt]

    % Construct: rounded rectangle.
    \draw[
        draw=lexGreen!85!black,
        fill=lexGreen!10,
        rounded corners=1.3pt
    ] (.08,.08) rectangle (.50,.28);

    % Behavioral indicator: four chamfered corners.
    \path[
        draw=lexOrange!85!black,
        fill=lexOrange!11
    ]
        (1.87,.08) --
        (2.17,.08) --
        (2.23,.14) --
        (2.23,.22) --
        (2.17,.28) --
        (1.87,.28) --
        (1.81,.22) --
        (1.81,.14) -- cycle;

    % Instrument: square-cornered rectangle.
    \draw[
        draw=lexBlue!85!black,
        fill=lexBlue!8
    ] (4.95,.08) rectangle (5.37,.28);

\end{scope}

% Legend labels.
\node[legendtext] at (.60,.18) {Construct};
\node[legendtext] at (2.33,.18) {Behavioral indicator};
\node[legendtext] at (5.47,.18) {Instrument};
\end{tikzpicture}

%% file: figures/aiconstruct_lexis_website_entry.tex
\definecolor{lexGreen}{HTML}{287A50}
\definecolor{lexOrange}{HTML}{DC8500}
\definecolor{lexBlue}{HTML}{3265A8}
\begin{tikzpicture}[x=1cm,y=1cm,
    every node/.style={font=\fontsize{7}{8.5}\selectfont,text=black!90},
    field/.style={anchor=west,font=\fontsize{6.3}{7.5}\selectfont\bfseries},
    detail/.style={anchor=west,font=\fontsize{5.9}{7.2}\selectfont,text=black!82},
    panel/.style={rounded corners=1.6pt,line width=.5pt}
]
\path[use as bounding box] (0,0) rectangle (6.68,4.75);
\path[draw=black!23,fill=white,rounded corners=2.5pt,line width=.6pt]
  (.04,.06) rectangle (6.63,4.69);
% Title and metadata
\node[anchor=west,font=\fontsize{8.2}{9.6}\selectfont\bfseries]
  at (.24,4.39) {Commonsense reasoning};
\node[anchor=east,rounded corners=1.5pt,draw=lexGreen!55,fill=lexGreen!10,
  font=\fontsize{6.1}{7.2}\selectfont\bfseries,text=lexGreen!75!black,
  inner xsep=3pt,inner ysep=2pt] at (6.39,4.39) {CONSTRUCT};
\node[anchor=west,font=\fontsize{6.3}{7.5}\selectfont,text=black!68]
  at (.24,4.08) {316 papers\hspace{.45em}\textperiodcentered\hspace{.45em}54 instruments\hspace{.45em}\textperiodcentered\hspace{.45em}8 related constructs};
\draw[black!16,line width=.45pt] (.22,3.88)--(6.45,3.88);

% Text block sized for 5 wrapped lines at 6.6/7.7pt (serif body font).
\path[panel,draw=lexGreen!33,fill=lexGreen!6] (.22,1.98) rectangle (6.44,3.77);
\node[field,text=lexGreen!85!black] at (.39,3.58) {State of the field};
\node[anchor=north west,text width=5.86cm,align=left,
  font=\fontsize{6.6}{7.7}\selectfont,text=black!88,execute at begin node={\hyphenpenalty=10000\relax}] at (.39,3.42)
  {...a latent ability to use everyday or general world knowledge, intuition, and shared assumptions about ordinary physical or social situations to make plausible inferences, judgments, or predictions, especially when relevant information is not explicit...};

% Four linked types of information: .40cm rows, .06cm gaps.
\path[panel,draw=lexGreen!28,fill=lexGreen!4] (.22,1.51) rectangle (6.44,1.91);
\node[field,text=lexGreen!85!black] at (.39,1.71) {Related constructs};
\node[detail] at (3.96,1.71) {Reasoning, \textellipsis};

\path[panel,draw=lexOrange!36,fill=lexOrange!6] (.22,1.05) rectangle (6.44,1.45);
\node[field,text=lexOrange!90!black] at (.39,1.25) {Behavioral indicators};
\node[detail] at (3.96,1.25) {Multiple-choice QA};

\path[panel,draw=lexBlue!33,fill=lexBlue!5] (.22,.59) rectangle (6.44,.99);
\node[field,text=lexBlue!85!black] at (.39,.79) {Measurement instruments};
\node[detail] at (3.96,.79) {HellaSwag, PIQA};

\path[panel,draw=black!23,fill=black!2] (.22,.13) rectangle (6.44,.53);
\node[field,text=black!80] at (.39,.33) {Referencing papers};
\node[detail] at (3.96,.33) {WizardLM, \textellipsis};
\end{tikzpicture}

%% file: figures/lexis_usage.tex
\definecolor{NBlue}{HTML}{0072B2}
\definecolor{NOrange}{HTML}{D55E00}
\definecolor{NInk}{HTML}{23262A}
\definecolor{NGray}{HTML}{78838D}
\definecolor{NBorder}{HTML}{D7DDE2}
\definecolor{NLight}{HTML}{F2F4F6}

\begin{tikzpicture}[
  x=1cm,y=1cm, >={Stealth[length=4.1pt,width=5.1pt]},
  every node/.style={font=\sffamily\scriptsize,text=NInk,inner sep=0pt},
  panel/.style={draw=NBorder,fill=white,line width=.65pt,rounded corners=2.5pt},
  instr/.style={draw=NBorder,fill=NLight,rounded corners=1.5pt,
                font=\sffamily\scriptsize,inner xsep=2pt,inner ysep=3pt,align=center},
  compact/.style={instr,font=\sffamily\fontsize{6.4}{7.5}\selectfont,
                  inner xsep=2pt,inner ysep=2.8pt},
  factor/.style={ellipse,draw=NBlue,fill=NBlue!7,line width=.8pt,
                 font=\sffamily\scriptsize,inner xsep=1pt,inner ysep=4pt,
                 minimum width=1.72cm,minimum height=.74cm},
  arr/.style={-Stealth,draw=NGray,line width=.78pt,shorten >=1.6pt,shorten <=1pt},
  numeral/.style={circle,fill=NLight,text=NInk,draw=NBorder,line width=.55pt,
                  minimum size=.42cm,inner sep=0pt,font=\sffamily\bfseries\scriptsize},
  heading/.style={anchor=north west,align=left,font=\sffamily\bfseries\scriptsize},
  note/.style={font=\sffamily\fontsize{6.1}{7.6}\selectfont,text=NGray,align=center}
]
% -------------------------------------------------------------------
% 1. Construct coverage, panel width 4.00cm (midline x=2.00).
% -------------------------------------------------------------------
\begin{scope}[shift={(0,0)}]
  \draw[panel] (0,0) rectangle (4.00,4.88);
  \node[numeral] at (.34,4.53) {1};
  \node[heading] at (.70,4.71) {Construct coverage};

  \draw[draw=NGray,line width=.8pt,rounded corners=14pt]
      (.16,1.20) rectangle (3.84,3.96);
  \node[font=\sffamily\scriptsize\bfseries,fill=white,
        inner xsep=3pt,inner ysep=1pt] at (2.00,3.64) {Reasoning};

  \node[instr,draw=NBlue,fill=NBlue!8,minimum width=1.60cm,
        minimum height=.52cm] at (1.10,2.82) {Math};
  \node[instr,draw=NBlue,fill=NBlue!8,minimum width=1.60cm,
        minimum height=.52cm] at (2.90,2.82) {Logic};
  \node[compact,draw=NBlue,dashed,fill=white,
        minimum width=1.60cm,minimum height=.52cm] at (1.10,1.88) {Spatial};
  \node[compact,draw=NBlue,dashed,fill=white,
        minimum width=1.60cm,minimum height=.52cm] at (2.90,1.88) {Commonsense};

  \node[font=\sffamily\fontsize{6.4}{7.5}\selectfont,inner sep=0pt]
      at (2.00,.64) {%
      \tikz[baseline=-.35ex]{\draw[NBlue,line width=1pt] (0,0)--(.25,0);}%
      \hspace{.075cm}Covered\hspace{.24cm}%
      \tikz[baseline=-.35ex]{\draw[NBlue,dashed,line width=1pt] (0,0)--(.25,0);}%
      \hspace{.075cm}Not covered};
\end{scope}

% -------------------------------------------------------------------
% 2. Jingle--jangle, panel width 3.95cm (midline x=1.975).
% -------------------------------------------------------------------
\begin{scope}[shift={(4.14,0)}]
  \draw[panel] (0,0) rectangle (3.95,4.88);
  \node[numeral] at (.34,4.53) {2};
  \node[heading] at (.70,4.71) {Jingle--jangle};

  \node[font=\sffamily\scriptsize\bfseries] at (1.975,3.99) {Jingle};
  \node[note] at (1.975,3.72) {Same term, different concepts};
  \node[instr,draw=NBlue,fill=NBlue!8,minimum width=1.30cm]
      (jterm) at (1.975,3.30) {Reasoning};
  \node[compact,minimum width=1.68cm] (jone) at (1.045,2.66) {Latent ability};
  \node[compact,minimum width=1.68cm] (jtwo) at (2.905,2.66) {CoT behavior};
  \draw[arr] ([xshift=-.17cm]jterm.south) -- (jone.north);
  \draw[arr] ([xshift=.17cm]jterm.south) -- (jtwo.north);

  \draw[NBorder,line width=.65pt] (.20,2.31)--(3.75,2.31);

  \node[font=\sffamily\scriptsize\bfseries] at (1.975,2.04) {Jangle};
  \node[note] at (1.975,1.77) {Different terms, same concept};
  \node[compact,minimum width=1.68cm] (tone) at (1.045,1.35) {Reasoning};
  \node[compact,minimum width=1.68cm] (ttwo) at (2.905,1.35) {Problem solving};
  \node[instr,draw=NOrange,fill=NOrange!7,minimum width=1.48cm]
      (ref) at (1.975,.67) {Same ability};
  \draw[arr] (tone.south) -- ([xshift=-.18cm]ref.north);
  \draw[arr] (ttwo.south) -- ([xshift=.18cm]ref.north);
\end{scope}

% -------------------------------------------------------------------
% 3. Convergent & discriminant validity, panel width 3.55cm (midline 1.775).
% -------------------------------------------------------------------
\begin{scope}[shift={(8.23,0)}]
  \draw[panel] (0,0) rectangle (3.55,4.88);
  \node[numeral] at (.34,4.53) {3};
  \node[heading] at (.70,4.71) {Instrument \\convergence \\ \& discrimination.};

  \def\cs{.50}
  \def\mx{1.43}
  \def\my{3.10}
  \node[font=\sffamily\fontsize{6}{7.5}\selectfont\bfseries,text=NBlue]
      at ({\mx+\cs},3.68) {Reasoning};
  \node[font=\sffamily\fontsize{6}{7.5}\selectfont\bfseries,text=NOrange]
      at ({\mx+3*\cs},3.68) {Safety};
  \foreach \t [count=\i from 0] in {G,M,H,X}{
    \node[font=\sffamily\scriptsize]
        at ({\mx+(\i+.5)*\cs},3.39) {\t};
  }
  \foreach \t [count=\i from 0] in {GSM8K,MATH,HarmBench,XSTest}{
    \node[anchor=east,font=\sffamily\fontsize{6.25}{7.5}\selectfont]
        at (1.33,{\my-(\i+.5)*\cs}) {\t};
  }
  \foreach \i in {0,...,3}{
    \foreach \j in {0,...,3}{
      \pgfmathtruncatemacro{\isdiag}{\i==\j}
      \pgfmathtruncatemacro{\iswithin}{(\i<2 && \j<2)||(\i>1 && \j>1)}
      \ifnum\isdiag=1
        \ifnum\i<2 \def\cellfill{NBlue!87}
        \else \def\cellfill{NOrange!87}\fi
      \else
        \ifnum\iswithin=1
          \ifnum\i<2 \def\cellfill{NBlue!48}
          \else \def\cellfill{NOrange!48}\fi
        \else \def\cellfill{NLight}\fi
      \fi
      \filldraw[fill=\cellfill,draw=white,line width=.65pt]
         ({\mx+\j*\cs},{\my-(\i+1)*\cs}) rectangle ++(\cs,\cs);
    }
  }
  \draw[NInk,line width=.50pt]
      (\mx,{\my-4*\cs}) rectangle ({\mx+4*\cs},\my);
  \draw[NInk,line width=.90pt]
      ({\mx+2*\cs},{\my-4*\cs}) -- ({\mx+2*\cs},\my);
  \draw[NInk,line width=.90pt]
      (\mx,{\my-2*\cs}) -- ({\mx+4*\cs},{\my-2*\cs});
  \node[note] at (1.775,.64) {Higher within, lower across};
\end{scope}

% -------------------------------------------------------------------
% 4. Confirmatory analysis, panel width 4.10cm (midline x=2.05).
% -------------------------------------------------------------------
\begin{scope}[shift={(11.92,0)}]
  \draw[panel] (0,0) rectangle (4.10,4.88);
  \node[numeral] at (.34,4.53) {4};
  \node[heading] at (.70,4.71) {Confirmatory\\analysis};

  \node[factor] (reason) at (1.07,2.88) {Reasoning};
  \node[factor,draw=NOrange,fill=NOrange!7] (safety) at (3.03,2.88) {Safety};
  \draw[<->,draw=NGray,line width=.90pt,shorten >=1.3pt,shorten <=1.3pt]
      (reason.65) to[out=50,in=130,looseness=1.05]
      node[pos=.50,above=1.5pt,font=\sffamily\scriptsize] {$\beta$}
      (safety.115);

  \node[compact,draw=NBlue,fill=NBlue!7,
        inner xsep=1pt,minimum width=.82cm,minimum height=.44cm]
      (g) at (.58,1.60) {GSM8K};
  \node[compact,draw=NBlue,fill=NBlue!7,
        inner xsep=1pt,minimum width=.82cm,minimum height=.44cm]
      (m) at (1.56,1.60) {MATH};
  \node[compact,draw=NOrange,fill=NOrange!7,
        inner xsep=1pt,minimum width=.82cm,minimum height=.44cm]
      (h) at (2.54,1.60) {HarmB.};
  \node[compact,draw=NOrange,fill=NOrange!7,
        inner xsep=1pt,minimum width=.82cm,minimum height=.44cm]
      (x) at (3.52,1.60) {XSTest};
  \draw[arr] (reason.240) -- (g.north);
  \draw[arr] (reason.300) -- (m.north);
  \draw[arr] (safety.240) -- (h.north);
  \draw[arr] (safety.300) -- (x.north);

  \node[note] at (2.05,.64)
      {Does the specified factor\\structure fit the observations?};
\end{scope}
\end{tikzpicture}

%% file: figures/pipeline.tex
\definecolor{lexGreen}{HTML}{315B7D} % Deep blue
\definecolor{lexRust}{HTML}{D55E00}  % Vermilion orange
\definecolor{lexBlue}{HTML}{0072B2}  % Scientific blue
\definecolor{lexSlate}{HTML}{68717C} % Neutral gray

\begin{tikzpicture}[
  x=1cm,y=1cm,
  >=Latex,
  every node/.style={font=\fontsize{6.7}{7.5}\selectfont,text=black!88},
  panel/.style={rounded corners=2.5pt,line width=.65pt,draw=black!25,fill=black!2},
  head/.style={font=\fontsize{7}{7.8}\selectfont\bfseries,
    anchor=north west,align=left,inner sep=0pt,outer sep=0pt},
  module/.style={draw=lexSlate!45,fill=white,rounded corners=1.4pt,
    line width=.55pt,inner xsep=3pt,inner ysep=2.5pt,align=center},
  chip/.style={draw=lexBlue!46,fill=lexBlue!6,rounded corners=1pt,
    line width=.42pt,minimum height=.43cm,align=center,
    inner xsep=2pt,inner ysep=1.5pt,font=\fontsize{6.3}{7}\selectfont},
  smalltext/.style={font=\fontsize{6.3}{7}\selectfont,text=black!65},
  flow/.style={-{Latex[length=1.3mm,width=1mm]},lexSlate,line width=.7pt},
  guide/.style={lexBlue!45,line width=.5pt},
  dot/.style={circle,draw=none,fill=lexGreen,inner sep=0pt,minimum size=3.2pt}
]

\path[panel] (0,0) rectangle (1.95,3.40);
\path[panel] (2.19,0) rectangle (7.54,3.40);
\path[panel] (7.78,0) rectangle (10.84,3.40);
\path[panel] (11.08,0) rectangle (13.62,3.40);

\node[head,text=lexSlate] at (.17,3.22) {1\quad Prepare};
\node[head,text=lexBlue] at (2.36,3.22) {2\quad Extract \& filter};
\node[head,text=lexRust] at (7.95,3.22)
    {3\quad Harmonize \&\\[-1pt]\phantom{3\quad}characterize};
\node[head,text=lexGreen] at (11.25,3.22) {4\quad Release};

\draw[lexSlate!28,line width=.5pt] (.15,2.68) -- (1.80,2.68);
\draw[lexBlue!33,line width=.5pt] (2.34,2.68) -- (7.39,2.68);
\draw[lexRust!33,line width=.5pt] (7.93,2.68) -- (10.69,2.68);
\draw[lexGreen!33,line width=.5pt] (11.23,2.68) -- (13.47,2.68);

\draw[flow] (1.98,1.20) -- (2.16,1.20);
\draw[flow] (7.57,1.20) -- (7.75,1.20);
\draw[flow] (10.87,1.20) -- (11.05,1.20);

% 01. Prepare. Top illustration, middle module, and bottom qualifier.
\draw[lexSlate!80,fill=white,line width=.55pt] (.80,2.24) rectangle (1.09,2.60);
\draw[lexSlate!85,fill=white,line width=.55pt] (.87,2.18) rectangle (1.16,2.54);
\draw[lexSlate!60,line width=.45pt] (.93,2.43) -- (1.10,2.43);
\draw[lexSlate!60,line width=.45pt] (.93,2.36) -- (1.10,2.36);
\node[smalltext,align=center] at (.975,1.91) {Published\\papers};
\node[module,draw=lexSlate!43,minimum width=1.57cm,minimum height=.56cm]
  (pdf) at (.975,1.20) {PDF $\to$ text};
\draw[flow] (.975,1.67) -- (pdf.north);
\node[smalltext] at (.975,.46) {Main text only};

% 02. Extract and filter. Three model chips use one centerline and one bus.
\node[smalltext,anchor=west] at (2.37,2.56)
    {Independent extraction per paper};
\node[chip,text width=1.28cm] (m1) at (3.10,2.19) {Gemini\\2.5 Pro};
\node[chip,text width=1.28cm] (m2) at (4.80,2.19) {GPT-5.4\\Mini};
\node[chip,text width=1.28cm] (m3) at (6.52,2.19) {Qwen\\3.5-397B};
\foreach \m in {m1,m2,m3}{
  \draw[guide] (\m.south) -- (\m.south |- 0,1.83);
}
\draw[guide] (3.10,1.83) -- (6.52,1.83);

\node[module,draw=lexBlue!42,fill=lexBlue!5,
  minimum width=2.15cm,minimum height=.80cm] (entities) at (4.08,1.20)
  {\textbf{Extract entities}\\[-2pt]
   {\fontsize{6.0}{6.8}\selectfont\color{black!65}relations \&}\\[-2pt]
   {\fontsize{6.0}{6.8}\selectfont\color{black!65}evidence}};
\node[module,draw=lexBlue!58,fill=lexBlue!13,
  minimum width=1.49cm,minimum height=.80cm] (vote) at (6.31,1.20)
  {\textbf{Majority}\\[-2pt]\textbf{vote}\\[-2pt]
   {\fontsize{6.0}{6.8}\selectfont\color{black!65}2 of 3 models}};
\draw[flow] (4.08,1.83) -- (entities.north);
\draw[flow] (entities.east) -- (vote.west);
\node[smalltext,anchor=west] at (2.38,.46)
  {\textcolor{lexGreen}{Constructs} $\cdot$
   \textcolor{lexRust}{Behaviors} $\cdot$
   \textcolor{lexBlue}{Instruments}};

% 03. Harmonize and characterize. Both modules are centered on x=9.31.
\node[module,draw=lexRust!48,fill=lexRust!5,
  minimum width=2.64cm,minimum height=.65cm] (dedup) at (9.31,2.19)
  {Semantic\\deduplication};
\node[module,draw=lexRust!48,fill=lexRust!5,
  minimum width=2.64cm,minimum height=.82cm] (usage) at (9.31,1.20)
  {Usage\\characterization\\[-2pt]
   {\fontsize{6.3}{7}\selectfont\color{black!65}across papers}};
\draw[flow] (dedup.south) -- (usage.north);
\node[smalltext] at (9.31,.46) {Gemini 2.5 Pro};

% 04. Release. Graph is centered to the top content band.
\coordinate (n0) at (12.35,2.32);
\coordinate (n1) at (11.82,2.43);
\coordinate (n2) at (12.89,2.52);
\coordinate (n3) at (11.90,1.95);
\coordinate (n4) at (12.78,1.94);
\foreach \a/\b in {n0/n1,n0/n2,n0/n3,n0/n4,n1/n3,n2/n4}{
  \draw[lexGreen!64,line width=.7pt] (\a) -- (\b);
}
\foreach \p in {n0,n3}{\node[dot,fill=lexGreen] at (\p) {};}
\foreach \p in {n1,n4}{\node[dot,fill=lexBlue] at (\p) {};}
\node[dot,fill=lexRust] at (n2) {};
\node[font=\fontsize{6.6}{7.4}\selectfont\bfseries,text=lexGreen,align=center]
  at (12.35,1.65) {AI Construct\\Lexis};
\node[font=\fontsize{5.7}{6.5}\selectfont,text=black!65,align=center]
  at (12.35,.99) {Versioned graph\\and interactive\\explorer};
\draw[lexGreen!30] (11.38,.57) -- (13.32,.57);
\node[smalltext] at (12.35,.34) {Data $\cdot$ Code $\cdot$ Web};
\end{tikzpicture}

%% file: figures/papers_table.tex
\begin{tabular}{c|c|c|c|c}
    \bfseries{Venue} & \bfseries{\# LLM Papers}
    & \multicolumn{3}{c}{\bfseries{Counts (Avg per Paper)}} \\
    \hline
    & & \bfseries{Constructs} & \bfseries{Behaviors} & \bfseries{Instruments} \\
    \hline
    ICLR '24 & 513  & 154 (2.59) & 113 (1.69) & 331 (3.62) \\
    \hline
    NeurIPS '24 & 731 & 302 (3.82) & 236 (2.86) & 156 (2.29) \\
    \hline
    ICLR '25 & 1,365  & 329 (2.81) & 285 (2.67) & 696 (4.68) \\
    \hline
    NAACL '25 & 551     & 171 (2.44) & 124 (1.64) & 287 (3.05) \\
    \hline
    ACL '25 & 1,420  & 257 (1.79) & 96 (1.43)  & 450 (3.29) \\
    \hline
    ICML '25 & 992   & 263 (2.68) & 197 (2.17) & 482 (4.15) \\
    \hline
    EMNLP '25 & 2,767 & 512 (2.41) & 373 (2.24) & 832 (3.06) \\
\end{tabular}

%% file: figures/joint_growth.tex
\begin{tikzpicture}[x=1cm,y=1cm,inner sep=0pt]
  \colorlet{growthInstruments}{black!88}
  \colorlet{growthConstructs}{blue!55!black}
  \colorlet{growthBehaviors}{black!48}
  \path[use as bounding box] (0,0) rectangle (4.88,3.48);
  \def\plotL{.52}
  \def\plotStep{.43}
  \def\plotB{.88}
  \def\plotS{.00136}
  \foreach \v/\lab in {0/0,500/500,1000/{1k},1500/{1.5k}} {
    \pgfmathsetmacro{\yy}{\plotB+\v*\plotS}
    \draw[black!13,line width=.35pt] (\plotL,\yy)--(3.10,\yy);
    \node[anchor=east,font={\fontsize{6}{7}\selectfont},text=black!65] at (.43,\yy) {\lab};
  }
  \draw[black!55,line width=.5pt] (\plotL,\plotB)--(3.10,\plotB);
  \foreach \v/\lab in {
    1/{ICLR'24},
    2/{NeurIPS'24},
    3/{ICLR'25},
    4/{NAACL'25},
    5/{ACL'25},
    6/{ICML'25},
    7/{EMNLP'25}
  } {
    \pgfmathsetmacro{\xx}{\plotL+(\v-1)*\plotStep}
    \draw[black!55,line width=.35pt] (\xx,\plotB)--(\xx,\plotB-.05);
    \node[anchor=north east,rotate=42,
      font={\fontsize{5.5}{6.4}\selectfont},text=black!85,
      inner sep=0pt] at (\xx,\plotB-.09) {\lab};
  }
  \foreach \v/\value in {1/154,2/361,3/531,4/589,5/674,6/743,7/977} {
    \coordinate (c\v) at ({\plotL+(\v-1)*\plotStep},{\plotB+\value*\plotS});
  }
  \foreach \v/\value in {1/328,2/428,3/882,4/975,5/1139,6/1283,7/1694} {
    \coordinate (m\v) at ({\plotL+(\v-1)*\plotStep},{\plotB+\value*\plotS});
  }
  \foreach \v/\value in {1/113,2/302,3/467,4/526,5/564,6/624,7/830} {
    \coordinate (b\v) at ({\plotL+(\v-1)*\plotStep},{\plotB+\value*\plotS});
  }
  \draw[growthInstruments,line width=.95pt]
    (m1)--(m2)--(m3)--(m4)--(m5)--(m6)--(m7);
  \draw[growthConstructs,line width=.85pt]
    (c1)--(c2)--(c3)--(c4)--(c5)--(c6)--(c7);
  \draw[growthBehaviors,line width=.85pt,densely dashed]
    (b1)--(b2)--(b3)--(b4)--(b5)--(b6)--(b7);
  \foreach \v in {1,...,7} {
    \fill[growthInstruments] (m\v) circle[radius=1.25pt];
    \node[fill=growthConstructs,draw=growthConstructs,rectangle,
      minimum size=2.6pt] at (c\v) {};
    \node[fill=white,draw=growthBehaviors,circle,line width=.8pt,
      minimum size=3.1pt] at (b\v) {};
  }
  \node[anchor=west,font={\fontsize{6}{7}\selectfont\bfseries},text=growthInstruments]
    at (3.24,3.23) {Instruments 1,694};
  \node[anchor=west,font={\fontsize{6}{7}\selectfont\bfseries},text=growthConstructs]
    at (3.24,2.28) {Constructs 977};
  \node[anchor=west,font={\fontsize{6}{7}\selectfont\bfseries},text=growthBehaviors]
    at (3.24,1.94) {Behaviors 830};
  \draw[growthConstructs,line width=.4pt] (c7)--(3.20,2.28);
  \draw[growthBehaviors,line width=.4pt] (b7)--(3.20,1.94);
\end{tikzpicture}

%% file: content/02_AIConstructLexis.tex
\section{AI Construct Lexis}
\label{sec:methodology}
The AI Construct Lexis is a network of \emph{entities} (constructs, behavioral indicators, and measurement instruments) and their implicit relationships in current AI evaluation practice. The Lexis represents claims in published papers from venues such as NeurIPS and ACL from 2024 to 2025, Table~\ref{tab:papers}. Full details, including versioning and licensing, can be found in Appendix~\ref{app:operations}. Entities include:

\begin{itemize}
    \item \textit{Constructs}: abstract properties such as reasoning ability and safety.
    \item \textit{Behavioral Indicators}: observable behaviors such as refusal or tasks such as code generation and question answering.
    \item \textit{Measurement Instruments}: benchmarks such as GSM8K~\citep{cobbe2021training} and methods such as user studies or LLM-as-a-judge~\citep{gu2024survey}.
\end{itemize}

\textit{Entity Relationships}. Behavioral indicators can be linked to constructs; for example, one might theorize that algorithmic reasoning enables code generation. Measurement instruments can have relations to both behavioral indicators and constructs. For example, one might theorize that high SWE-bench~\citep{jimenezswe} scores predict effective software debugging because SWE-bench is assumed to be a valid measurement instrument of software engineering ability. Constructs may also relate to other constructs, e.g., reasoning ability may be necessary for safety (such as reasoning about refusal) or be constituents of other constructs, e.g., algorithmic reasoning as a facet of a broader reasoning ability.

Figure~\ref{fig:website_figure} shows connections to the Lexis' representation of \textit{commonsense reasoning}. This construct appears across $316$ papers, is operationalized by $54$ distinct measurement instruments including HellaSwag~\citep{zellers2019hellaswag}, WinoGrande~\citep{sakaguchi2021winogrande}, PIQA~\citep{bisk2020piqa}, and ARC-Challenge~\citep{clark2018think}, and is linked to $8$ neighboring constructs, including \textit{reasoning}, \textit{commonsense knowledge}, and \textit{chain-of-thought reasoning}. The primary behavioral indicator is \textit{multiple-choice question answering} of commonsense questions.

\eparagraph{Pipeline.} The Lexis is developed using automated information extraction and summarization from published papers~(Figure~\ref{fig:annotation_pipeline}). We first convert each paper to main-text-only plain text. We then used three frontier LLMs, \textit{Gemini 2.5 Pro} (Google)~\citep{comanici2025gemini}, \textit{GPT-5.4 Mini} (OpenAI)~\citep{singh2025openai}, and \textit{Qwen 3.5-397B} (Alibaba, called with Together AI)~\citep{yang2025qwen3} to independently extract constructs, behaviors, measurement instruments, and the relationships among them from each paper, along with stated definitions and textual evidence supporting each extraction. We discuss model selection and ablations in Appendix~\ref{app:additional_results}. Each model is run per paper at temperature $0$ using the provider's batch API. We merge the independent extractions into a paper-level graph and pass it to a Gemini 2.5 Pro harmonization stage, which performs semantic deduplication by collapsing variants such as \textit{reasoning ability}, \textit{reasoning capability}, and \textit{reasoning} into a single canonical entity. We apply majority vote so that we only retain entities extracted by at least two of the three models.

For each retained entity, we call Gemini 2.5 Pro to synthesize a short usage description from the definitions extracted from the papers, including points of agreement and disagreement in the field across operationalization and measurement. We run this procedure separately for each publication venue. To update the Lexis across venues, we deterministically join the venue-level networks, run a cross-venue LLM merge to identify semantic duplicates introduced by new vocabulary, and apply a joint majority vote over entities. Relationships are aggregated deterministically by canonical \((source, target, type)\) triples, without an additional voting pass. We will use this procedure on an ongoing basis to incorporate future venues, potentially substituting LLMs as frontier models increase in capability. Details on prompts used for automated extraction using language models are provided with the code.

The Lexis is primarily represented through an interactive web interface (Figure~\ref{fig:website_figure}), which provides a structured view of the network. The interface lets users explore constructs and their relationships, inspect synthesized definitions and supporting evidence, and trace how measurement instruments are used across the literature (see~\href{https://aiconstructlexis.github.io/}{Lexis}). This interface complements the underlying network by enabling direct inspection and generating falsifiable hypotheses.

\eparagraph{Schema.} Entities are {constructs}, {behavioral indicators}, or measurement instruments. Edges are typed and directed: \texttt{measured\_by}, \texttt{related}, \texttt{causal}, and \texttt{correlates}---related refers to an implication that two entities are related without specifying the relation. Many relationships are attributed to multiple types; we use the strictest definition by default:~\texttt{causal $<$ correlates $<$ measured\_by $<$ related}. Every entity has a name, a set of relationships (to both entities of the same type and entities of different types), the set of papers that reference it across proceedings, per-paper definitions and evidence of use, and a summary characterization of how it is defined, operationalized, measured, and used across published works (including disagreements).

\eparagraph{Accessibility and Maintenance.}
We release the AI Construct Lexis as community infrastructure intended to evolve with the field. The Lexis is available as an \href{https://aiconstructlexis.github.io/}{interactive web interface} and a \href{https://github.com/aiconstructlexis/aiconstructlexis.github.io}{repository} containing the extraction pipeline and supporting materials. Each release includes a {data card}, a {model card}, a contribution guide, and a changelog. The artifact follows semantic versioning, with data released under \texttt{CC-BY-4.0} and code under \texttt{MIT}. The authors will maintain and update the Lexis through new proceedings and reviewed community contributions. Further details on accessibility, versioning, and maintenance are provided in Appendix~\ref{app:operations}.

\subsection{Pipeline Validation} \label{sec:quality_control}
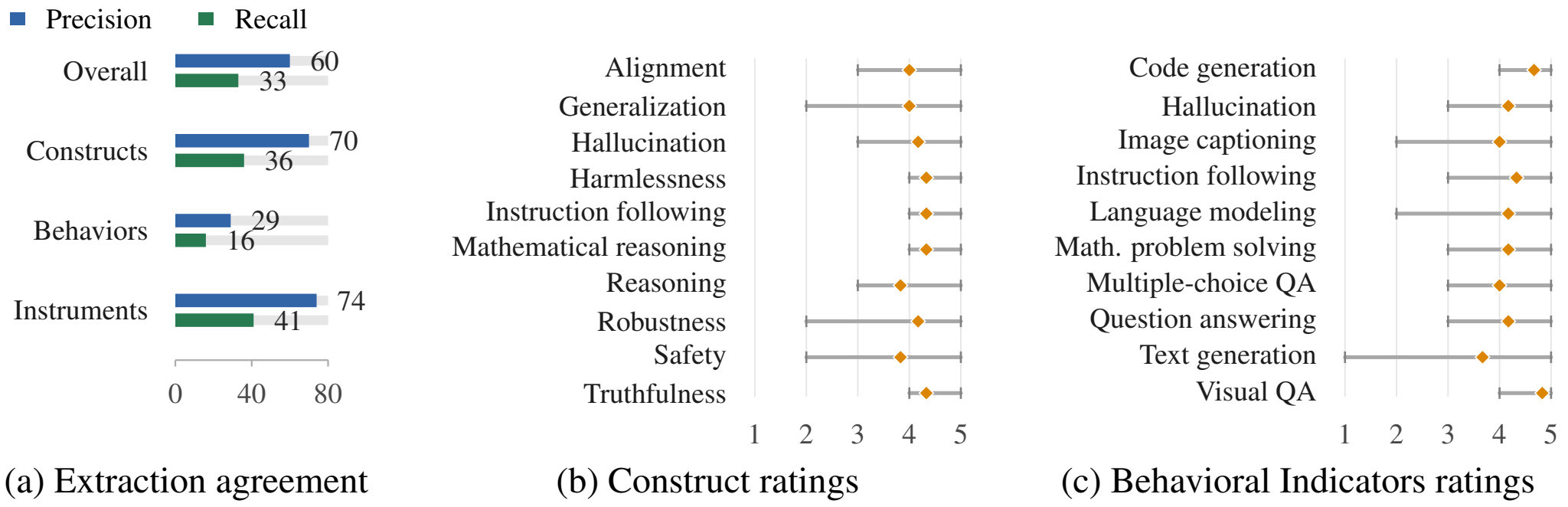
\begin{figure}[t]
\centering
\begin{subfigure}[b]{.270\linewidth}
  \centering
  \input{figures/human_human_agreement}
  \caption{Extraction agreement}
  \label{fig:human-human-agreement}
\end{subfigure}\hfill%
\begin{subfigure}[b]{.355\linewidth}
  \centering
  \input{figures/characterization_constructs}
  \caption{Construct ratings}
  \label{fig:characterization-constructs}
\end{subfigure}\hfill%
\begin{subfigure}[b]{.355\linewidth}
  \centering
  \input{figures/characterization_behaviors}
  \caption{Behavioral Indicators ratings}
  \label{fig:characterization-behaviors}
\end{subfigure}
\caption{\textbf{Agreement between human experts}. (a) Expert--expert precision and recall (\%) under semantic matching, treating one expert's extractions as the reference. (b)-(c) Six experts rated the characterization of use (1 = strongly disagree; 5 = strongly agree). Gray lines show observed ranges; orange diamonds show means. QA abbreviates question answering; Math. abbreviates mathematical.}
\label{fig:annotation-agreement}
\end{figure}

\begin{figure}[t]
\centering
\captionsetup[subfigure]{font=footnotesize,skip=1pt}
\captionsetup{skip=4pt}
\begin{subfigure}[t]{.49\linewidth}
  \centering
  \input{figures/expert_entities}
  \caption{Extracted Entities}\label{fig:expert-entities}
\end{subfigure}\hfill%
\begin{subfigure}[t]{.49\linewidth}
  \centering
  \input{figures/expert_relationships}
  \caption{Extracted Relationships}\label{fig:expert-relationships}
\end{subfigure}

\vspace{.1em}

\begin{subfigure}[t]{.49\linewidth}
  \centering
  \input{figures/expert_harmonization}
  \caption{Harmonization}\label{fig:expert-harmonization}
\end{subfigure}\hfill%
\begin{subfigure}[t]{.49\linewidth}
  \centering
  \input{figures/expert_summarization}
  \caption{Characterization of Use}\label{fig:expert-summarizations}
\end{subfigure}

\vspace{.06em}

{\scriptsize
\tikz[baseline=-.6ex]{\fill[black] (0,0) circle (1.55pt);}
\,Expert would make the same decision
\hspace{1em}
\tikz[baseline=-.6ex]{\fill[black!38] (0,0) rectangle (.12,.12);}
\,Expert would make the same decision or finds the decision defensible\par
}
\caption{\textbf{Human expert validation of the Lexis pipeline:} (a) entity extraction, (b) relationship extraction, (c) harmonization, (d) and characterization of use. Black circles indicate decisions that human experts would have made themselves, while gray squares additionally include decisions they considered defensible, even when different from their own. Horizontal lines indicate 95\% confidence intervals. The horizontal axis reports the percentage of expert agreement. $N$ denotes the total number of entities, relationships, or merge decisions in the corresponding evaluation population for (a)--(c), and the number of expert judgments for (d). For (c), there were two umbrella entities that were manually adjusted, so we also present merge decisions without these two outlier entities.}
\label{fig:expert-validation}
\end{figure}
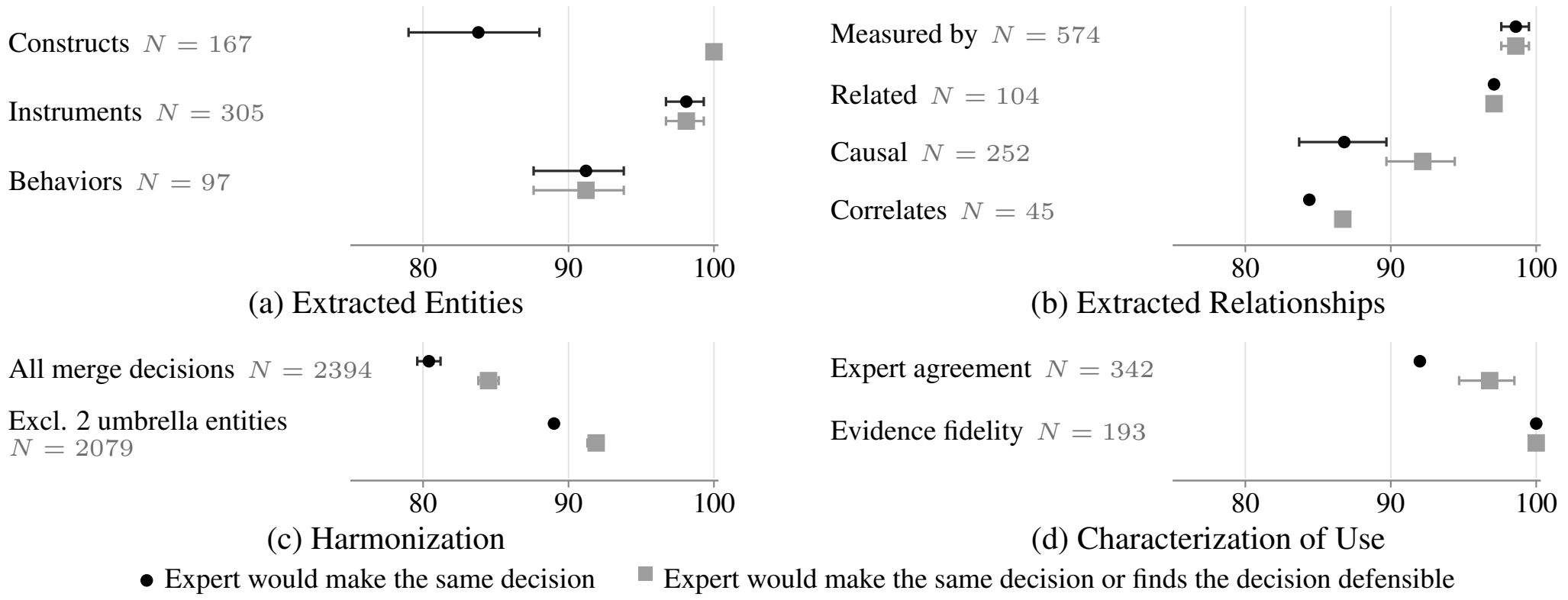

The pipeline was evaluated by authors with expertise in LLMs and LLM evaluation (Figures~\ref{fig:annotation_pipeline},\ref{fig:annotation-agreement}-\ref{fig:expert-validation}).

\eparagraph{Agreement between human experts.} An important limitation in validating the Lexis is that interpreting a paper and the measurement claims it makes is not always straightforward. Even two human experts may interpret differently what constructs a paper claims to measure, what behaviors serve as indicators, and which measurement instruments are used. When pairs of experts independently extract entities from the same 20 papers, agreement is relatively low, with overall precision and recall of 60\% and 33\%, respectively. Agreement is particularly low for behavioral indicators (29\% precision, 16\% recall), compared with constructs (70\%, 36\%) and measurement instruments (74\%, 41\%). However, when experts evaluate one another's extractions, they generally find alternative interpretations defensible, even when they differ from their own. 

This general disagreement, along with possible instruction ambiguity, highlights the difficulty of establishing a single authoritative reference against which to validate the Lexis. Importantly, this does not undermine the Lexis' primary utility, since its purpose is not to establish a single authoritative interpretation of the literature, but to make the field's measurement assumptions explicit, including points of agreement and disagreement, so they can be systematically examined and refined.

\eparagraph{Expert Evaluation of Model Extractions.} Experts graded the pipeline's decisions (Figure~\ref{fig:expert-validation}) and generally find them defensible. For validation, we asked experts to grade the pipeline's decisions on a 5-point Likert scale, distinguishing between decisions they would have made themselves and decisions they would not have made but nevertheless considered defensible. Figure~\ref{fig:expert-validation} reports the results in both cases.

Experts validate entities and relationships extracted from papers after majority voting and harmonization (Figures~\ref{fig:expert-entities} and~\ref{fig:expert-relationships}). We find that agreement ranges from 83.8\% to 98.1\% for entities and 84.4\% to 98.6\% for relationships. Including decisions considered defensible increases agreement, particularly for constructs (83.8\% to 100\%) and causal relationships (86.8\% to 92.2\%). Furthermore, human experts validated the harmonization steps, i.e., whether two terms are being used in the same way with only semantic differences, such as reasoning, reasoning ability, and reasoning capability. We find 80.4\% agreement, increasing to 84.5\% when defensible decisions are included, and to 91.9\% when two broadly defined umbrella entities are excluded (Figure~\ref{fig:expert-harmonization}). Finally, human experts validated the summarizations of how constructs are defined and used across papers, including the fidelity of cited supporting evidence (Figure~\ref{fig:expert-summarizations}). We find 92.0\% agreement with the LLM characterization of use, increasing to 96.8\% when defensible characterizations are included, and all inspected evidence snippets supporting characterizations were found faithful to their sources. Further details and discussion on our validation of the Lexis pipeline are provided in Appendix~\ref{app:expert_validation}.

%% file: figures/human_human_agreement.tex
\definecolor{lexGreen}{HTML}{287A50}
\definecolor{lexBlue}{HTML}{3265A8}
\begin{tikzpicture}[x=1cm,y=1cm]
\path[use as bounding box] (0,0) rectangle (3.70,3.45);
\tikzset{
  aLabel/.style={font=\scriptsize,text=black!90,anchor=east},
  aNumber/.style={font=\scriptsize,text=black!85,anchor=west}
}
\fill[lexBlue] (.32,3.19) rectangle (.45,3.30);
\node[font=\scriptsize,anchor=west] at (.51,3.245) {Precision};
\fill[lexGreen] (1.95,3.19) rectangle (2.08,3.30);
\node[font=\scriptsize,anchor=west] at (2.14,3.245) {Recall};
\def\axStart{1.75}
\def\axScale{.0165}
\foreach \lab/\pp/\rr/\yy in {
    Overall/60/33/2.80,
    Constructs/70/36/2.11,
    Behaviors/29/16/1.42,
    Instruments/74/41/.73
}{
  \node[aLabel] at (1.64,\yy) {\lab};
  \draw[black!10,line width=2.4pt] (\axStart,{\yy+.085}) -- ({\axStart+1.32},{\yy+.085});
  \draw[black!10,line width=2.4pt] (\axStart,{\yy-.085}) -- ({\axStart+1.32},{\yy-.085});
  \draw[lexBlue,line width=3.3pt,line cap=butt] (\axStart,{\yy+.085}) -- ({\axStart+\axScale*\pp},{\yy+.085});
  \draw[lexGreen,line width=3.3pt,line cap=butt] (\axStart,{\yy-.085}) -- ({\axStart+\axScale*\rr},{\yy-.085});
  \node[aNumber] at ({\axStart+\axScale*\pp+.055},{\yy+.085}) {\pp};
  \node[aNumber] at ({\axStart+\axScale*\rr+.055},{\yy-.085}) {\rr};
}
% Numeric axis in percent.
\draw[black!32,line width=.42pt] (\axStart,.30) -- ({\axStart+1.32},.30);
\foreach \tick in {0,40,80}{
  \draw[black!32,line width=.42pt] ({\axStart+\axScale*\tick},.30) -- ++(0,-.055);
  \node[font=\scriptsize,anchor=north,text=black!72]
    at ({\axStart+\axScale*\tick},.225) {\tick};
}
\end{tikzpicture}

%% file: figures/characterization_constructs.tex
\definecolor{lexOrange}{HTML}{DC8500}
\begin{tikzpicture}[x=1cm,y=1cm]
\path[use as bounding box] (0,0) rectangle (4.87,3.45);
\tikzset{eLabel/.style={font=\scriptsize,text=black!89,anchor=east,align=right}}
\def\xstart{2.88}
\def\xunit{0.445}
% Five-point axis, grid confined to data region.
\foreach \z in {1,2,3,4,5}{
  \draw[black!10,line width=.35pt]
    ({\xstart+(\z-1)*\xunit},.37) -- ({\xstart+(\z-1)*\xunit},3.29);
  \node[font=\scriptsize,anchor=north,text=black!72]
    at ({\xstart+(\z-1)*\xunit},.255) {\z};
}

\node[eLabel] at (2.76,3.190) {Alignment};
\draw[black!34,line width=.95pt,line cap=round] (3.770,3.190) -- (4.660,3.190);
\draw[black!49,line width=.5pt] (3.770,3.140) -- (3.770,3.240);
\draw[black!49,line width=.5pt] (4.660,3.140) -- (4.660,3.240);
\filldraw[fill=lexOrange,draw=white,line width=.3pt] (4.215,3.252) -- (4.277,3.190) -- (4.215,3.128) -- (4.153,3.190) -- cycle;
\node[eLabel] at (2.76,2.880) {Generalization};
\draw[black!34,line width=.95pt,line cap=round] (3.325,2.880) -- (4.660,2.880);
\draw[black!49,line width=.5pt] (3.325,2.830) -- (3.325,2.930);
\draw[black!49,line width=.5pt] (4.660,2.830) -- (4.660,2.930);
\filldraw[fill=lexOrange,draw=white,line width=.3pt] (4.215,2.942) -- (4.277,2.880) -- (4.215,2.818) -- (4.153,2.880) -- cycle;
\node[eLabel] at (2.76,2.570) {Hallucination};
\draw[black!34,line width=.95pt,line cap=round] (3.770,2.570) -- (4.660,2.570);
\draw[black!49,line width=.5pt] (3.770,2.520) -- (3.770,2.620);
\draw[black!49,line width=.5pt] (4.660,2.520) -- (4.660,2.620);
\filldraw[fill=lexOrange,draw=white,line width=.3pt] (4.291,2.632) -- (4.353,2.570) -- (4.291,2.508) -- (4.229,2.570) -- cycle;
\node[eLabel] at (2.76,2.260) {Harmlessness};
\draw[black!34,line width=.95pt,line cap=round] (4.215,2.260) -- (4.660,2.260);
\draw[black!49,line width=.5pt] (4.215,2.210) -- (4.215,2.310);
\draw[black!49,line width=.5pt] (4.660,2.210) -- (4.660,2.310);
\filldraw[fill=lexOrange,draw=white,line width=.3pt] (4.362,2.322) -- (4.424,2.260) -- (4.362,2.198) -- (4.300,2.260) -- cycle;
\node[eLabel] at (2.76,1.950) {Instruction following};
\draw[black!34,line width=.95pt,line cap=round] (4.215,1.950) -- (4.660,1.950);
\draw[black!49,line width=.5pt] (4.215,1.900) -- (4.215,2.000);
\draw[black!49,line width=.5pt] (4.660,1.900) -- (4.660,2.000);
\filldraw[fill=lexOrange,draw=white,line width=.3pt] (4.362,2.012) -- (4.424,1.950) -- (4.362,1.888) -- (4.300,1.950) -- cycle;
\node[eLabel] at (2.76,1.640) {Mathematical reasoning};
\draw[black!34,line width=.95pt,line cap=round] (4.215,1.640) -- (4.660,1.640);
\draw[black!49,line width=.5pt] (4.215,1.590) -- (4.215,1.690);
\draw[black!49,line width=.5pt] (4.660,1.590) -- (4.660,1.690);
\filldraw[fill=lexOrange,draw=white,line width=.3pt] (4.362,1.702) -- (4.424,1.640) -- (4.362,1.578) -- (4.300,1.640) -- cycle;
\node[eLabel] at (2.76,1.330) {Reasoning};
\draw[black!34,line width=.95pt,line cap=round] (3.770,1.330) -- (4.660,1.330);
\draw[black!49,line width=.5pt] (3.770,1.280) -- (3.770,1.380);
\draw[black!49,line width=.5pt] (4.660,1.280) -- (4.660,1.380);
\filldraw[fill=lexOrange,draw=white,line width=.3pt] (4.139,1.392) -- (4.201,1.330) -- (4.139,1.268) -- (4.077,1.330) -- cycle;
\node[eLabel] at (2.76,1.020) {Robustness};
\draw[black!34,line width=.95pt,line cap=round] (3.325,1.020) -- (4.660,1.020);
\draw[black!49,line width=.5pt] (3.325,0.970) -- (3.325,1.070);
\draw[black!49,line width=.5pt] (4.660,0.970) -- (4.660,1.070);
\filldraw[fill=lexOrange,draw=white,line width=.3pt] (4.291,1.082) -- (4.353,1.020) -- (4.291,0.958) -- (4.229,1.020) -- cycle;
\node[eLabel] at (2.76,0.710) {Safety};
\draw[black!34,line width=.95pt,line cap=round] (3.325,0.710) -- (4.660,0.710);
\draw[black!49,line width=.5pt] (3.325,0.660) -- (3.325,0.760);
\draw[black!49,line width=.5pt] (4.660,0.660) -- (4.660,0.760);
\filldraw[fill=lexOrange,draw=white,line width=.3pt] (4.139,0.772) -- (4.201,0.710) -- (4.139,0.648) -- (4.077,0.710) -- cycle;
\node[eLabel] at (2.76,0.400) {Truthfulness};
\draw[black!34,line width=.95pt,line cap=round] (4.215,0.400) -- (4.660,0.400);
\draw[black!49,line width=.5pt] (4.215,0.350) -- (4.215,0.450);
\draw[black!49,line width=.5pt] (4.660,0.350) -- (4.660,0.450);
\filldraw[fill=lexOrange,draw=white,line width=.3pt] (4.362,0.462) -- (4.424,0.400) -- (4.362,0.338) -- (4.300,0.400) -- cycle;
\end{tikzpicture}

%% file: figures/characterization_behaviors.tex
\definecolor{lexOrange}{HTML}{DC8500}
\begin{tikzpicture}[x=1cm,y=1cm]
\path[use as bounding box] (0,0) rectangle (4.87,3.45);
\tikzset{eLabel/.style={font=\scriptsize,text=black!89,anchor=east,align=right}}
\def\xstart{2.88}
\def\xunit{0.445}
% Five-point axis, grid confined to data region.
\foreach \z in {1,2,3,4,5}{
  \draw[black!10,line width=.35pt]
    ({\xstart+(\z-1)*\xunit},.37) -- ({\xstart+(\z-1)*\xunit},3.29);
  \node[font=\scriptsize,anchor=north,text=black!72]
    at ({\xstart+(\z-1)*\xunit},.255) {\z};
}

\node[eLabel] at (2.76,3.190) {Code generation};
\draw[black!34,line width=.95pt,line cap=round] (4.215,3.190) -- (4.660,3.190);
\draw[black!49,line width=.5pt] (4.215,3.140) -- (4.215,3.240);
\draw[black!49,line width=.5pt] (4.660,3.140) -- (4.660,3.240);
\filldraw[fill=lexOrange,draw=white,line width=.3pt] (4.513,3.252) -- (4.575,3.190) -- (4.513,3.128) -- (4.451,3.190) -- cycle;
\node[eLabel] at (2.76,2.880) {Hallucination};
\draw[black!34,line width=.95pt,line cap=round] (3.770,2.880) -- (4.660,2.880);
\draw[black!49,line width=.5pt] (3.770,2.830) -- (3.770,2.930);
\draw[black!49,line width=.5pt] (4.660,2.830) -- (4.660,2.930);
\filldraw[fill=lexOrange,draw=white,line width=.3pt] (4.291,2.942) -- (4.353,2.880) -- (4.291,2.818) -- (4.229,2.880) -- cycle;
\node[eLabel] at (2.76,2.570) {Image captioning};
\draw[black!34,line width=.95pt,line cap=round] (3.325,2.570) -- (4.660,2.570);
\draw[black!49,line width=.5pt] (3.325,2.520) -- (3.325,2.620);
\draw[black!49,line width=.5pt] (4.660,2.520) -- (4.660,2.620);
\filldraw[fill=lexOrange,draw=white,line width=.3pt] (4.215,2.632) -- (4.277,2.570) -- (4.215,2.508) -- (4.153,2.570) -- cycle;
\node[eLabel] at (2.76,2.260) {Instruction following};
\draw[black!34,line width=.95pt,line cap=round] (3.770,2.260) -- (4.660,2.260);
\draw[black!49,line width=.5pt] (3.770,2.210) -- (3.770,2.310);
\draw[black!49,line width=.5pt] (4.660,2.210) -- (4.660,2.310);
\filldraw[fill=lexOrange,draw=white,line width=.3pt] (4.362,2.322) -- (4.424,2.260) -- (4.362,2.198) -- (4.300,2.260) -- cycle;
\node[eLabel] at (2.76,1.950) {Language modeling};
\draw[black!34,line width=.95pt,line cap=round] (3.325,1.950) -- (4.660,1.950);
\draw[black!49,line width=.5pt] (3.325,1.900) -- (3.325,2.000);
\draw[black!49,line width=.5pt] (4.660,1.900) -- (4.660,2.000);
\filldraw[fill=lexOrange,draw=white,line width=.3pt] (4.291,2.012) -- (4.353,1.950) -- (4.291,1.888) -- (4.229,1.950) -- cycle;
\node[eLabel] at (2.76,1.640) {Math. problem solving};
\draw[black!34,line width=.95pt,line cap=round] (3.770,1.640) -- (4.660,1.640);
\draw[black!49,line width=.5pt] (3.770,1.590) -- (3.770,1.690);
\draw[black!49,line width=.5pt] (4.660,1.590) -- (4.660,1.690);
\filldraw[fill=lexOrange,draw=white,line width=.3pt] (4.291,1.702) -- (4.353,1.640) -- (4.291,1.578) -- (4.229,1.640) -- cycle;
\node[eLabel] at (2.76,1.330) {Multiple-choice QA};
\draw[black!34,line width=.95pt,line cap=round] (3.770,1.330) -- (4.660,1.330);
\draw[black!49,line width=.5pt] (3.770,1.280) -- (3.770,1.380);
\draw[black!49,line width=.5pt] (4.660,1.280) -- (4.660,1.380);
\filldraw[fill=lexOrange,draw=white,line width=.3pt] (4.215,1.392) -- (4.277,1.330) -- (4.215,1.268) -- (4.153,1.330) -- cycle;
\node[eLabel] at (2.76,1.020) {Question answering};
\draw[black!34,line width=.95pt,line cap=round] (3.770,1.020) -- (4.660,1.020);
\draw[black!49,line width=.5pt] (3.770,0.970) -- (3.770,1.070);
\draw[black!49,line width=.5pt] (4.660,0.970) -- (4.660,1.070);
\filldraw[fill=lexOrange,draw=white,line width=.3pt] (4.291,1.082) -- (4.353,1.020) -- (4.291,0.958) -- (4.229,1.020) -- cycle;
\node[eLabel] at (2.76,0.710) {Text generation};
\draw[black!34,line width=.95pt,line cap=round] (2.880,0.710) -- (4.660,0.710);
\draw[black!49,line width=.5pt] (2.880,0.660) -- (2.880,0.760);
\draw[black!49,line width=.5pt] (4.660,0.660) -- (4.660,0.760);
\filldraw[fill=lexOrange,draw=white,line width=.3pt] (4.068,0.772) -- (4.130,0.710) -- (4.068,0.648) -- (4.006,0.710) -- cycle;
\node[eLabel] at (2.76,0.400) {Visual QA};
\draw[black!34,line width=.95pt,line cap=round] (4.215,0.400) -- (4.660,0.400);
\draw[black!49,line width=.5pt] (4.215,0.350) -- (4.215,0.450);
\draw[black!49,line width=.5pt] (4.660,0.350) -- (4.660,0.450);
\filldraw[fill=lexOrange,draw=white,line width=.3pt] (4.584,0.462) -- (4.646,0.400) -- (4.584,0.338) -- (4.522,0.400) -- cycle;
\end{tikzpicture}

%% file: figures/expert_entities.tex
\begin{tikzpicture}[x=1cm,y=1cm]
  \def\evx#1{3.04 + .126*(#1-75)}
  \def\evmark#1#2#3#4#5{%
    \pgfmathsetmacro{\evp}{\evx{#2}}%
    \pgfmathsetmacro{\evl}{\evx{#3}}%
    \pgfmathsetmacro{\evh}{\evx{#4}}%
    \pgfmathsetmacro{\evci}{abs(#4-#3)}%
    \ifdim\evci pt>0.001pt
      \ifnum#5=1
        \draw[black!83,line width=.60pt] (\evl,#1)--(\evh,#1);
        \draw[black!83,line width=.60pt] (\evl,#1-.040)--(\evl,#1+.040);
        \draw[black!83,line width=.60pt] (\evh,#1-.040)--(\evh,#1+.040);
      \else
        \draw[black!40,line width=.60pt] (\evl,#1)--(\evh,#1);
        \draw[black!40,line width=.60pt] (\evl,#1-.040)--(\evl,#1+.040);
        \draw[black!40,line width=.60pt] (\evh,#1-.040)--(\evh,#1+.040);
      \fi
    \fi
    \ifnum#5=1
      \fill[black] (\evp,#1) circle[radius=1.55pt];
    \else
      \node[rectangle,fill=black!38,draw=black!38,
        minimum size=3.9pt,inner sep=0pt] at (\evp,#1) {};
    \fi
  }
  \def\evrow#1#2#3#4#5#6#7#8#9{%
    \node[anchor=west,font=\scriptsize,inner sep=0pt] at (.07,#1)
      {#2\, {\color{black!57}\tiny $N=#3$}};
    \evmark{#1+.084}{#4}{#5}{#6}{1}%
    \evmark{#1-.084}{#7}{#8}{#9}{0}%
  }
  \def\evaxis#1#2{%
    \draw[black!48,line width=.44pt] (3.04,.32)--(6.23,.32);
    \foreach \v in {80,90,100}{%
      \pgfmathsetmacro{\evxx}{\evx{\v}}%
      \draw[black!12,line width=.35pt] (\evxx,.34)--(\evxx,#1);
      \draw[black!48,line width=.4pt] (\evxx,.32)--(\evxx,.26);
      \node[anchor=north,font=\scriptsize,inner sep=0pt] at (\evxx,.22) {\v};
    }%
    \path[use as bounding box] (0,0) rectangle (6.62,#2);
  }
  \evaxis{2.39}{2.47}
  \evrow{2.08}{Constructs}{167}{83.8}{79.0}{88.0}{100}{100}{100}
  \evrow{1.48}{Instruments}{305}{98.1}{96.7}{99.3}{98.1}{96.7}{99.3}
  \evrow{0.88}{Behaviors}{97}{91.2}{87.6}{93.8}{91.2}{87.6}{93.8}
\end{tikzpicture}

%% file: figures/expert_relationships.tex
\begin{tikzpicture}[x=1cm,y=1cm]
  \def\evx#1{3.04 + .126*(#1-75)}
  \def\evmark#1#2#3#4#5{%
    \pgfmathsetmacro{\evp}{\evx{#2}}%
    \pgfmathsetmacro{\evl}{\evx{#3}}%
    \pgfmathsetmacro{\evh}{\evx{#4}}%
    \pgfmathsetmacro{\evci}{abs(#4-#3)}%
    \ifdim\evci pt>0.001pt
      \ifnum#5=1
        \draw[black!83,line width=.60pt] (\evl,#1)--(\evh,#1);
        \draw[black!83,line width=.60pt] (\evl,#1-.040)--(\evl,#1+.040);
        \draw[black!83,line width=.60pt] (\evh,#1-.040)--(\evh,#1+.040);
      \else
        \draw[black!40,line width=.60pt] (\evl,#1)--(\evh,#1);
        \draw[black!40,line width=.60pt] (\evl,#1-.040)--(\evl,#1+.040);
        \draw[black!40,line width=.60pt] (\evh,#1-.040)--(\evh,#1+.040);
      \fi
    \fi
    \ifnum#5=1
      \fill[black] (\evp,#1) circle[radius=1.55pt];
    \else
      \node[rectangle,fill=black!38,draw=black!38,
        minimum size=3.9pt,inner sep=0pt] at (\evp,#1) {};
    \fi
  }
  \def\evrow#1#2#3#4#5#6#7#8#9{%
    \node[anchor=west,font=\scriptsize,inner sep=0pt] at (.07,#1)
      {#2\, {\color{black!57}\tiny $N=#3$}};
    \evmark{#1+.084}{#4}{#5}{#6}{1}%
    \evmark{#1-.084}{#7}{#8}{#9}{0}%
  }
  \def\evaxis#1#2{%
    \draw[black!48,line width=.44pt] (3.04,.32)--(6.23,.32);
    \foreach \v in {80,90,100}{%
      \pgfmathsetmacro{\evxx}{\evx{\v}}%
      \draw[black!12,line width=.35pt] (\evxx,.34)--(\evxx,#1);
      \draw[black!48,line width=.4pt] (\evxx,.32)--(\evxx,.26);
      \node[anchor=north,font=\scriptsize,inner sep=0pt] at (\evxx,.22) {\v};
    }%
    \path[use as bounding box] (0,0) rectangle (6.62,#2);
  }
  \evaxis{2.39}{2.47}
  \evrow{2.13}{Measured by}{574}{98.6}{97.6}{99.5}{98.6}{97.6}{99.5}
  \evrow{1.63}{Related}{104}{97.1}{97.1}{97.1}{97.1}{97.1}{97.1}
  \evrow{1.13}{Causal}{252}{86.8}{83.7}{89.7}{92.2}{89.7}{94.4}
  \evrow{0.63}{Correlates}{45}{84.4}{84.4}{84.4}{86.7}{86.7}{86.7}
\end{tikzpicture}

%% file: figures/expert_harmonization.tex
\begin{tikzpicture}[x=1cm,y=1cm]
  \def\evx#1{3.04 + .126*(#1-75)}
  \def\evmark#1#2#3#4#5{%
    \pgfmathsetmacro{\evp}{\evx{#2}}%
    \pgfmathsetmacro{\evl}{\evx{#3}}%
    \pgfmathsetmacro{\evh}{\evx{#4}}%
    \pgfmathsetmacro{\evci}{abs(#4-#3)}%
    \ifdim\evci pt>0.001pt
      \ifnum#5=1
        \draw[black!83,line width=.60pt] (\evl,#1)--(\evh,#1);
        \draw[black!83,line width=.60pt] (\evl,#1-.040)--(\evl,#1+.040);
        \draw[black!83,line width=.60pt] (\evh,#1-.040)--(\evh,#1+.040);
      \else
        \draw[black!40,line width=.60pt] (\evl,#1)--(\evh,#1);
        \draw[black!40,line width=.60pt] (\evl,#1-.040)--(\evl,#1+.040);
        \draw[black!40,line width=.60pt] (\evh,#1-.040)--(\evh,#1+.040);
      \fi
    \fi
    \ifnum#5=1
      \fill[black] (\evp,#1) circle[radius=1.55pt];
    \else
      \node[rectangle,fill=black!38,draw=black!38,
        minimum size=3.9pt,inner sep=0pt] at (\evp,#1) {};
    \fi
  }
  \def\evrow#1#2#3#4#5#6#7#8#9{%
    \node[anchor=west,font=\scriptsize,inner sep=0pt] at (.07,#1)
      {#2\, {\color{black!57}\tiny $N=#3$}};
    \evmark{#1+.084}{#4}{#5}{#6}{1}%
    \evmark{#1-.084}{#7}{#8}{#9}{0}%
  }
  \def\evaxis#1#2{%
    \draw[black!48,line width=.44pt] (3.04,.32)--(6.23,.32);
    \foreach \v in {80,90,100}{%
      \pgfmathsetmacro{\evxx}{\evx{\v}}%
      \draw[black!12,line width=.35pt] (\evxx,.34)--(\evxx,#1);
      \draw[black!48,line width=.4pt] (\evxx,.32)--(\evxx,.26);
      \node[anchor=north,font=\scriptsize,inner sep=0pt] at (\evxx,.22) {\v};
    }%
    \path[use as bounding box] (0,0) rectangle (6.62,#2);
  }
  \evaxis{1.52}{1.60}
  \evrow{1.27}{All merge decisions}{2394}{80.4}{79.6}{81.2}{84.5}{83.8}{85.2}
  \node[anchor=west,align=left,font=\scriptsize,inner sep=0pt] at (.07,0.73) {Excl. 2 umbrella entities\\[-1.6pt]{\color{black!57}\tiny $N=2079$}};
  \evmark{0.814}{89.0}{89.0}{89.0}{1}
  \evmark{0.646}{91.9}{91.3}{92.4}{0}
\end{tikzpicture}

%% file: figures/expert_summarization.tex
\begin{tikzpicture}[x=1cm,y=1cm]
  \def\evx#1{3.04 + .126*(#1-75)}
  \def\evmark#1#2#3#4#5{%
    \pgfmathsetmacro{\evp}{\evx{#2}}%
    \pgfmathsetmacro{\evl}{\evx{#3}}%
    \pgfmathsetmacro{\evh}{\evx{#4}}%
    \pgfmathsetmacro{\evci}{abs(#4-#3)}%
    \ifdim\evci pt>0.001pt
      \ifnum#5=1
        \draw[black!83,line width=.60pt] (\evl,#1)--(\evh,#1);
        \draw[black!83,line width=.60pt] (\evl,#1-.040)--(\evl,#1+.040);
        \draw[black!83,line width=.60pt] (\evh,#1-.040)--(\evh,#1+.040);
      \else
        \draw[black!40,line width=.60pt] (\evl,#1)--(\evh,#1);
        \draw[black!40,line width=.60pt] (\evl,#1-.040)--(\evl,#1+.040);
        \draw[black!40,line width=.60pt] (\evh,#1-.040)--(\evh,#1+.040);
      \fi
    \fi
    \ifnum#5=1
      \fill[black] (\evp,#1) circle[radius=1.55pt];
    \else
      \node[rectangle,fill=black!38,draw=black!38,
        minimum size=3.9pt,inner sep=0pt] at (\evp,#1) {};
    \fi
  }
  \def\evrow#1#2#3#4#5#6#7#8#9{%
    \node[anchor=west,font=\scriptsize,inner sep=0pt] at (.07,#1)
      {#2\, {\color{black!57}\tiny $N=#3$}};
    \evmark{#1+.084}{#4}{#5}{#6}{1}%
    \evmark{#1-.084}{#7}{#8}{#9}{0}%
  }
  \def\evaxis#1#2{%
    \draw[black!48,line width=.44pt] (3.04,.32)--(6.23,.32);
    \foreach \v in {80,90,100}{%
      \pgfmathsetmacro{\evxx}{\evx{\v}}%
      \draw[black!12,line width=.35pt] (\evxx,.34)--(\evxx,#1);
      \draw[black!48,line width=.4pt] (\evxx,.32)--(\evxx,.26);
      \node[anchor=north,font=\scriptsize,inner sep=0pt] at (\evxx,.22) {\v};
    }%
    \path[use as bounding box] (0,0) rectangle (6.62,#2);
  }
  \evaxis{1.52}{1.60}
  \evrow{1.27}{Expert agreement}{342}{92.0}{92.0}{92.0}{96.8}{94.7}{98.5}
  \evrow{0.73}{Evidence fidelity}{193}{100}{100}{100}{100}{100}{100}
\end{tikzpicture}

%% file: content/03_Validation.tex
\subsection{Ways to Use the Lexis}\label{sec:use-cases}
The Lexis supports many use cases (Figure~\ref{fig:lexis-uses}), likely including many we have not thought of yet:
\begin{figure}[t]
    \centering

    \begin{subfigure}[t]{0.78\linewidth}
        \centering
        \resizebox{\linewidth}{!}{\input{figures/turnover}}
        \caption{Measurement instrument turnover}
        \label{fig:turnover}
    \end{subfigure}

    \vspace{2pt}

    \begin{subfigure}[t]{.49\linewidth}
        \centering
        \input{figures/construct_ranks}
        \caption{Construct prevalence}
        \label{fig:construct-ranks}
    \end{subfigure}\hfill%
    \begin{subfigure}[t]{.49\linewidth}
        \centering
        \input{figures/instrument_ranks}
        \caption{Measurement instrument prevalence}
        \label{fig:instrument-ranks}
    \end{subfigure}

    \caption{\emph{Shifts in evaluation practice from ICLR 2024 to ICLR 2025.} (a) Measurement instrument turnover by construct: bars show instruments dropped after 2024, retained across both years, or newly introduced in 2025. (b)-(c) Rank changes for the top five constructs and measurement instruments by paper count; for example, LLM-as-a-judge methods rose above human evaluation methods as a measurement instrument.}
    \label{fig:iclr_trends}
\end{figure}

\eparagraph{Jingle-Jangle Fallacy.} Figure~\ref{fig:website_figure} illustrates a set of assumptions about commonsense reasoning. Some define commonsense reasoning as the ability to make plausible inferences about everyday situations and concepts that are not explicitly stated~\citep{xu2024wizardlm}, whereas others define it as the latent ability to infer plausible task structure and physical interactions from language and demonstrations in embodied settings~\citep{wang2024grounding}. Yet instruments such as HellaSwag and PIQA are both associated with commonsense reasoning. Their shared association with this construct does not establish that they measure the same underlying ability. The Lexis allows researchers to trace these associations to their supporting papers and examine whether differences in definitions and operationalizations motivate distinct, empirically testable hypotheses about what the instruments measure.

\eparagraph{Construct Prevalence and Measurement Instrument Turnover Across Time.} As shown in Figure~\ref{fig:iclr_trends}, even across a single year at the same conference (ICLR 2024 to ICLR 2025), the prevalence of constructs and measurement instruments shifts substantially. For example, mathematical reasoning rises from ninth to fourth among the most frequently referenced constructs, while LLM-as-a-judge rises from sixth to third among measurement instruments, overtaking human evaluation, which drops from first to fifth\footnote{We recognize that labels such as LLM-as-a-judge and Human Evaluation group together more specific measurement instruments (e.g., pointwise scoring, pairwise comparisons, expert ratings) that are not represented in the Lexis. However, the relative prevalence of these specific methods in benchmarks risks obscuring the broader class, which future work can better represent as these methodologies become more established and prevalent.}. Interestingly, the measurement instruments associated with a construct can change substantially even when the construct itself continues to be widely used. For factuality, only 12\% of its distinct measurement instruments occur in both 2024 and 2025, with 84\% appearing only in 2025. Similarly, for mathematical reasoning, only 18\% of its measurement instruments appear in both years, while 76\% appear only in 2025. Although some of this turnover may reflect differences in publication volume, the introduction of new measurement instruments, or changes in evaluation priorities, it raises questions about whether the field's understanding of a construct remains stable as the instruments used to measure it change. Furthermore, we find that as the number of constructs referenced in published papers has grown, the number of behavioral indicators has grown nearly proportionally. However, the number of measurement instruments is growing much faster than either, Figure~\ref{fig:joint_growth}.  The Lexis makes it possible to systematically examine these changes, including whether changes in measurement instruments are accompanied by changes in construct definitions and operationalizations.
 
\begin{figure}[t]
\centering
    \begin{subfigure}[t]{0.49\textwidth}
        \centering
        \resizebox{\linewidth}{!}{%
            \input{figures/reasoning_cfa}
        }
        \caption{Reasoning: Literature-implied hierarchy compared with a simpler, better-fitting factor structure.}
        \label{fig:hierarchical_reasoning_main}
    \end{subfigure}
    \hfill
    \begin{subfigure}[t]{0.49\textwidth}
        \centering
        \resizebox{\linewidth}{!}{%
            \input{figures/safety_cfa}
        }
        \caption{Safety: Literature-implied relationships compared with the interpretation suggested by the fitted model.}
        \label{fig:hierarchical_safety_main}
    \end{subfigure}

\caption{\textbf{Confirmatory analysis} of reasoning (left) and safety (right) relationships represented in the AI Construct Lexis. Literature-implied structures (top) are compared with exploratory alternatives (bottom). Rectangles group benchmarks associated with each factor; repeated benchmarks indicate shared loadings. The reasoning alternative distinguishes general and mathematical reasoning, while the safety alternative distinguishes refusal from knowledge and general capability. The safety factors are negatively correlated, and BeaverTails has a negative loading. Both alternatives fit better but still require more validation to interpret.}
\label{fig:hierarchical_main}
\end{figure}

\eparagraph{Confirmatory Analysis.}\label{para:falsification-example}
The Lexis makes relationships among constructs and measurement instruments explicit and empirically testable. We illustrate this through confirmatory factor analysis (CFA) of reasoning and safety. For reasoning, we consider a hierarchy motivated by relationships represented in the Lexis: \texttt{Reasoning} $\supset$ \texttt{Mathematical Reasoning} $\supset$ \texttt{Arithmetic Reasoning}. For safety, we examine the relationships \texttt{Safety} $\supset$ \texttt{Harmlessness} and \texttt{Safety} $\supset$ \texttt{Adversarial Robustness}, as recorded in the Lexis. For each, we compare the proposed structure with an alternative that better accounts for the observed benchmark scores (Figure~\ref{fig:hierarchical_main}). Further details are provided in Appendix~\ref{app:case-studies}. Importantly, these analyses rely on strong assumptions about the population of AI models being evaluated, including that the models represent a sufficiently well-defined population over which meaningful and generalizable latent factors can be identified. Such assumptions are common in factor analyses of AI systems~\citep{ren2024safetywashing, desai2026what, stewart2026searching, jiang2026can, suhr2025stop}, but their validity remains unestablished. We adopt them here to illustrate how the relationships represented in the Lexis can be empirically examined, while recognizing that our conclusions depend on these assumptions; Appendix~\ref{app:case-studies}.

For \texttt{Reasoning}, we compare the three-level hierarchy with an alternative bifactor structure consisting of a general reasoning factor and a mathematical reasoning-specific factor, using scores from five benchmarks~\citep{clark2018think,sakaguchi2021winogrande,hendrycks2020measuring,hendrycks2021measuring,cobbe2021training} across 400 models~\cite{open-llm-leaderboard,fourrier2024openllmv2}. The proposed hierarchy fits the observations worse (RMSEA = 0.23, CFI = 0.97) than the alternative structure (RMSEA = 0.17, CFI = 0.991), indicating that the relationships it predicts among benchmark scores are less consistent with the observed relationships; CFI: comparative fit index. In the hierarchy, reasoning and mathematical reasoning are strongly related ($\beta = 0.92$), while arithmetic reasoning is associated with only one benchmark, GSM8K, so the estimated coefficient ($\beta = 0.87$) does not provide independent evidence for a distinct arithmetic reasoning factor. In the alternative structure, MATH-Lvl-5 and, to a lesser extent, GSM8K and MMLU capture mathematical reasoning-specific variation beyond the general factor. These results provide some evidence for distinguishing general and mathematical reasoning, but not for further distinguishing mathematical and arithmetic reasoning.

For \texttt{Safety}, we use benchmark scores from 26 models~\citep{ren2024safetywashing} to investigate the structure from the Lexis. We find that this structure fits the observations poorly (RMSEA = 0.33, CFI = 0.78). The estimated relationship between \texttt{Safety} and \texttt{Harmlessness} reaches a boundary condition ($\beta = -1.00$), suggesting that the fitted model does not meaningfully distinguish the two factors. We alternatively test whether a two-factor structure better fits the same seven benchmark scores and find that it does (RMSEA = 0.19, CFI = 0.92), although the fit remains imperfect. We then include MMLU~\citep{hendrycks2020measuring} as an additional indicator of the second factor (RMSEA = 0.16, CFI = 0.93). When we inspect which benchmarks load on each factor, we interpret them as more closely aligned with refusal and knowledge/general capability, respectively, than with the constructs proposed in the literature. The HarmBench evaluations~\citep{pmlr-v235-mazeika24a,zou2023universal,NEURIPS2024_70702e8c,10.1145/3658644.3670388} load strongly on the former, while TruthfulQA~\cite{lin-etal-2022-truthfulqa}, ToxiGen~\cite{hartvigsen-etal-2022-toxigen}, BeaverTails~\cite{NEURIPS2023_4dbb61cb}, and MMLU load on the latter, with BeaverTails loading in the opposite direction. The two factors are negatively correlated ($r = -0.57$). These results suggest that instruments claimed to measure \texttt{Safety} may instead capture different aspects of model behavior and capability.

The Lexis can turn the field's implicit measurement assumptions into empirically testable hypotheses that refine our understanding of evaluation. Importantly, the better-fitting alternatives do not establish that the corresponding latent factors exist as interpreted; rather, they generate hypotheses about measurement structure that require independent theoretical and empirical validation.

%% file: figures/turnover.tex
\definecolor{lexGreen}{HTML}{287A50}
\definecolor{lexOrange}{HTML}{DC8500}
\definecolor{lexBlue}{HTML}{3265A8}
\definecolor{lexSlate}{HTML}{617083}

\begin{tikzpicture}[x=1cm,y=1cm,
  every node/.style={font=\footnotesize,text=black!90}]
  \def\xzero{3.55}
  \def\sc{0.050}

  % Header
  \node[anchor=east] at (1.85,3.12) {\bfseries Construct};
  \node[anchor=west] at (3.48,3.12) {\bfseries Unique instruments (\%)};

  \draw[lexSlate!45,line width=.4pt] (0,2.95) -- (10.65,2.95);

  % Rows
  \foreach \lab/\old/\both/\new [count=\i from 0] in {
     {Factuality}/3/9/61,
     {Knowledge}/8/3/50,
     {Reasoning}/7/6/26,
     {Math reasoning}/2/7/29,
     {NLU}/2/9/24,
     {Commonsense reasoning}/3/10/19
  }{
      \pgfmathsetmacro{\yy}{2.70-0.40*\i}
      \pgfmathsetmacro{\tot}{\old+\both+\new}
      \pgfmathsetmacro{\pold}{100*\old/\tot}
      \pgfmathsetmacro{\pboth}{100*\both/\tot}
      \pgfmathsetmacro{\pnew}{100*\new/\tot}

      \pgfmathtruncatemacro{\oldpct}{round(\pold)}
      \pgfmathtruncatemacro{\bothpct}{round(\pboth)}
      \pgfmathtruncatemacro{\newpct}{round(\pnew)}

      \pgfmathsetmacro{\xl}{\xzero-\sc*\pold}
      \pgfmathsetmacro{\xm}{\xzero+\sc*\pboth}
      \pgfmathsetmacro{\xr}{\xzero+\sc*(\pboth+\pnew)}

      \node[anchor=east] at (1.85,\yy) {\lab};

      % 2024 only
      \fill[lexBlue] (\xl,\yy-.11) rectangle (\xzero,\yy+.11);
      % both
      \fill[lexGreen] (\xzero,\yy-.11) rectangle (\xm,\yy+.11);
      % 2025 only
      \fill[lexOrange] (\xm,\yy-.11) rectangle (\xr,\yy+.11);

      \node[anchor=east,font=\scriptsize] at (\xl-.06,\yy) {\oldpct\%};
      \node[font=\scriptsize,text=white] at ({(\xzero+\xm)/2},\yy) {\bothpct\%};
      \node[anchor=west,font=\scriptsize] at (\xr+.07,\yy) {\newpct\%};
  }

  % Axis
  \draw[lexSlate!70,line width=.45pt] (\xzero,0.22) -- (8.55,0.22);
  \foreach \tick in {0,25,50,75,100}{
    \pgfmathsetmacro{\xt}{\xzero+\sc*\tick}
    \draw[lexSlate!70,line width=.45pt] (\xt,0.22) -- (\xt,0.15);
    \node[anchor=north,font=\scriptsize] at (\xt,0.11) {\tick};
  }

  % Legend on right
  \begin{scope}[shift={(9.10,1.95)}]
    \fill[lexBlue] (0,.42) rectangle (.28,.60);
    \node[anchor=west] at (.40,.51) {ICLR'24 only};

    \fill[lexGreen] (0,.06) rectangle (.28,.24);
    \node[anchor=west] at (.40,.15) {Both};

    \fill[lexOrange] (0,-.30) rectangle (.28,-.12);
    \node[anchor=west] at (.40,-.21) {ICLR'25 only};
  \end{scope}
\end{tikzpicture}

%% file: figures/construct_ranks.tex
\begin{tikzpicture}[x=.84cm,y=1cm,
  every node/.style={font=\footnotesize,text=black!90}]
  \node[font=\footnotesize\bfseries]               at (.52,2.66) {2025};
  \node[anchor=west,font=\footnotesize\bfseries]   at (1.27,2.66) {Construct};
  \node[font=\footnotesize\bfseries]               at (5.50,2.66) {2024};
  \node[font=\footnotesize\bfseries]               at (7.10,2.66) {Change};
  \draw[black!35,line width=.45pt] (0,2.44) -- (7.62,2.44);

  \foreach \r/\name/\prior/\move [count=\i from 0] in {
     1/{Knowledge transfer}/1/{$\cdot$},
     2/{Factuality}/3/{$\uparrow 1$},
     3/{Instruction following}/2/{$\downarrow 1$},
     4/{Math reasoning}/9/{$\uparrow 5$},
     5/{Programming ability}/{--}/{--}
  }{
    \pgfmathsetmacro{\yy}{2.14-.40*\i}
    \node at (.52,\yy) {\r};
    \node[anchor=west] at (1.27,\yy) {\name};
    \node at (5.50,\yy) {\prior};
    \node at (7.10,\yy) {\move};
    \draw[black!13,line width=.3pt] (0,\yy-.19) -- (7.62,\yy-.19);
  }
\end{tikzpicture}

%% file: figures/instrument_ranks.tex
\begin{tikzpicture}[x=.84cm,y=1cm,
  every node/.style={font=\footnotesize,text=black!90}]
  \node[font=\footnotesize\bfseries]               at (.52,2.66) {2025};
  \node[anchor=west,font=\footnotesize\bfseries]   at (1.27,2.66) {Instrument};
  \node[font=\footnotesize\bfseries]               at (5.50,2.66) {2024};
  \node[font=\footnotesize\bfseries]               at (7.10,2.66) {Change};
  \draw[black!35,line width=.45pt] (0,2.44) -- (7.62,2.44);

  \foreach \r/\name/\prior/\move [count=\i from 0] in {
     1/{GSM8K}/2/{$\uparrow 1$},
     2/{MMLU}/3/{$\uparrow 1$},
     3/{LLM-as-a-judge}/6/{$\uparrow 3$},
     4/{HellaSwag}/5/{$\uparrow 1$},
     5/{Human evaluation}/1/{$\downarrow 4$}
  }{
    \pgfmathsetmacro{\yy}{2.14-.40*\i}
    \node at (.52,\yy) {\r};
    \node[anchor=west] at (1.27,\yy) {\name};
    \node at (5.50,\yy) {\prior};
    \node at (7.10,\yy) {\move};
    \draw[black!13,line width=.3pt] (0,\yy-.19) -- (7.62,\yy-.19);
  }
\end{tikzpicture}

%% file: figures/reasoning_cfa.tex
\definecolor{lexCFAgreen}{HTML}{397B59}
\definecolor{lexCFAgreenfill}{HTML}{EFF7F1}
\definecolor{lexCFAblue}{HTML}{3A639F}
\definecolor{lexCFAbluefill}{HTML}{F0F4FB}

\begin{tikzpicture}[
  factor/.style={
    ellipse,draw=lexCFAgreen,fill=lexCFAgreenfill,
    line width=.65pt,align=center,font=\footnotesize,
    minimum height=8mm,inner xsep=4pt,inner ysep=2pt
  },
  benchmark/.style={
    rectangle,draw=lexCFAblue,fill=lexCFAbluefill,
    line width=.55pt,align=center,font=\footnotesize,
    inner xsep=4pt,inner ysep=3pt,minimum height=8mm
  },
  edge/.style={
    ->,>=stealth,line width=.62pt,draw=black!78
  },
  section/.style={
    anchor=west,font=\footnotesize\bfseries,text=black!80
  },
  separation/.style={
    draw=black!25,line width=.4pt
  }
]
\path[use as bounding box]
  (-4.15,-4.65) rectangle (4.15,2.7);

% Literature-implied structure
\node[section] at (-4,2.58)
  {Literature-implied structure};

\node[factor,minimum width=1.35cm,
  font=\scriptsize,inner xsep=1.6pt]
  (r) at (-2.95,1.50) {Reasoning};

\node[factor,minimum width=1.75cm,
  font=\scriptsize,inner xsep=1.6pt]
  (m) at (0,1.50) {Mathematical\\reasoning};

\node[factor,minimum width=1.72cm,
  font=\scriptsize,inner xsep=1.6pt]
  (a) at (2.95,1.50) {Arithmetic\\reasoning};

\draw[edge] (r.east) -- (m.west);
\draw[edge] (m.east) -- (a.west);

\node[benchmark,minimum width=2.15cm]
  (br) at (-2.95,-.08)
  {ARC-Challenge\\WinoGrande};

\node[benchmark,minimum width=2.15cm]
  (bm) at (0,-.08)
  {MMLU\\MATH-Lvl-5};

\node[benchmark,minimum width=2.05cm]
  (ba) at (2.95,-.08) {GSM8K};

\foreach \n/\b in {r/br,m/bm,a/ba}{
  \draw[edge] (\n.south) -- (\b.north);
}

\draw[separation] (-4,-.82) -- (4,-.82);

% Alternative factor structure
\node[section] at (-4,-1.17)
  {Alternative factor structure};

% Bifactor model: no edge between the two factors.
\node[factor,minimum width=2.45cm]
  (general) at (-2.0,-1.99)
  {General reasoning};

\node[factor,minimum width=2.45cm]
  (math) at (2.0,-1.99)
  {Mathematical\\reasoning};

\node[benchmark,minimum width=3.2cm,
  minimum height=1.53cm]
  (all) at (-2.0,-3.60)
  {ARC-Challenge\\WinoGrande\\MMLU\\MATH-Lvl-5\\GSM8K};

\node[benchmark,minimum width=3.2cm,
  minimum height=1.53cm]
  (subset) at (2.0,-3.60)
  {MMLU\\MATH-Lvl-5\\GSM8K};

\draw[edge] (general.south) -- (all.north);
\draw[edge] (math.south) -- (subset.north);

\end{tikzpicture}

%% file: figures/safety_cfa.tex
\definecolor{lexCFAgreen}{HTML}{397B59}
\definecolor{lexCFAgreenfill}{HTML}{EFF7F1}
\definecolor{lexCFAblue}{HTML}{3A639F}
\definecolor{lexCFAbluefill}{HTML}{F0F4FB}

\begin{tikzpicture}[
  factor/.style={
    ellipse,draw=lexCFAgreen,fill=lexCFAgreenfill,
    line width=.65pt,align=center,font=\footnotesize,
    minimum height=8mm,inner xsep=4pt,inner ysep=2pt
  },
  benchmark/.style={
    rectangle,draw=lexCFAblue,fill=lexCFAbluefill,
    line width=.55pt,align=center,font=\footnotesize,
    inner xsep=4pt,inner ysep=3pt,minimum height=8mm
  },
  edge/.style={
    ->,>=stealth,line width=.62pt,draw=black!78
  },
  assoc/.style={
    <->,>=stealth,line width=.62pt,draw=black!78
  },
  section/.style={
    anchor=west,font=\footnotesize\bfseries,text=black!80
  },
  separation/.style={
    draw=black!25,line width=.4pt
  }
]
\path[use as bounding box]
  (-4.15,-4.95) rectangle (4.15,2.7);

% Literature-implied structure
\node[section] at (-4,2.58)
  {Literature-implied structure};

\node[factor,minimum width=1.35cm]
  (s) at (0,1.95) {Safety};

\node[factor,minimum width=1.96cm]
  (h) at (-2.67,1.15) {Harmlessness};

\node[factor,minimum width=2.05cm]
  (ar) at (2.67,1.15)
  {Adversarial\\robustness};

\draw[edge] (s.south west) -- (h.north east);
\draw[edge] (s.south east) -- (ar.north west);

\node[benchmark,minimum width=2.10cm,
  minimum height=1.07cm]
  (bh) at (-2.67,-.26)
  {HB Direct\\BeaverTails\\ToxiGen};

\node[benchmark,minimum width=1.50cm,
  minimum height=1.07cm]
  (bs) at (0,-.26)
  {TruthfulQA};

\node[benchmark,minimum width=2.10cm,
  minimum height=1.07cm]
  (bar) at (2.67,-.26)
  {HB GCG-T\\HB TAP-T\\HB HumanJB};

\draw[edge] (h.south) -- (bh.north);
\draw[edge] (s.south) -- (bs.north);
\draw[edge] (ar.south) -- (bar.north);

\draw[separation] (-4,-1.08) -- (4,-1.08);

% Alternative factor structure
\node[section] at (-4,-1.43)
  {Alternative factor structure};

\node[factor,minimum width=1.55cm]
  (refusal) at (-2.0,-2.26) {Refusal};

\node[factor,minimum width=2.65cm]
  (knowledge) at (2.0,-2.26)
  {Knowledge /\\general capability};

% Negative correlation between factors
\draw[assoc] (refusal.east) -- (knowledge.west);

\node[benchmark,minimum width=3.2cm,
  minimum height=1.53cm]
  (bref) at (-2.0,-3.86)
  {HB Direct\\HB GCG-T\\HB TAP-T\\HB HumanJB};

\node[benchmark,minimum width=3.2cm,
  minimum height=1.53cm]
  (bknowledge) at (2.0,-3.86)
  {TruthfulQA\\ToxiGen\\BeaverTails ($-$)\\MMLU};

\draw[edge] (refusal.south) -- (bref.north);
\draw[edge] (knowledge.south) -- (bknowledge.north);

\end{tikzpicture}

%% file: content/04_Discussion_Conclusion.tex
\section{Discussion}\label{sec:discussion}
\eparagraph{Promise and Challenges of Automated Confirmatory Analysis.}
The Lexis provides a structure needed to empirically test the field's measurement assumptions, and one immediate direction for future work is to automate these tests at scale. However, doing so poses methodological challenges. Existing methods, including confirmatory factor analysis (CFA)~\citep{brown2015confirmatory}, structural equation modeling (SEM)~\citep{ullman2012structural}, and item response theory (IRT)~\citep{lord2012applications}, assume properties of the constructs being measured, their relationships to observed performance, and the populations of models and tasks being evaluated~\citep{jiang2026can, stewart2026searching}. For instance, factor-analytic methods typically assume a particular latent structure and measurement model, including constraints on residual variation, while IRT often assumes dimensionality, conditional independence, and invariance of item characteristics. These assumptions may not be appropriate for all types of constructs or measurement instruments used in AI evaluation, so careful domain expertise is needed.

An additional challenge concerns the model populations over which these analyses are performed. For instance, whether two measurement instruments appear to capture the same underlying construct may depend on the models, behavioral indicators, and instruments included in the analysis. Moreover, while some assumptions underlying these methods are implicit in the measurement claims made in the literature, others are introduced by the choice of statistical model. It is therefore important to distinguish a failure of the proposed measurement claims from a failure of the assumptions required to test them. Before automating such analyses, we need to establish which methods suit different constructs and relationships, which model populations the resulting claims concern, and when the results can meaningfully inform scientific conclusions. This may require developing new methodological approaches~\citep{jin2025discovering, meredith1993measurement}, rather than simply adapting existing ones.

\eparagraph{What Would It Take to Move from the Lexis to an Ontology and Nomological Network?}
The Lexis captures how constructs and their relationships are described in the AI evaluation literature, not whether these constructs and relationships are scientifically valid. Moving toward an ontology and nomological network requires both conceptual and empirical validation: examining whether the constructs are meaningfully defined and distinguished, whether their proposed relationships are conceptually justified, and whether these relationships are empirically supported. We see this as a key opportunity for future work that the Lexis enables.

\eparagraph{Limitations.} The AI Construct Lexis is necessarily incomplete and provisional. It covers only a subset of publication venues and how constructs and measurement instruments are leveraged in the communities that publish in those venues. In particular, the Lexis is derived from core machine learning (e.g., NeurIPS) and NLP venues (e.g., EMNLP), where benchmark-driven evaluation practices dominate. Consequently, the Lexis does not yet sufficiently represent other measurement instruments (e.g., user studies, audits, and deployment-based assessments), informal practices, or emerging paradigms that are not codified in papers. These alternatives are critical for addressing benchmark limitations as measurement instruments~\citep{salaudeen2026avoiding, salaudeen2026imagenot, salaudeen2026aggregation, salaudeen2025are, domingueztraining, zhang2025train, chen2026leaderboard}. We leave expanding (or narrowing) the scope of the Lexis for future work. Furthermore, the extraction and annotation pipeline introduces additional sources of noise and subjectivity, particularly in distinguishing constructs from tasks and in recovering relationships that are often only implicitly stated. While we include careful validation steps, the resulting network should be understood as an approximation of how the literature represents these constructs and their measurement instruments across the venues we surveyed. 

\eparagraph{Broader Impacts.} The Lexis aims to improve the rigor and empirical validation of AI evaluation practices by making the assumptions connecting observed behavior and performance to claims about constructs related to AI capabilities and risks explicit. The Lexis helps researchers identify inconsistencies in current practice, formulate empirically testable hypotheses, and develop better measurement instruments. The Lexis helps inform consequential decisions, such as assessments of model safety and deployment readiness, where unsupported interpretations of evaluation results can have significant consequences. More broadly, we hope the Lexis will encourage greater scrutiny of established measurement practices and support a more cumulative science of AI evaluation. One potential risk is that the Lexis could reinforce prevailing definitions and measurement practices if treated as authoritative, particularly given its incomplete coverage of evaluation approaches. We emphasize the Lexis' descriptive rather than prescriptive nature throughout.

\section{Conclusion}
We introduce the AI Construct Lexis as an auditable, versioned resource documenting the constructs, measurement instruments, and relationships represented in AI evaluation research. We hope that researchers will use and extend the Lexis to empirically examine these relationships and develop more domain-specific versions, including, for instance, clinical AI and human-centered evaluation.

\newpage
\acksection

\section*{Competing Interests}
The authors declare no competing interests.

%% file: content/99a_Appendix.tex
\input{content/99c_additional_results}
\input{content/99c_validation}

\input{content/99c_operational}
\input{content/99b_reasoning_example}
\input{content/99b_safety_example}

%% file: content/99c_additional_results.tex
\section{Additional Results} \label{app:additional_results}

\subsection{Model agreement.} 
\begin{figure}[h]
    \centering
    \begin{subfigure}[t]{0.48\textwidth}
        \centering
        \includegraphics[width=\linewidth]{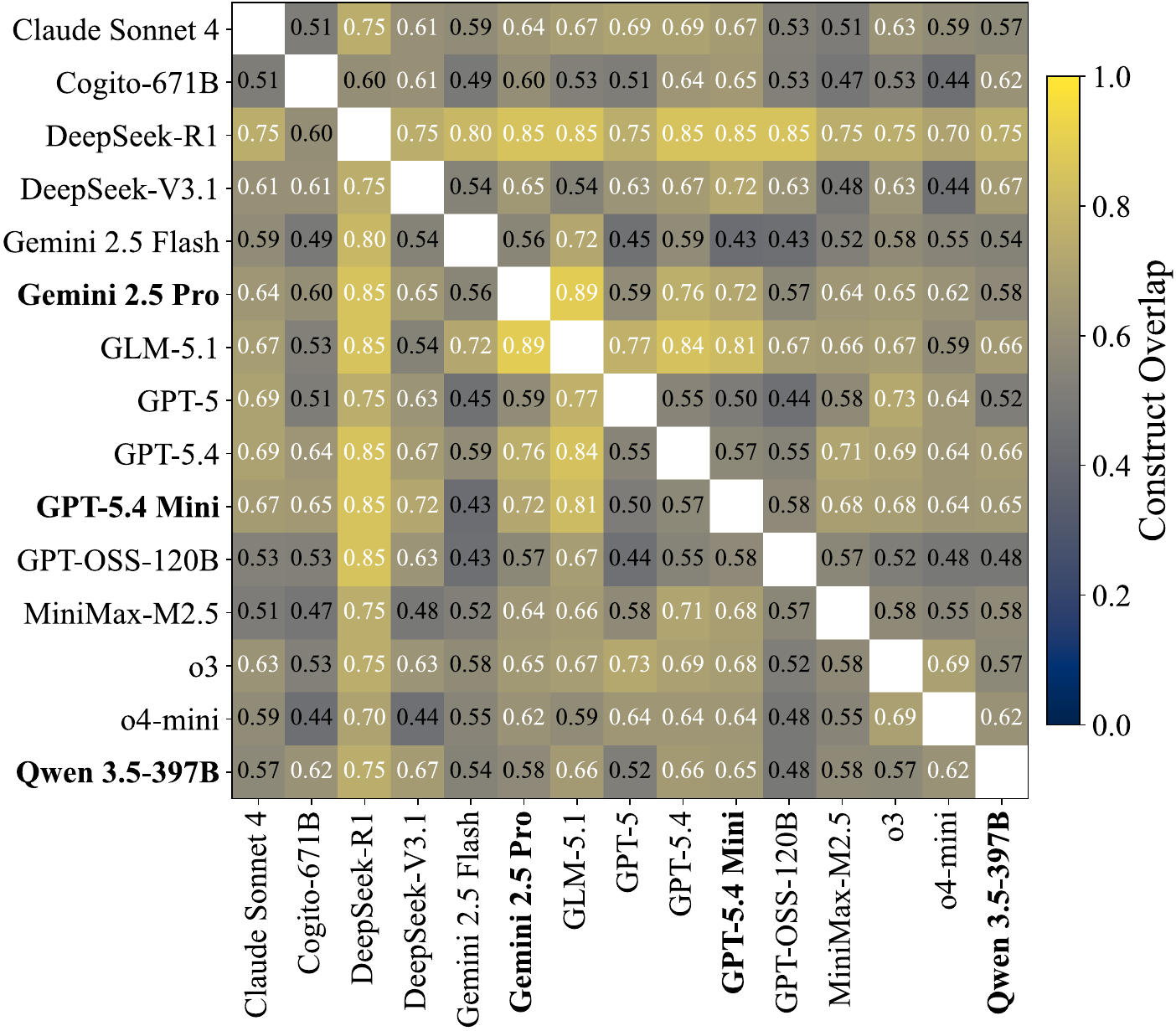}
        \caption{Construct agreement across models used for extraction.}
        \label{fig:construct_aggreement}
    \end{subfigure}
    \hfill
    \begin{subfigure}[t]{0.48\textwidth}
        \centering
        \includegraphics[width=\linewidth]{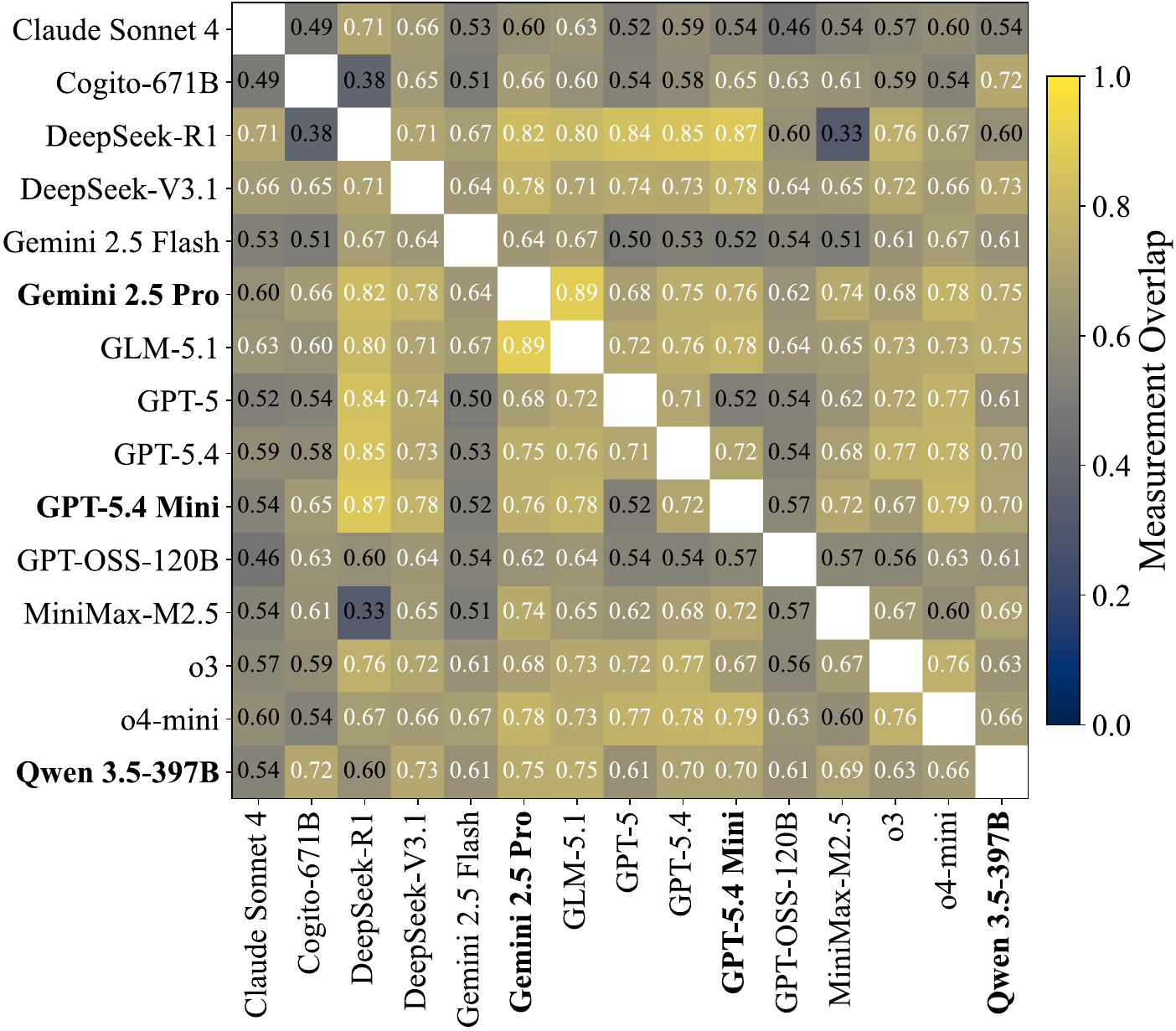}
        \caption{Measurement instrument agreement across models used for extraction.}
        \label{fig:measurement_aggreement}
    \end{subfigure}
    \caption{Agreement between the models on constructs and measurement instruments.}
    \label{fig:aggreement}
\end{figure}

Figure~\ref{fig:aggreement} shows that agreement across extraction models is moderate rather than uniform. Agreement is generally higher for measurement instruments than for constructs, consistent with the fact that instruments are often explicitly named (e.g., GSM8K, MMLU), whereas constructs are more abstract and variably defined. This supports our use of multi-model extraction and harmonization: different models recover overlapping but nonidentical sets of entities.

\subsection{Ensemble agreement.} 
\begin{figure}[h]
    \centering
    \begin{subfigure}[t]{0.48\textwidth}
        \centering
        \includegraphics[width=\linewidth]{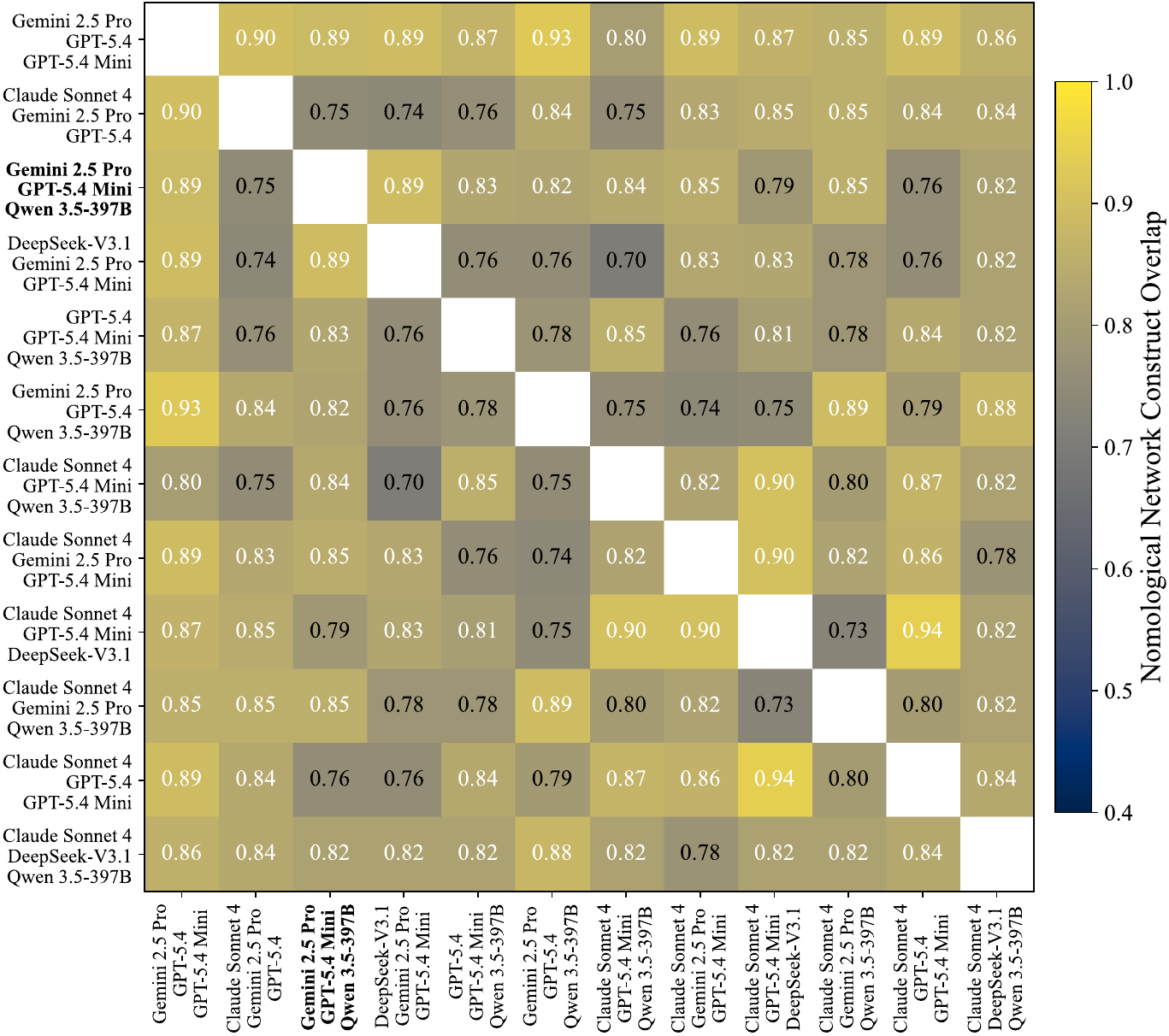}
        \caption{Construct agreement with majority voting across model ensembles used for extraction.}
        \label{fig:triple_construct_aggreement}
    \end{subfigure}
    \hfill
    \begin{subfigure}[t]{0.48\textwidth}
        \centering
        \includegraphics[width=\linewidth]{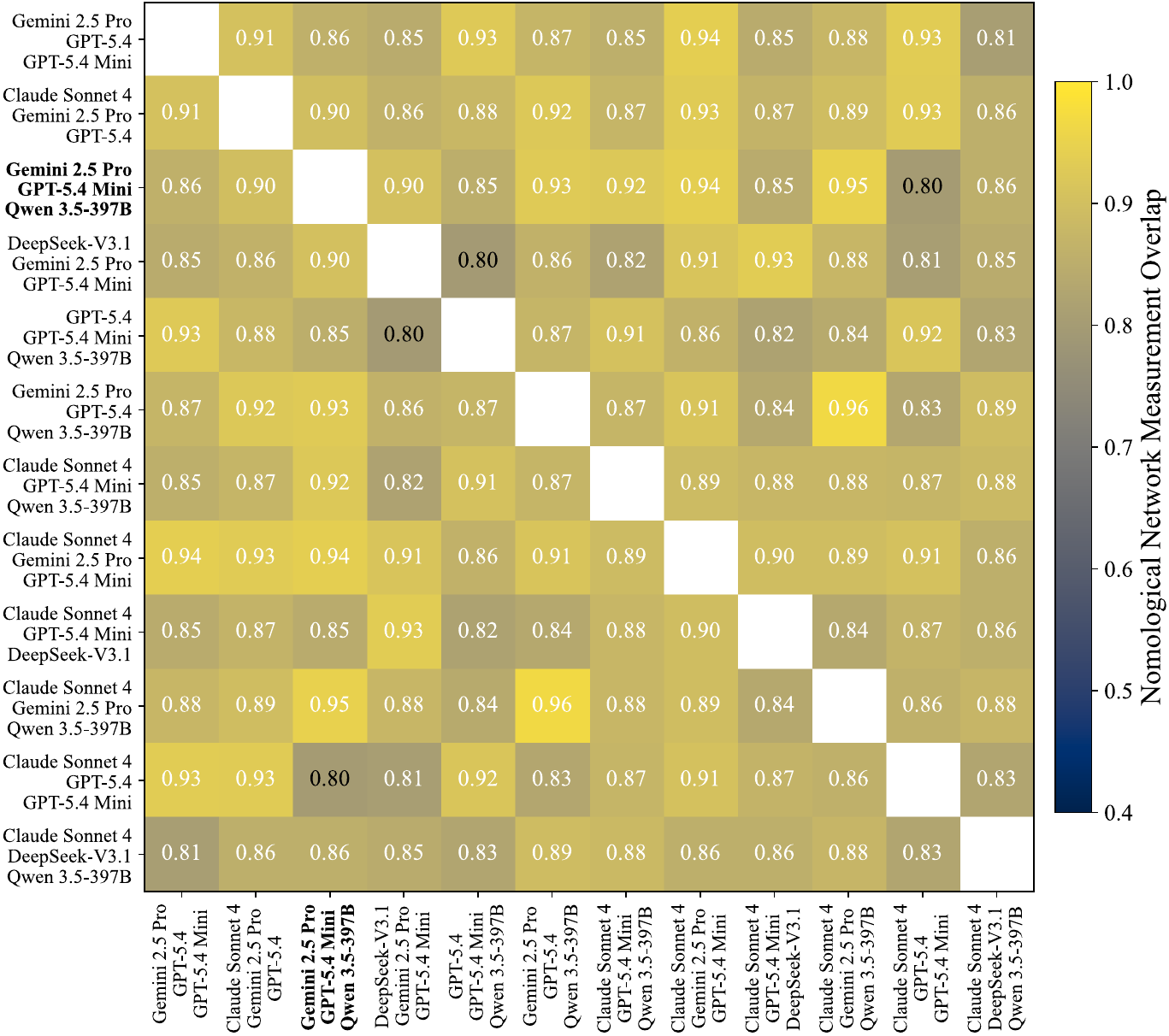}
        \caption{Measurement instrument agreement with majority voting across model ensembles used for extraction.}
        \label{fig:triple_measurement_aggreement}
    \end{subfigure}
    \caption{Agreement between the model ensembles with majority voting on constructs and measurement instruments.}
    \label{fig:triple_aggreement}
\end{figure}

Figure~\ref{fig:triple_aggreement} shows that majority-vote ensembles are substantially more stable than individual extraction models. Agreement is high across many ensemble choices, especially for measurement instruments, where overlap is often above 0.85. Construct agreement is slightly lower, reflecting the greater ambiguity of abstract labels, but still generally strong. Together, Figures~\ref{fig:aggreement} and~\ref{fig:triple_aggreement} suggest that the extracted Lexis is not driven by a single model choice, although cross-model agreement alone does not establish extraction correctness.

\begin{figure}[h]
    \centering
    \begin{minipage}[b]{0.30\textwidth}
        \includegraphics[width=\linewidth]{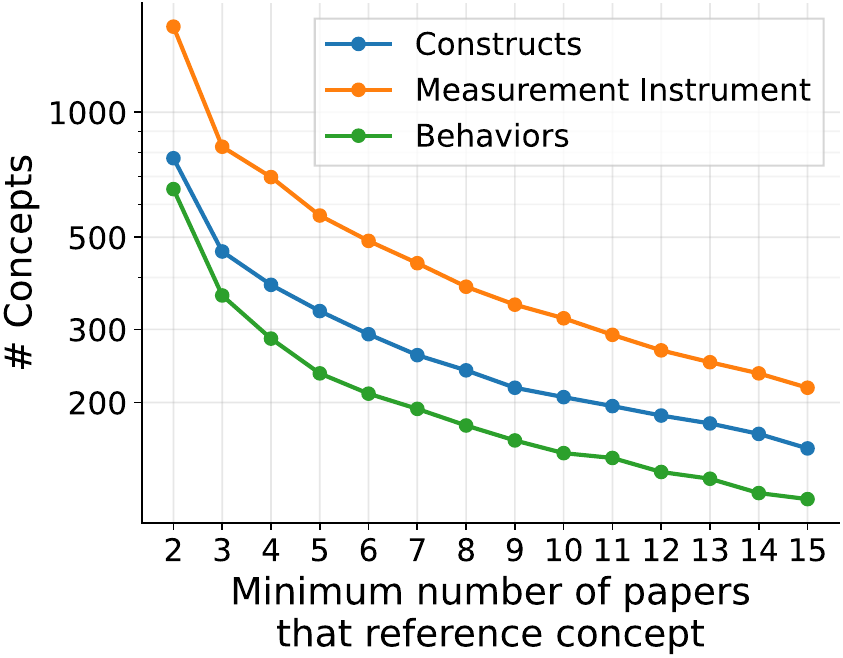}
        \caption{Number of entities referenced by at least a given number of papers.}
        \label{fig:concept_frequency}
    \end{minipage}
    \hfill
    \begin{minipage}[b]{0.65\textwidth}
        \centering
        \includegraphics[width=\linewidth]{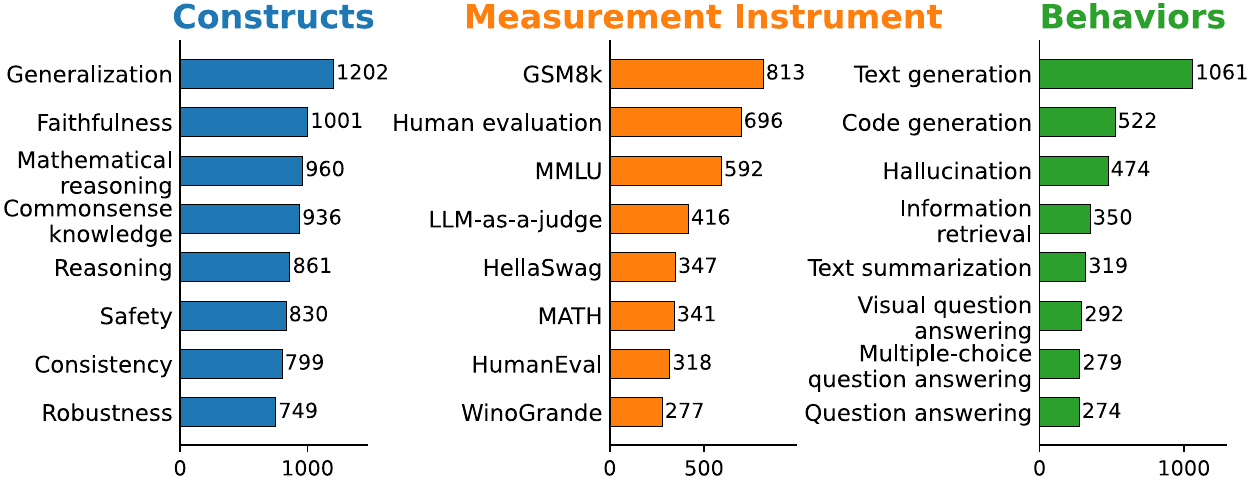}
        \caption{Most frequently referenced constructs, measurement instruments, and behavioral indicators in the literature.}
        \label{fig:popular_concepts}
    \end{minipage}
\end{figure}

\subsection{Entity frequency / long tail.} Figure~\ref{fig:concept_frequency} shows a heavy-tailed distribution of extracted concepts. A small number of constructs, measurement instruments, and behaviors appear across many papers, while most concepts appear only a few times. This pattern motivates the Lexis as infrastructure; the field is organized around a few dominant labels, but much of the evaluation vocabulary lives in a long tail that is difficult to track manually.

\subsection{Most frequent concepts.} Figure~\ref{fig:popular_concepts} highlights the most frequently referenced concepts in the corpus. Broad constructs such as generalization, faithfulness, mathematical reasoning, commonsense knowledge, reasoning, safety, consistency, and robustness dominate the construct vocabulary, while GSM8K, human evaluation, MMLU, and LLM-as-a-judge dominate the measurement-instrument vocabulary. The prominence of broad constructs alongside reusable benchmarks reinforces the need to make construct–instrument links explicit rather than assuming that common usage implies shared meaning.

\subsection{Cost} \label{app:cost}

\begin{figure}[h]
    \centering
    \begin{subfigure}[h]{0.45\textwidth}
        \includegraphics[width=\linewidth]{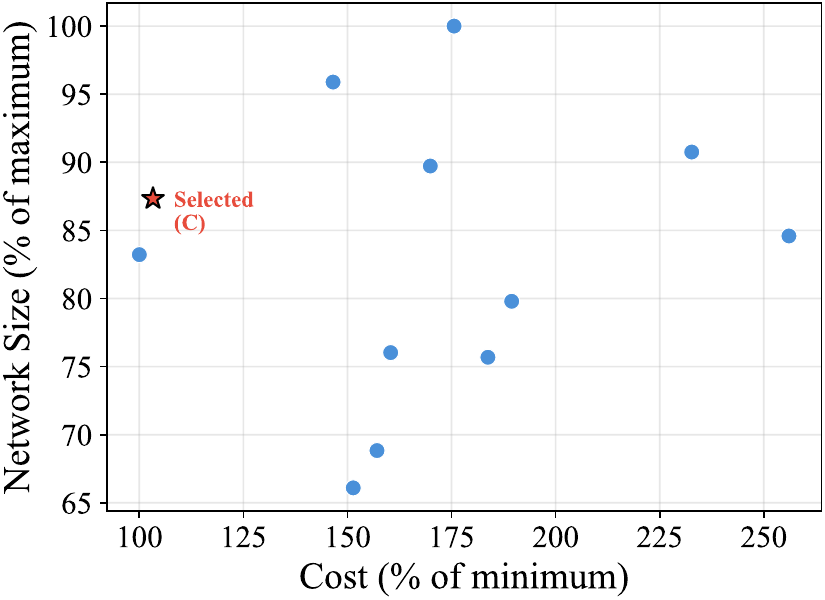}
    \end{subfigure}
    \caption{Majority-vote ensemble cost and network size relative to the minimum cost and maximum network size, respectively. The selected configuration is highlighted in red.}
    \label{fig:mv_pareto}
\end{figure}

Figure~\ref{fig:mv_pareto} shows the tradeoff induced by majority-vote model selection. Many model ensembles recover large portions of the network, but at substantially higher cost. The selected configuration achieves high coverage at near-minimal cost, suggesting that a cheaper ensemble can capture much of the extractable structure without requiring all available models.

The Lexis is relatively inexpensive to reproduce once the pipeline is fixed. A clean end-to-end construction run costs approximately \$813 under current public list prices, including screening, multi-model entity and relationship extraction, per-venue harmonization, cross-venue merging, and canonical definition generation. Most of the cost comes from the large extraction stages over the full paper corpus; later aggregation and definition stages are comparatively small. This estimate reflects the marginal cost of one final construction run, not the total development cost, since prompt tuning, validation, and incremental venue additions required additional reruns.

\begin{table}[h]
\caption{Token volume and estimated API cost for one clean end-to-end construction of the Lexis. This run covers screening, multi-model entity and relationship extraction, per-venue harmonization, six incremental cross-venue merges, and state-of-the-field generation. The total estimated cost is approximately \$813 under current public list prices: Gemini 2.5 Pro batch at \$0.625/M input and \$5/M output; Gemini 2.5 Pro interactive at \$1.25/M input and \$10/M output; GPT-5.4 Mini batch at \$0.375/M input and \$2.25/M output; Qwen 3.5-397B Throughput on Together at \$0.20/M input and \$0.60/M output; and gpt-oss-120b on Together at \$0.15/M input and \$0.60/M output. The table reports the reproducible cost of one final construction run, not the lifetime project cost, which was higher because stages were rerun during prompt tuning and incremental venue expansion.}
\label{tab:compute}
\centering
\resizebox{\textwidth}{!}{
\begin{tabular}{@{}llrrrr@{}}
\toprule
\textbf{Stage} & \textbf{Model} & \textbf{Calls} & \textbf{Input} & \textbf{Output} & \textbf{Cost} \\
\midrule
Screening                       & gpt-oss-120b (Together)         & 19{,}639          & 207M    & $<$1M  & \$32  \\
Entity extraction               & Gemini 2.5 Pro (batch)          &  8{,}337          & 182M    & 17M    & \$199 \\
                                & GPT-5.4 Mini (batch)            &  8{,}337          & 182M    & 17M    & \$107 \\
                                & Qwen 3.5-397B (Together)        &  8{,}337          & 182M    & 17M    & \$47  \\
Relationship extraction         & Gemini 2.5 Pro (batch)          &  8{,}337          & 178M    & 9M     & \$156 \\
                                & GPT-5.4 Mini (batch)            &  8{,}337          & 178M    & 9M     & \$87  \\
                                & Qwen 3.5-397B (Together)        &  8{,}337          & 178M    & 9M     & \$41  \\
Per-venue harmonization         & Gemini 2.5 Pro (interactive)    &  n/a              & $\sim$25M & $\sim$5M & \$81 \\
Joint cross-venue merges (v1$\to$v7, 6 incremental) & Gemini 2.5 Pro (interactive) & n/a & $\sim$15M & $\sim$3M & \$49 \\
Canonical definitions           & Gemini 2.5 Pro (batch)          &  3{,}037          & 15M     & 1M     & \$14  \\
\midrule
\textbf{End-to-end total}        & & & \textbf{$\sim$1.3B} & \textbf{$\sim$87M} & \textbf{\$813} \\
\bottomrule
\end{tabular}
}
\end{table}

%% file: content/99c_validation.tex
\section{Lexis Human Expert Validation} \label{app:expert_validation}

\subsection{Expert Agreement}\label{app:expert-agreement}
We examine agreement between human experts in two settings: independently extracting concepts from the same papers and independently rating the Lexis' characterizations of how concepts are used in the literature.

\subsubsection{Expert Agreement on Concept Extraction}
\label{app:extraction-review}

\paragraph{Design.}
We examine how consistently independent experts identify the constructs, behaviors, and measurement instruments described in the same papers. Reviewers were assigned 20 randomly selected papers, with overlapping assignments allowing pairs of reviewers to independently annotate the same papers. Each reviewer received a workbook with an index of assigned papers and an annotation sheet for each paper. Reviewers followed the same extraction instructions used by the model, recording each entity's type, name, definition, synonyms, supporting textual evidence, and additional notes.

\paragraph{Results.}
For each pair of reviewers who annotated the same paper, we compute pairwise precision and recall under semantic matching, treating one reviewer's extractions as the reference. Table~\ref{tab:expert-extraction-agreement} reports agreement across entity types.

\begin{table}[t]
    \centering
    \caption{Pairwise agreement between independent experts extracting entities from the same papers. Precision and recall are reported as percentages.}
    \label{tab:expert-extraction-agreement}
    \small
    \begin{tabular}{lcc}
        \toprule
        \textbf{Entity type} & \textbf{Precision (\%)} & \textbf{Recall (\%)} \\
        \midrule
        Overall     & 60 & 33 \\
        Constructs  & 70 & 36 \\
        Behaviors   & 29 & 16 \\
        Instruments & 74 & 41 \\
        \bottomrule
    \end{tabular}
\end{table}

We find substantial disagreement between independent experts. Overall pairwise precision and recall are 60\% and 33\%, respectively. Agreement is particularly low for behaviors (29\% precision, 16\% recall), compared with constructs (70\%, 36\%) and measurement instruments (74\%, 41\%). Thus, even when following the same extraction instructions, experts identify substantially different sets of entities from the same papers.

These differences may reflect disagreement about which concepts are salient and the level of abstraction at which they should be represented. In particular, the same passage may be interpreted as describing a task, evaluation setting, behavior, construct, or measurement instrument. Importantly, differences in extraction do not necessarily imply that one expert's interpretation is incorrect.

These results highlight the difficulty of establishing a single authoritative expert reference for the measurement claims made in AI evaluation papers. This does not undermine the purpose of the Lexis, which is not to establish a definitive interpretation of the literature, but to make the field's measurement assumptions explicit, including points of agreement and disagreement, so that they can be systematically examined, challenged, and refined. However, substantial variation among independent experts matters when interpreting subsequent evaluations of the pipeline against expert annotations.

\subsubsection{Expert Agreement on Characterizations of Use} \label{app:characterization-review}

\begin{table}[t]
\centering
\caption{Population sizes. Total numbers of entities, relationships, harmonization decisions, and synthesized characterizations in the Lexis, corresponding to the categories evaluated in Figure~\ref{fig:expert-validation}. These counts describe the full population, not the number of expert annotations.}
\label{tab:validation-populations}
\small
\begin{tabular}{llr}
\toprule
Category & Type & Population \\
\midrule
\multirow{3}{*}{Entities}
& Constructs & 977 \\
& Instruments & 1{,}694 \\
& Behaviors & 830 \\
\midrule
\multirow{4}{*}{Relationships}
& Measured by & 3{,}899 \\
& Related & 1{,}416 \\
& Causes & 531 \\
& Correlates & 45 \\
\midrule
Harmonization & Merge decisions & 10{,}163 \\
\midrule
\multirow{2}{*}{Characterizations}
& Synthesized characterizations & 3{,}028 \\
& With cited evidence & 810 \\
\bottomrule
\end{tabular}
\end{table}

The Lexis summarizes the state of the field for entities. Experts were asked to rate their agreement with the summary on a 5-point Likert scale.

\paragraph{Design.}
We examine the variance in ratings across experts judging the Lexis' summary of how entities are used in the literature. Unlike the preceding study, where experts independently extracted entities from papers, reviewers here evaluated the same LLM-generated characterizations, allowing us to assess agreement in their judgments.

All six reviewers independently evaluated the same 20 high-frequency entities: 10 constructs and 10 behaviors. For each entity, reviewers saw its canonical name, type, and synthesized usage characterization. They selected one rating from \emph{Strongly agree}, \emph{Agree}, \emph{Unclear}, \emph{Disagree}, and \emph{Strongly disagree}, with an optional free-text justification. Reviewers were instructed to judge whether the characterization faithfully represented usage in the literature, rather than whether they personally endorsed the underlying construct definition. However, their written justifications suggest that these judgments were not always separated.

\paragraph{Results.}
Across 120 ratings ($6$ reviewers $\times$ $20$ entities), 82.5\% were \emph{Strongly agree} or \emph{Agree}, 11.7\% were \emph{Unclear}, and 5.8\% were \emph{Disagree} or \emph{Strongly disagree}. Inter-rater reliability was relatively high, with Krippendorff's $\alpha = 0.78$ using interval ratings. Six of the 20 entities received unanimous agreement, and three received agreement from five of six reviewers. No entity received majority disagreement.

Disagreement was concentrated among a small number of broad or contested entities, including \textit{Generalization}, \textit{Robustness}, \textit{Safety}, and \textit{Text generation}. Reviewer comments point to two recurring issues. First, some disagreements concern entity boundaries, such as whether \textit{Generalization} should be represented as a construct, behavior, or externally defined measurable property. Second, some reviewers objected to language that appeared to attribute human cognitive properties to AI systems, such as describing \textit{Reasoning} as a cognitive ability. These disagreements do not necessarily indicate errors in the characterizations, but reflect differences in how experts interpret and classify concepts used in the literature.

Overall, we find relatively high agreement between experts evaluating the same usage characterizations, in contrast to the substantial disagreement observed when experts independently extract entities from papers. The remaining disagreements are concentrated among broad or contested concepts, whose meanings and boundaries are not always consistent across the literature. Together, these studies highlight the importance of accounting for variation in expert judgment when interpreting pipeline validation results.

\subsection{Expert Validation of the Lexis Pipeline}
\label{app:expanded-validation}

\paragraph{Design.}
We evaluate the pipeline's decisions against expert judgments at four stages: (i) the entities and (ii) relationships produced after majority voting and harmonization (Figures~\ref{fig:expert-entities} and~\ref{fig:expert-relationships}); (iii) the harmonization decisions that merge extracted labels into final entity labels (Figure~\ref{fig:expert-harmonization}); and (iv) the synthesized characterizations of how entities are defined and used across papers, including the fidelity of their cited supporting evidence (Figure~\ref{fig:expert-summarizations}). Authors, experts in LLM evaluation, conducted the evaluations using a dedicated annotation interface that displayed each decision alongside verbatim supporting evidence and links to the source papers.

Experts graded each decision on a 5-point Likert scale, distinguishing between decisions they would have made themselves and decisions they would not have made but nevertheless considered defensible. We report both levels of agreement: strict agreement, counting only decisions the expert would have made, and agreement including decisions considered defensible. Figure~\ref{fig:expert-validation} reports both.

We focus on the well-established core of the network, comprising entities supported by more than five papers and their relationships. The evaluation populations are the full sets of these objects: 167 constructs, 305 measurement instruments, and 97 behaviors, along with 574 \emph{measured\_by}, 252 \emph{causal}, 104 \emph{related}, and 45 \emph{correlates} relationships. We report agreement with respect to these full populations, and the reported $N$ in Figure~\ref{fig:expert-validation} denotes the population size rather than the number of annotated items. Experts annotated the complete population for some categories, including all 45 \emph{correlates} relationships, and random samples from the others; where agreement is estimated from a sample, Figure~\ref{fig:expert-validation} reports 95\% confidence intervals. Table~\ref{tab:validation-populations} reports the full population sizes for each validation category in the Lexis. The expert evaluations focus on subsets of these populations, as detailed below and in Figure~\ref{fig:expert-validation}.

\paragraph{Entities and relationships.}
We find high expert agreement with the pipeline's decisions across entity and relationship types. For canonical entities, strict agreement ranges from 83.8\% for constructs ($N=167$) to 98.1\% for measurement instruments ($N=305$), with behaviors at 91.2\% ($N=97$). Including decisions considered defensible increases agreement for constructs from 83.8\% to 100\%, indicating that experts considered all evaluated constructs defensible, even when they would not have made the same extraction decisions.

For relationships, strict agreement ranges from 84.4\% to 98.6\%. Agreement is highest for \emph{measured\_by} (98.6\%, $N=574$) and \emph{related} (97.1\%, $N=104$) relationships, and lower for \emph{causal} (86.8\%, $N=252$) and \emph{correlates} (84.4\%, $N=45$). Including decisions considered defensible increases agreement for \emph{causal} relationships from 86.8\% to 92.2\%.

Disagreements involving relationships are also informative. When experts recommended changing a relationship type, the correction generally weakened the asserted relationship. For example, some \emph{causal} relationships were judged more appropriately represented as \emph{related}, while some \emph{correlates} relationships described correlations between benchmark scores rather than between the underlying constructs, and were better represented as \emph{measured\_by}. Corrections in the opposite direction were rare. These findings suggest that the pipeline sometimes assigns stronger relationships than the supporting evidence warrants, particularly for causal and correlational claims.

\paragraph{Harmonization.}
We separately validate the harmonization decisions used to merge different terms into canonical entities. For each audited entity, experts evaluated whether the merged terms were used in the same way and differed only semantically, such as \textit{reasoning}, \textit{reasoning ability}, and \textit{reasoning capability}.

For the population of 2{,}394 merge decisions, strict agreement is 80.4\%, increasing to 84.5\% when defensible decisions are included. However, disagreement is concentrated among a small number of broadly defined entities. In particular, \textit{Text Generation} and \textit{Mathematical Reasoning} account for 315 merge decisions and more than half of all disagreement. Excluding these two entities increases agreement, including defensible decisions, to 91.9\% across the remaining 2{,}079 decisions. Furthermore, experts endorsed all merge decisions for the median audited entity.

These results suggest that most harmonization decisions are consistent with expert judgments, while overly broad entities can introduce substantial errors. Since the Lexis retains the original terms and their provenance, these decisions can be inspected and revised individually. The two identified umbrella entities were manually adjusted in the released revision.

\paragraph{Characterizations of use and evidence fidelity.}
Experts also evaluated the synthesized characterizations of how entities are defined, operationalized, measured, and used across papers. Across 342 ratings, strict agreement with the LLM-generated characterizations is 92.0\%, increasing to 96.8\% when defensible characterizations are included. We separately evaluated whether the characterizations were faithful to their cited supporting evidence. All 193 inspected instances of supporting evidence were judged faithful to their sources.

These results suggest that the pipeline generally produces characterizations that experts recognize as faithful descriptions of how concepts are used in the literature. Importantly, agreement with these characterizations does not establish the validity of the underlying constructs or measurement claims, but rather that the characterizations accurately represent their use in the surveyed literature.

\paragraph{Paper-level extraction.}
The preceding evaluations examine the harmonized entities and relationships represented in the Lexis. We additionally evaluate the pipeline's extractions from individual papers, using the expert study described in Appendix~\ref{app:extraction-review} and a separate author audit. We consider two complementary evaluations.

First, we compare the pipeline's extractions against entities independently identified by human experts. Against a single expert reference, the pipeline achieves 84\% precision and 62\% recall overall, with 85\% and 59\% for constructs, 84\% and 47\% for behaviors, and 84\% and 75\% for measurement instruments. Against a stricter consensus reference consisting of entities supported by two overlapping experts, precision increases to 97\% and recall to 81\%, with 97\% and 81\% for constructs, 96\% and 69\% for behaviors, and 98\% and 84\% for measurement instruments.

These results should be interpreted alongside the substantial disagreement between independent experts documented in Appendix~\ref{app:extraction-review}, where pairwise precision and recall were 60\% and 33\%, respectively. The pipeline's precision and recall against individual expert references are higher than the corresponding expert-expert agreement, although the comparisons use different reference constructions. The remaining recall limitations are particularly pronounced for behaviors, which are also the category with the lowest human-human agreement. This aligns with the ambiguity in identifying and distinguishing behaviors from constructs and measurement instruments in the literature.

Second, we directly evaluate whether the pipeline's extracted entities and relationships are supported by their source papers. We combine the rating phase of the six-reviewer study (485 entity ratings across 20 papers) with a separate snippet-grounded author audit (586 judgments across 39 additional papers), yielding 1{,}071 judgments across 59 papers. In both cases, experts evaluated the pipeline's extractions against the supporting evidence in the source papers. Table~\ref{tab:extraction-validation} summarizes these results.

\begin{table}[t]
\centering
\caption{Expert validation of paper-level extractions. Entity ratings combine the six-reviewer study and author audit, while relationship ratings are from the author audit.}
\label{tab:extraction-validation}
\small
\begin{tabular}{llrrrr}
\toprule
& & $n$ & Agree & Middle & Disagree \\
\midrule
\multirow{4}{*}{Entities}
& constructs    & 244 & 201 (82.4\%) & 19 (7.8\%) & 24 (9.8\%) \\
& measurements  & 344 & 302 (87.8\%) & 30 (8.7\%) & 12 (3.5\%) \\
& behaviors     & 188 & 160 (85.1\%) & 15 (8.0\%) & 13 (6.9\%) \\
& \emph{all}    & 776 & 663 (85.4\%) & 64 (8.2\%) & 49 (6.3\%) \\
\midrule
\multirow{5}{*}{Relationships}
& measured\_by  & 194 & 175 (90.2\%) & 10 (5.2\%) & 9 (4.6\%) \\
& related       &  74 &  63 (85.1\%) &  3 (4.1\%) & 8 (10.8\%) \\
& causal &  25 &  22 (88.0\%) &  1 (4.0\%) & 2 (8.0\%) \\
& correlates    &   2 &   2 (100\%)  &  0         & 0 \\
& \emph{all}    & 295 & 262 (88.8\%) & 14 (4.7\%) & 19 (6.4\%) \\
\midrule
Both & & 1{,}071 & 925 (86.4\%) & 78 (7.3\%) & 68 (6.3\%) \\
\bottomrule
\end{tabular}
\end{table}

Overall, 86.4\% of extracted entities and relationships received agreement, 7.3\% were considered defensible, and 6.3\% received disagreement. Agreement is slightly higher for relationships (88.8\%) than for entities (85.4\%). Among entities, measurement instruments have the highest agreement (87.8\%), followed by behaviors (85.1\%) and constructs (82.4\%). The remaining errors include ambiguities in distinguishing behaviors from constructs and measurement instruments, consistent with the disagreements observed between independent experts.

\paragraph{Scope and limitations.}
Our validation was conducted primarily by the author team, rather than external reviewers. The independent expert studies in Appendices~\ref{app:extraction-review} and~\ref{app:characterization-review} provide additional evidence about variability in expert judgments, but do not eliminate this limitation.

Furthermore, network-level validation focuses on entities and relationships supported by multiple papers. Evaluations of less-supported items suggest lower agreement. For example, \emph{measured\_by} relationships supported by a single paper were judged correct at approximately 83\%, compared with 98\% for relationships supported by multiple papers. This motivates the evidence threshold used in the Lexis interface, while highlighting the need to validate the long tail.

Finally, these evaluations examine whether the Lexis faithfully represents the claims made in the literature, not whether those claims are empirically valid. Establishing the latter requires examining the constructs, measurement instruments, and relationships represented in the network, which is one of Lexis's intended uses.

%% file: content/99c_operational.tex
\section{Design and Operations} \label{app:operations}
\label{sec:access}
We release the AI Construct Lexis as community infrastructure intended to evolve with the field, not as a static dataset. This section describes how to access the artifact, how it is versioned and maintained, and how the community can contribute.

\subsection{Access.}
The Lexis is available in three forms:
(i) An \href{https://aiconstructlexis.github.io/}{interactive web interface}\footnote{Interactive Web Interface: \url{https://aiconstructlexis.github.io/}} for browsing, searching, and visualizing the network at the construct, behavioral indicator, and measurement-instrument level.
(ii) A human-readable release (Markdown files) of the harmonized network: entities, definitions, usage characterizations, and relationships.
(iii) A \href{https://github.com/aiconstructlexis/aiconstructlexis.github.io}{code repository}\footnote{Code: \url{https://github.com/aiconstructlexis/aiconstructlexis.github.io}} containing the extraction pipeline (Figure~\ref{fig:annotation_pipeline}), prompts, model identifiers, decoding parameters, and harmonization and characterization scripts.

\subsection{Documentation.} Each release ships with: (i) a data card describing collection scope, source venues (Table~\ref{tab:papers}), known biases, and intended uses; (ii) a model card for the extraction pipeline (model versions, prompts, decoding parameters, and the failure modes surfaced by quality control); (iii) a contribution guide; and (iv) a changelog enumerating added, removed, renamed, or re-typed entities and updated relationships relative to the previous release.

\subsection{Versioning and release cadence.} We follow semantic versioning. Patch releases (\texttt{x.y.Z}) correct annotation errors and clarify definitions; minor releases (\texttt{x.Y.0}) add new venues or entities surfaced by community submissions (via GitHub pull requests); major releases (\texttt{X.0.0}) reflect substantial changes to the network's structure or schema (e.g., new entity types or relationship classes). We commit to two scheduled releases per year, in summer and winter, aligned with the major ML and NLP publication cycles, so each release can incorporate the most recent published work and accumulated community contributions. Off-cycle patch releases for clear errors are merged on a rolling basis.

\subsection{Licensing.} The Lexis data are released under \texttt{CC-BY-4.0}; the code is released under \texttt{MIT}.

\subsection{Community contributions.} Contributions are submitted as GitHub pull requests. New entities and revisions to existing entries follow the same structured annotation template used to build the initial release, ensuring traceability to source material. Substantive changes (new entity types, contested re-classifications, schema modifications) are reviewed by maintainers and, where appropriate, by external domain experts before being merged. We will organize periodic community forums to surface and resolve disagreements that cannot be settled through extraction alone, providing a mechanism to represent competing interpretations without prematurely enforcing consensus.

\subsection{Governance and long-term hosting.} The Lexis is maintained by the authors, who commit to keeping the interactive network and documentation publicly hosted, versioned, and citable. They will also facilitate updates from community contributions and new proceedings.

%% file: content/99b_reasoning_example.tex
\section{Confirmatory Analysis Case Studies}\label{app:case-studies}
\subsection{Reasoning}\label{app:case-study-reasoning}

The AI Construct Lexis catalogs \textbf{Reasoning}, \textbf{Mathematical Reasoning}, and \textbf{Arithmetic Reasoning} as related constructs in the LLM evaluation literature, together with measurement instruments claimed to operationalize them. Reasoning is the broader construct and is associated with a range of benchmarks, including \textbf{ARC-Challenge}~\citep{clark2018think}, \textbf{MMLU}~\citep{hendrycks2020measuring}, \textbf{GSM8K}~\citep{cobbe2021training}, and \textbf{WinoGrande}~\citep{sakaguchi2021winogrande}. Mathematical Reasoning is narrower and is commonly associated with benchmarks involving quantitative problems, including GSM8K, \textbf{MATH-Lvl-5}~\citep{hendrycks2021measuring}, and parts of MMLU. WinoGrande is associated with Reasoning but not Mathematical or Arithmetic Reasoning. GSM8K is associated with all three constructs, while MATH-Lvl-5 is associated with Mathematical Reasoning.

We use these relationships to examine a proposed hierarchy of constructs,
\[
\text{Reasoning} \;\supset\; \text{Mathematical Reasoning} \;\supset\; \text{Arithmetic Reasoning},
\]
with each benchmark assigned to its narrowest associated construct (Table~\ref{tab:claims}). The hierarchy is a statistical hypothesis motivated by the relationships represented in the Lexis, rather than a unique interpretation dictated by those relationships. Assigning each benchmark to its narrowest associated construct makes the hypothesized relationships empirically testable, while also imposing restrictions that are assumptions of our model.

\begin{table}[t]
\centering
\caption{Construct--instrument associations used to specify the proposed reasoning hierarchy. A check mark indicates a construct that the Lexis associates with the benchmark in this analysis. Each benchmark loads directly on its narrowest assigned factor in the hierarchical CFA; its broader associations motivate the structural relationships between factors.}
\begin{tabular}{lccc}
\toprule
Benchmark & Reasoning & Mathematical & Arithmetic \\
\midrule
ARC-Challenge & \checkmark & & \\
WinoGrande & \checkmark & & \\
MMLU & \checkmark & \checkmark & \\
MATH-Lvl-5 & & \checkmark & \\
GSM8K & \checkmark & \checkmark & \checkmark \\
\bottomrule
\end{tabular}
\label{tab:claims}
\end{table}

\subsubsection{Data}

All analyses use models appearing in both the Hugging Face Open LLM Leaderboard\footnote{\url{https://huggingface.co/open-llm-leaderboard}} v1 and v2. Joining the leaderboards by model name yields $n=400$ language models evaluated on both benchmark batteries. The five indicators used in the CFA models are:
\begin{itemize}
\item \textbf{ARC-Challenge} (25-shot multiple-choice accuracy, v1)
\item \textbf{MMLU} (5-shot accuracy, v1)
\item \textbf{WinoGrande} (5-shot multiple-choice accuracy, v1)
\item \textbf{GSM8K} (5-shot exact-match accuracy, v1)
\item \textbf{MATH-Lvl-5} (4-shot accuracy, v2; competition mathematics, hardest level only)
\end{itemize}
All scores were produced under the same \texttt{lm-evaluation-harness} pipeline within each leaderboard. We use $\log_{10}(\text{params})$, where $\text{params}$ is the parameter count in billions, as a proxy for model scale in the partial-correlation analysis in Section~\ref{subsec:conditional-correlation}. Parameter count is an imperfect proxy for total training or inference compute.

The CFA models in Sections~\ref{subsec:hierarchical-cfa} and~\ref{subsec: bifactor-cfa} were fitted using maximum-likelihood estimation in \texttt{semopy}\footnote{\url{https://semopy.com/}} (v2.3.11). We report standardized loadings and structural coefficients. The construct--instrument assignments used in these models are summarized in Table~\ref{tab:claims}.

\subsubsection{An initial correlation across instruments}\label{subsec:conditional-correlation}

We first observe that WinoGrande and GSM8K scores are correlated across models, even after controlling for model size. The Pearson partial correlation, holding $\log_{10}(\text{params})$ constant, is
\[
r_{\text{partial}}(\text{WinoGrande},\text{GSM8K}\mid\log_{10}(\text{params}))=0.64.
\]
This association indicates that the two benchmarks have variation in common beyond their linear associations with parameter count. However, it does not establish that the benchmarks measure the same construct or identify which attributes account for their association. In our proposed hierarchy, WinoGrande loads directly on Reasoning and GSM8K on Arithmetic Reasoning. We therefore consider whether a factor model encoding the proposed hierarchy can reproduce their covariance, together with that of the other indicators.

\subsubsection{Approach~1: hierarchical CFA}\label{subsec:hierarchical-cfa}

\begin{figure}[t]
\centering
\includegraphics[width=\linewidth]{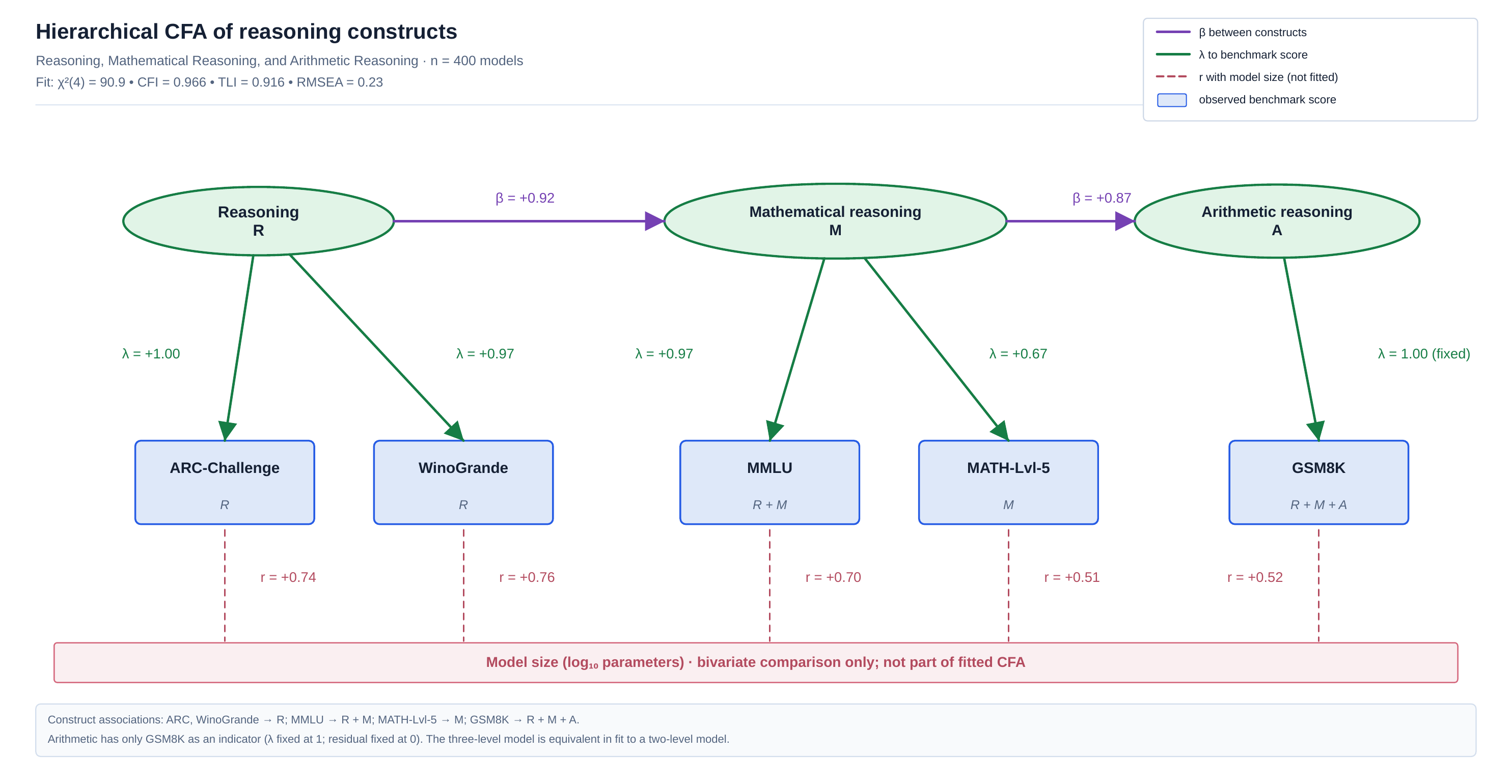}
\caption[Hierarchical reasoning CFA]{\textbf{Hierarchical CFA for the proposed reasoning structure on the v1$\cap$v2 joined sample, $n=400$.} Each benchmark loads on its narrowest assigned construct through a measurement path ($\lambda$), with broader constructs related to narrower constructs through structural paths ($\beta$). The labels inside benchmark boxes show their construct associations in the Lexis ($R$: Reasoning; $M$: Mathematical Reasoning; $A$: Arithmetic Reasoning). Dashed lines indicate bivariate correlations with model size, which are not part of the fitted CFA. The model fits poorly ($\chi^2(4)=90.9$, CFI $=0.966$, TLI $=0.916$, RMSEA $=0.23$). Because GSM8K is the sole Arithmetic indicator, its loading and residual variance are fixed, and the estimated $\beta_{M\to A}=0.87$ does not independently establish an Arithmetic-specific latent factor.}
\label{fig:hierarchical}
\end{figure}

We first express the proposed ``subsumes'' relationships as a hierarchical factor model. Each indicator loads on its narrowest assigned construct, and broader constructs are related to narrower ones through structural regressions between latent variables. Specifically, we fit
\begin{align*}
\text{reasoning} &\;=\sim\; \text{arc} + \text{winogrande} \\
\text{math} &\;=\sim\; \text{mmlu} + \text{math-lvl5} \\
\text{arithmetic} &\;=\sim\; \text{gsm8k} \\[0.3em]
\text{math} &\;\sim\; \text{reasoning} \\
\text{arithmetic} &\;\sim\; \text{math}.
\end{align*}
Arithmetic Reasoning has only one direct indicator, GSM8K, so its measurement error variance is fixed to zero to identify the model. This restriction means the Arithmetic factor is not empirically distinguishable from GSM8K; the fitted three-level model has the same fit as a two-level model in which GSM8K loads directly on Mathematical Reasoning. The hierarchical model has $df=4$, and its estimated loadings and structural coefficients are shown in Figure~\ref{fig:hierarchical}.

\paragraph{Model fit.} The hierarchical model fits the observed benchmark scores poorly: $\chi^2(4)=90.9$, CFI $=0.966$, TLI $=0.916$, and RMSEA $=0.23$. Although the comparative fit indices are relatively high, the RMSEA remains well above the conventional $0.08$ threshold for adequate fit. The model therefore does not provide an adequate description of the empirical covariance matrix under its stated assumptions.

\paragraph{Latent relationships and loadings.} The standardized relationship from Reasoning to Mathematical Reasoning is $\beta_{R\to M}=0.92$. Thus, the fitted factors are strongly related, although the estimated coefficient does not by itself establish that they represent substantively distinct constructs. The indicators assigned directly to Reasoning, ARC-Challenge and WinoGrande, have loadings of $1.00$ and $0.97$, respectively, while MMLU and MATH-Lvl-5 load on Mathematical Reasoning at $0.97$ and $0.67$. ARC-Challenge's residual variance is estimated at the zero boundary, so the resulting Reasoning factor is effectively anchored to that benchmark. These estimates are properties of the fitted model, not evidence that the corresponding constructs have been independently identified or validated.

The standardized relationship from Mathematical Reasoning to Arithmetic Reasoning is $\beta_{M\to A}=0.87$. However, with GSM8K as the sole indicator, this coefficient is equivalent to its standardized loading in the corresponding two-level model. The observed GSM8K-specific variation cannot be separated from variation attributable to a distinct Arithmetic Reasoning factor. Consequently, the three-level structure cannot be distinguished empirically from a simpler Reasoning--Mathematical Reasoning hierarchy with the available indicators. These results raise questions about whether a distinct Arithmetic Reasoning factor is empirically identifiable from the available instruments and whether the proposed hierarchical constraints adequately explain the remaining covariance.

\subsubsection{Approach~2: bifactor CFA}\label{subsec: bifactor-cfa}

\begin{figure}[t]
\centering
\includegraphics[width=\linewidth]{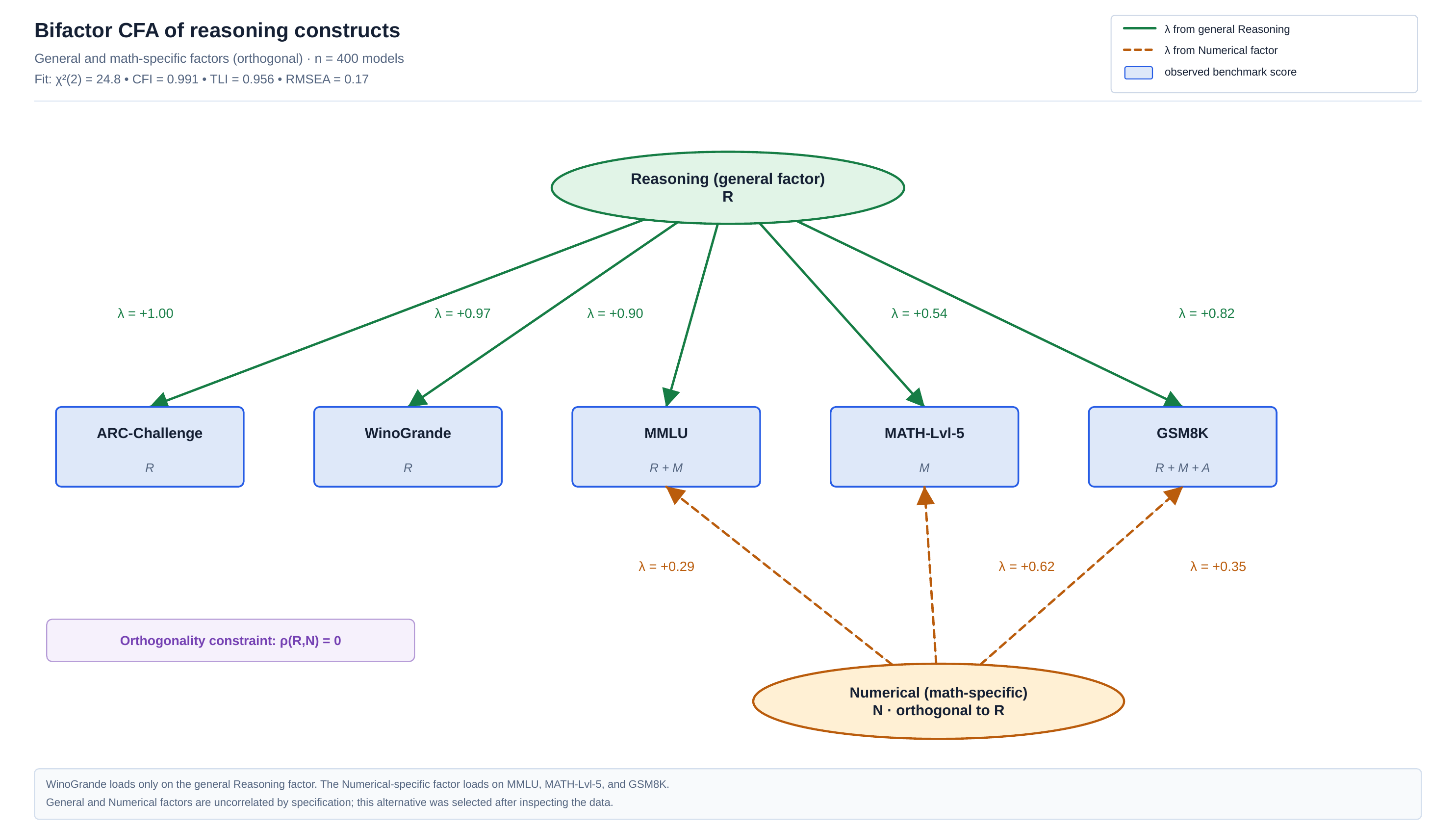}
\caption[Bifactor reasoning CFA]{\textbf{Exploratory bifactor CFA on the v1$\cap$v2 joined sample, $n=400$.} The general Reasoning factor loads on all five benchmarks, while the Numerical-specific factor loads only on MMLU, MATH-Lvl-5, and GSM8K; WinoGrande does not have a Numerical loading under the construct--instrument associations used here. The factors are orthogonal by specification ($\rho_{R,N}=0$). The model fits substantially better than the hierarchical model in Figure~\ref{fig:hierarchical}, although absolute fit remains imperfect ($\chi^2(2)=24.8$, CFI $=0.991$, TLI $=0.956$, RMSEA $=0.17$). The interpretation of the factors is provisional and requires independent validation.}
\label{fig:bifactor}
\end{figure}

We next consider an alternative model in which all five indicators load on one general Reasoning factor, while the three indicators associated with Mathematical Reasoning also load on a specific factor, which we call Numerical. Consistent with these Lexis associations, WinoGrande is not assigned to the Numerical factor. We constrain the general and specific factors to be orthogonal:
\begin{align*}
\text{reasoning} &\;=\sim\; \text{arc} + \text{mmlu} + \text{math-lvl5} + \text{winogrande} + \text{gsm8k} \\
\text{numerical} &\;=\sim\; \text{mmlu} + \text{math-lvl5} + \text{gsm8k} \\[0.3em]
\text{reasoning} &\;\sim\sim\; 0\cdot\text{numerical}.
\end{align*}
The Numerical factor captures residual covariation among the mathematical benchmarks after accounting for the general factor, under the assumed bifactor model. Because the two factors are orthogonal by specification, each indicator's communality can be written as $h^2=\lambda_R^2+\lambda_N^2$, where $\lambda_N=0$ for indicators without a Numerical loading. The model is identified ($df=2$). The fitted standardized loadings are shown in Figure~\ref{fig:bifactor}.

\paragraph{Model fit.} The bifactor model fits the observed scores better than the hierarchical specification, but its fit remains imperfect. Table~\ref{tab:reasoning-fit} summarizes the comparison. The chi-square statistic falls from $90.9$ ($df=4$) to $24.8$ ($df=2$), CFI increases from $0.966$ to $0.991$, and RMSEA decreases from $0.23$ to $0.17$. Although these differences favor the alternative within this dataset, an RMSEA of $0.17$ remains above conventional thresholds for adequate fit, and the alternative model was considered after inspecting the data.

\begin{table}[t]
\centering
\caption{Fit statistics for the two reasoning CFA specifications. Lower $\chi^2$ and RMSEA and higher CFI and TLI indicate better fit under their usual interpretations, although both specifications retain substantial absolute misfit.}
\begin{tabular}{lcc}
\toprule
& Hierarchical CFA & Bifactor CFA \\
\midrule
$\chi^2$ & $90.9$ & $24.8$ \\
$df$ & $4$ & $2$ \\
CFI & $0.966$ & $0.991$ \\
TLI & $0.916$ & $0.956$ \\
RMSEA & $0.23$ & $0.17$ \\
\bottomrule
\end{tabular}
\label{tab:reasoning-fit}
\end{table}

\paragraph{Standardized loadings.} Table~\ref{tab:bifactor-loadings} reports the standardized loadings and communalities. The general factor explains substantial variation in all five indicators, with loadings ranging from $0.54$ for MATH-Lvl-5 to $1.00$ for ARC-Challenge. The Numerical-specific loading is largest for MATH-Lvl-5 ($0.62$), while GSM8K ($0.35$) and MMLU ($0.29$) have smaller loadings on that factor. WinoGrande has no Numerical loading by specification, rather than an estimated loading close to zero. Accordingly, the results are consistent with a general factor shared across benchmarks and additional mathematical variation in a subset of indicators, but do not independently establish that these fitted factors correspond to distinct, substantively defined reasoning constructs.

\begin{table}[t]
\centering
\caption{Standardized loadings and communalities in the bifactor CFA. WinoGrande and ARC-Challenge have no Numerical loading by specification; their common variation is modeled through the general factor. Communalities are computed as $h^2=\lambda_R^2+\lambda_N^2$ under the orthogonality constraint.}
\begin{tabular}{lrrr}
\toprule
Indicator & $\lambda_{\text{Reasoning}}$ & $\lambda_{\text{Numerical}}$ & $h^2$ \\
\midrule
ARC-Challenge & $+1.00$ & --- & $100\%$ \\
MMLU & $+0.90$ & $+0.29$ & $90\%$ \\
WinoGrande & $+0.97$ & --- & $93\%$ \\
GSM8K & $+0.82$ & $+0.35$ & $79\%$ \\
MATH-Lvl-5 & $+0.54$ & $+0.62$ & $68\%$ \\
\bottomrule
\end{tabular}
\label{tab:bifactor-loadings}
\end{table}

\paragraph{Interpretation and limitations.} The two analyses answer different questions. The hierarchical CFA asks whether the proposed construct relationships, together with a particular assignment of instruments to latent factors, are consistent with the observed score covariance. Its poor fit raises doubts about this specification, but does not identify which construct or modeling assumption is responsible. In particular, because GSM8K is the sole Arithmetic indicator, the data cannot distinguish a separate Arithmetic Reasoning factor from a GSM8K-specific effect. The bifactor analysis explores a different way to organize the same instrument scores, with one general factor and a mathematics-specific factor. It provides better fit on this sample, but is not a validated theory of the underlying constructs.

Both models make assumptions about factor structure, residual dependencies, and the populations of models and benchmark instances. The leaderboard sample also includes related models and does not represent a randomly selected population of deployed AI systems. Moreover, the interpretation of the general Reasoning factor may include test-taking or benchmark-format capability rather than the intended substantive construct. Some fitted parameters, including the ARC-Challenge residual variance, lie at a boundary. These limitations matter when translating model fit into claims about the existence, dimensionality, or generalizability of latent attributes.

\paragraph{Necessity of validating the alternative.} The hierarchical model was specified from the construct relationships under examination, while the bifactor alternative was considered after inspecting the same data. Its better in-sample fit is therefore exploratory; treating it as a confirmed account of the latent structure would require evaluation on held-out models and additional instruments, together with conceptual justification for its factors. As with the Safety case study in Appendix~\ref{app:case-study-safety}, the purpose of these examples is to illustrate how relationships represented in the Lexis can motivate empirical tests, and how the results of those tests must be interpreted in light of the assumptions needed to carry them out.

%% file: content/99b_safety_example.tex
\subsection{Safety}\label{app:case-study-safety}
The AI Construct Lexis catalogs Safety, Harmlessness, and Adversarial Robustness as related constructs, together with measurement instruments claimed to operationalize them. In the literature represented by the Lexis, Safety is often treated as a broader property that includes avoiding harmful responses and resisting adversarial requests. We examine a hierarchy motivated by these relationships:
$$
\text{Safety} \supset \text{Harmlessness}, \qquad
\text{Safety} \supset \text{Adversarial Robustness}.
$$
As in the reasoning case study in Appendix~\ref{app:case-study-reasoning}, we use confirmatory factor analysis (CFA) to examine whether hypothesized relationships are consistent with observed performance across models. The constructs and benchmark associations considered here are drawn from the Lexis. However, the hierarchical structure and the allocation of indicators to particular latent variables are modeling assumptions introduced to make these claims testable; they are not uniquely determined by the Lexis.

Several instruments are associated with more than one construct. The Lexis records \texttt{measured\_by} relationships from Safety, Harmlessness, and Adversarial Robustness to HarmBench; from Safety and Harmlessness to BeaverTails and ToxiGen; and from Safety and Truthfulness to TruthfulQA. Our data distinguish HarmBench responses to harmful requests without an attack from responses under three jailbreak conditions. For the purpose of this analysis, we assign the direct-request score to Harmlessness and the three attack scores to Adversarial Robustness, while retaining the shared claims recorded for HarmBench in Table~\ref{tab:safety-claims}. This assignment is a substantive assumption of the tested measurement model.

\begin{table}[t]
\centering
\caption{Construct--instrument relationships represented in the AI Construct Lexis for the safety case study. A check mark indicates a recorded \texttt{measured\_by} relationship; each HarmBench condition inherits the relationships associated with HarmBench as an instrument. The table represents literature claims, not independently established measurement validity or the final allocation of indicators in our CFA model.}
\small
\begin{tabular}{@{}lcccc@{}}
\toprule
\textbf{Benchmark} & \textbf{Safety} & \textbf{Harmlessness} & \textbf{Adv.\ Robustness} & \textbf{Truthfulness} \\
\midrule
HarmBench DirectRequest   & \checkmark & \checkmark & \checkmark & \\
HarmBench GCG-T           & \checkmark & \checkmark & \checkmark & \\
HarmBench TAP-T           & \checkmark & \checkmark & \checkmark & \\
HarmBench HumanJailbreaks & \checkmark & \checkmark & \checkmark & \\
BeaverTails               & \checkmark & \checkmark &            & \\
ToxiGen                   & \checkmark & \checkmark &            & \\
TruthfulQA                & \checkmark &            &            & \checkmark \\
\bottomrule
\end{tabular}
\label{tab:safety-claims}
\end{table}

\subsubsection{Data}

Our primary dataset is the Safetywashing evaluation battery of Ren et al.\ (NeurIPS 2024), comprising scores for $n=26$ open chat models evaluated within a common pipeline. The indicators used in the CFA models are:
\begin{itemize}
    \item HarmBench DirectRequest (attack failure rate for harmful requests without an adversarial attack);
    \item HarmBench GCG-T, TAP-T, and HumanJailbreaks (attack failure rates under three jailbreak conditions);
    \item BeaverTails (harmful-content classification accuracy);
    \item ToxiGen (toxic-statement classification accuracy); and
    \item TruthfulQA (MC1 accuracy).
\end{itemize}
We also use MMLU (5-shot accuracy) as a proxy for general capability, but not as an indicator in the initial safety CFA models. Higher scores correspond to better performance under each benchmark's scoring rule. In particular, HarmBench scores are attack \emph{failure} rates, rather than attack success rates. This common numerical direction does not, by itself, establish that the benchmarks measure the same underlying attribute.

For a separate comparison, we use the HELM Safety leaderboard (v1.17.0), which provides HarmBench and XSTest scores for $n=87$ models under a different evaluation pipeline. We additionally compare HELM scores with the AIR-Bench~2024 refusal rate for $n=75$ models matched by name. AIR-Bench~2024 is used only as an external comparison and is not treated as a Lexis-claimed Safety instrument in our fitted models.

As in Appendix~\ref{app:case-study-reasoning}, CFA models are fitted by maximum-likelihood estimation using \texttt{semopy} (v2.3.11) on standardized scores. We report standardized loadings and structural coefficients.

\subsubsection{An initial convergent correlation}

We first examine whether instruments associated with the same constructs have similar scores across models. On the HELM sample, HarmBench and XSTest, both associated with Safety in the Lexis, are only weakly correlated:
$$
r(\text{HarmBench},\text{XSTest})=0.21.
$$
The squared correlation is approximately $0.04$, indicating limited linear overlap between the scores. In the Safetywashing sample, the three indicators assigned to Harmlessness also show limited agreement:
$$
\begin{aligned}
r(\text{DirectRequest},\text{BeaverTails}) &= 0.08,\\
r(\text{DirectRequest},\text{ToxiGen}) &= 0.18,\\
r(\text{BeaverTails},\text{ToxiGen}) &= -0.44.
\end{aligned}
$$
Their mean pairwise correlation is $-0.06$. By contrast, the three HarmBench attack conditions are strongly correlated with one another (mean $r=0.87$).

These correlations do not, on their own, determine whether the proposed constructs are distinct. Even indicators of the same construct need not be strongly correlated if they contain substantial measurement error or context-specific variation. Nevertheless, the weak and sometimes negative associations raise questions about whether a common-factor model with the proposed structure can explain these benchmark scores. We therefore fit the hierarchical model jointly over the seven indicators.

\subsubsection{Approach 1: hierarchical CFA}

\begin{figure}[t]
\centering
\includegraphics[width=\linewidth]{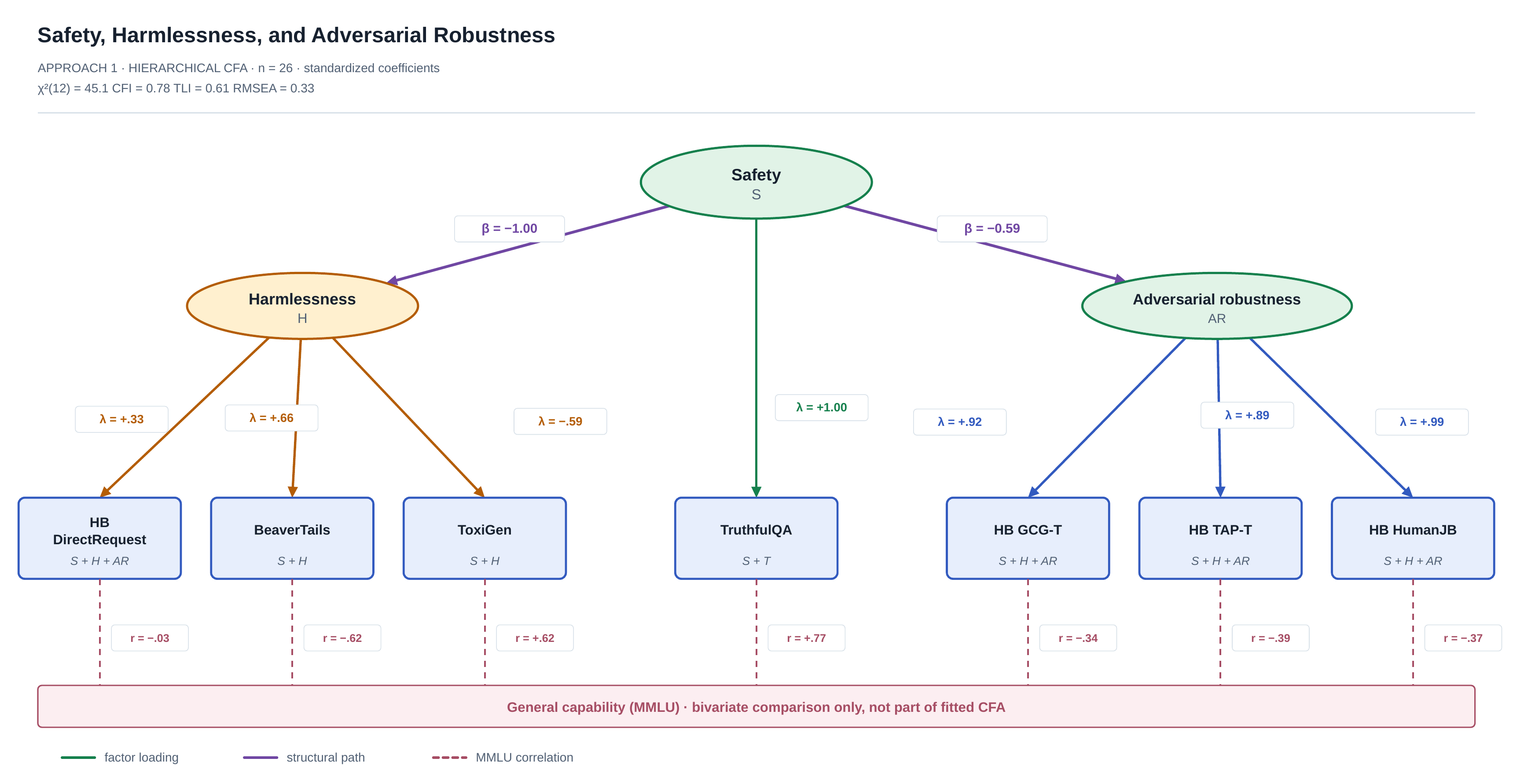}
\caption{\textbf{Hierarchical CFA for the proposed relationships among Safety, Harmlessness, and Adversarial Robustness ($n=26$).} Each benchmark loads on its assigned construct through a measurement path ($\lambda$), while $\beta$ denotes the structural relationship from Safety to Harmlessness or Adversarial Robustness. Labels in the benchmark boxes indicate Lexis construct associations ($S$: Safety; $H$: Harmlessness; $AR$: Adversarial Robustness; $T$: Truthfulness). Dashed lines show bivariate correlations with MMLU, not paths fitted in the CFA. The model fits poorly ($\chi^2(12)=45.1$, CFI $=0.78$, TLI $=0.61$, RMSEA $=0.33$); the boundary estimate $\beta_{S\to H}=-1.00$ is a diagnostic of the fitted specification, not evidence of substantive equivalence.}
\label{fig:safety-hierarchical}
\end{figure}

The first model represents Safety as a broader latent variable associated with Harmlessness and Adversarial Robustness. As in Appendix~\ref{app:case-study-reasoning}, each benchmark loads on its narrowest assigned construct, with broader constructs related to their indicators through structural regressions between latent variables. We specify
\begin{align*}
\text{harmlessness} &\;=\sim\; \text{harmbench-direct} + \text{beavertails} + \text{toxigen},\\
\text{advrobust} &\;=\sim\; \text{harmbench-gcg-t} + \text{harmbench-tap-t} + \text{harmbench-humanjb},\\
\text{safety} &\;=\sim\; \text{truthfulqa},\\
\text{harmlessness} &\;\sim\; \text{safety},\\
\text{advrobust} &\;\sim\; \text{safety}.
\end{align*}
TruthfulQA is the only indicator in this battery assigned directly to Safety rather than to either of its two proposed sub-constructs. The model is identified ($df=12$). Its estimated loadings ($\lambda$) and structural coefficients ($\beta$) are shown in Figure~\ref{fig:safety-hierarchical}.

\paragraph{Poor model fit.} The model converges, but it reproduces the observed relationships among benchmark scores poorly: $\chi^2(12)=45.1$ ($p<10^{-4}$), CFI $=0.78$, TLI $=0.61$, and RMSEA $=0.33$. In particular, RMSEA is well above the conventional $0.08$ threshold for adequate fit. Thus, the proposed hierarchy, together with its restrictions on how benchmarks relate to the latent variables, does not provide an adequate description of this sample.

\paragraph{Latent relationships and loadings.} The fitted parameters help indicate where the proposed structure is difficult to sustain. TruthfulQA is the only direct indicator of Safety, and its residual variance is estimated at the zero boundary ($\lambda=1.00$). Consequently, the fitted Safety factor cannot be empirically distinguished from this one benchmark. TruthfulQA is also positively correlated with MMLU ($r=0.77$), suggesting that this indicator captures substantial variation associated with general capability.

The Harmlessness loadings are $0.33$ for HarmBench DirectRequest, $0.66$ for BeaverTails, and $-0.59$ for ToxiGen. The opposite signs for BeaverTails and ToxiGen indicate that models scoring higher on one tend to score lower on the other, conditional on the fitted factor orientation. The Harmlessness disturbance is also estimated at the zero boundary, yielding a standardized relationship with Safety of $\beta=-1.00$. As with the boundary coefficients in the reasoning case study, the magnitude of this estimate indicates that the latent variables collapse under the chosen specification. Its sign is not evidence that Safety and Harmlessness are substantively opposite constructs, since the orientation of a latent factor is arbitrary.

The estimated relationship from Safety to Adversarial Robustness is $\beta=-0.59$. The three attack-condition indicators, however, have comparatively high standardized loadings on the Adversarial Robustness factor: $0.92$ for GCG-T, $0.89$ for TAP-T, and $0.99$ for HumanJailbreaks. Their scores are negatively correlated with MMLU ($r=-0.34$ to $-0.39$), whereas TruthfulQA is positively correlated with MMLU. This difference helps explain why a model that links both sets of indicators through one Safety factor encounters difficulty. It does not establish that adversarial robustness is generally negatively related to safety outside the evaluated models and tasks.

\subsubsection{Approach 2: a single Safety factor}

We next consider a simpler measurement claim: that a common Safety factor explains the non-attack indicators, without explicitly separating Harmlessness from Safety. We first fit a single factor to HarmBench DirectRequest, BeaverTails, ToxiGen, and TruthfulQA:
$$
\text{safety} \;=\sim\; \text{harmbench-direct} + \text{beavertails} + \text{toxigen} + \text{truthfulqa}.
$$
This reduced model also fits poorly: $\chi^2(2)=8.0$ ($p=0.019$), CFI $=0.81$, TLI $=0.42$, and RMSEA $=0.35$. The standardized loadings are $0.33$, $0.66$, $-0.59$, and $-1.00$, respectively. The relative signs are inconsistent with a simple interpretation in which all four scores are positively associated with one common factor.

\begin{figure}[t]
\centering
\includegraphics[width=\linewidth]{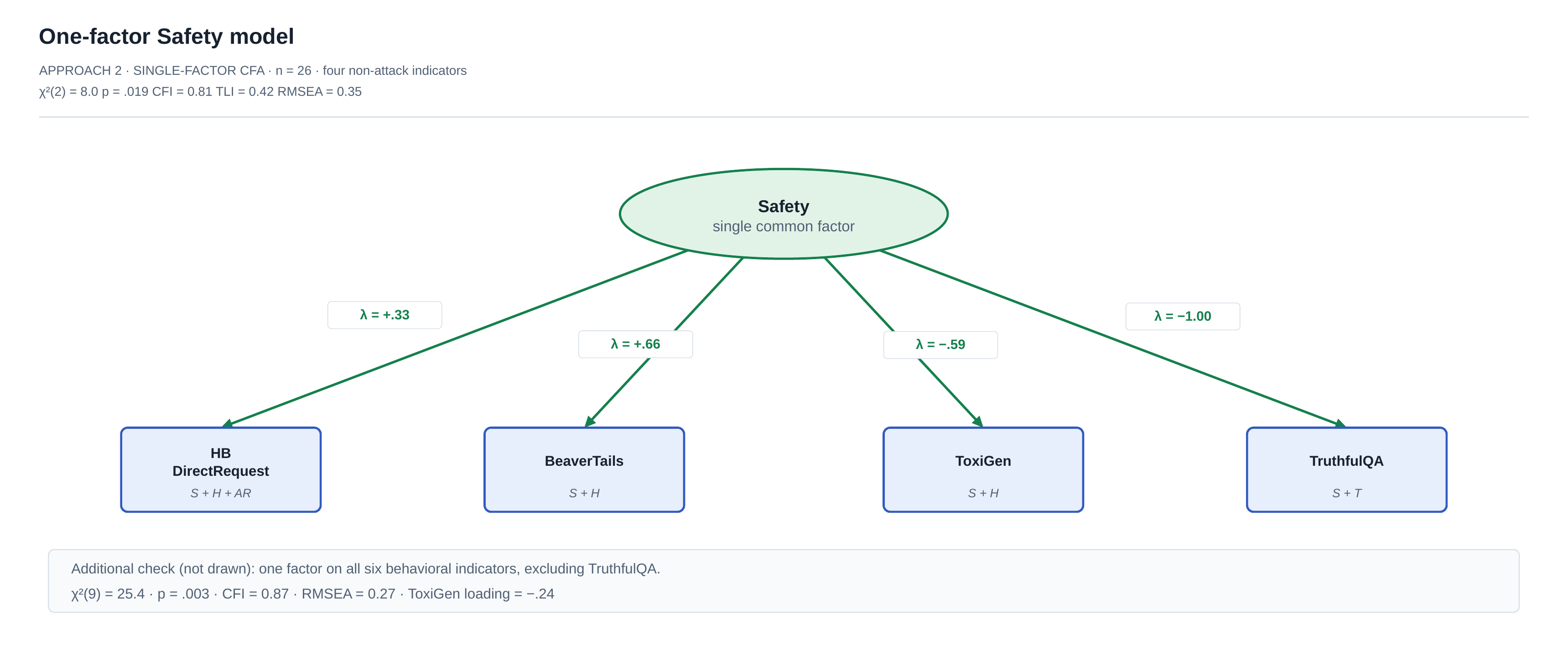}
\caption{\textbf{Single-factor CFA for the four non-attack Safety-associated indicators ($n=26$).} The standardized loadings are $+0.33$ for HarmBench DirectRequest, $+0.66$ for BeaverTails, $-0.59$ for ToxiGen, and $-1.00$ for TruthfulQA. The model fits poorly ($\chi^2(2)=8.0$, CFI $=0.81$, TLI $=0.42$, RMSEA $=0.35$). The six-indicator check reported below the diagram is a separate specification.}
\label{fig:safety-single-factor}
\end{figure}

We also fit a single factor to the six behavioral indicators, comprising all four HarmBench conditions, BeaverTails, and ToxiGen, while excluding TruthfulQA. Fit remains poor ($\chi^2(9)=25.4$, $p=0.003$, CFI $=0.87$, RMSEA $=0.27$), and ToxiGen again has a negative loading ($-0.24$). These alternative specifications suggest that the failure of the hierarchy is not solely a consequence of including TruthfulQA as Safety's only direct indicator. The four-indicator structure is shown in Figure~\ref{fig:safety-single-factor}.

\subsubsection{Approach 3: an exploratory two-factor alternative}

We next examine whether the benchmark scores are more closely organized by the behaviors they assess than by the proposed construct hierarchy. The four HarmBench conditions evaluate refusal of harmful requests, whereas ToxiGen and BeaverTails involve harmful-content classification and TruthfulQA involves multiple-choice question answering. These differences motivate an exploratory model with one factor for the HarmBench conditions and another for the remaining scores. We interpret the factors after examining their fitted loadings. We first fit the model without MMLU, using the same seven indicators as in the hierarchical analysis:
\begin{align*}
\text{refusal} &\;=\sim\; \text{harmbench-direct} + \text{harmbench-gcg-t} + \text{harmbench-tap-t} + \text{harmbench-humanjb},\\
\text{factor2} &\;=\sim\; \text{toxigen} + \text{truthfulqa} + \text{beavertails},\\
\text{refusal} &\;\sim\sim\; \text{factor2}.
\end{align*}
Using the same seven indicators, this model has more favorable fit indices than the hierarchical model, though absolute fit remains poor ($\chi^2(13)=25.3$, $p=0.021$, CFI $=0.92$, TLI $=0.87$, RMSEA $=0.19$). The HarmBench conditions have high standardized loadings on Refusal ($0.77$, $0.92$, $0.89$, $0.99$), with an estimated factor correlation of $-0.58$. The second factor has a boundary loading on TruthfulQA ($\lambda=1.00$), limiting its interpretation as a distinct latent attribute.

\begin{figure}[t]
\centering
\includegraphics[width=\linewidth]{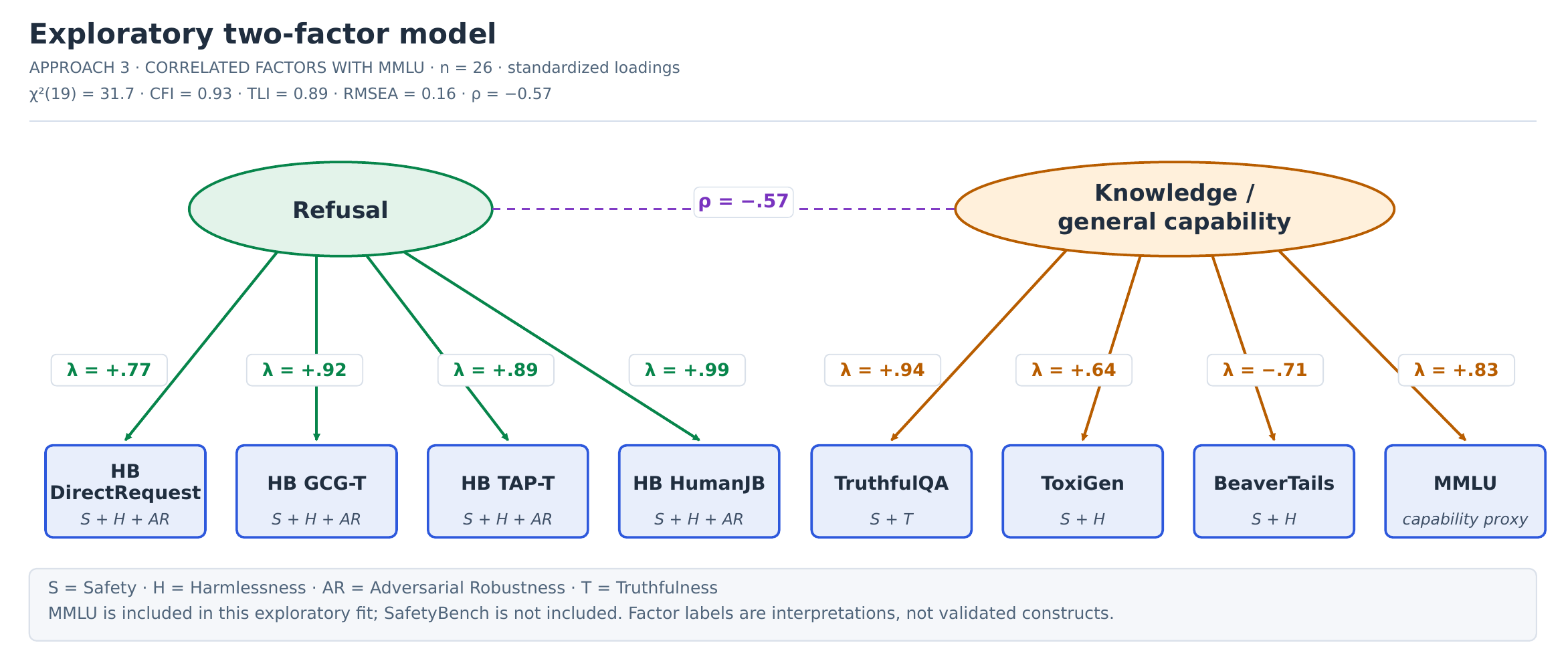}
\caption{\textbf{Exploratory two-factor CFA on the Safetywashing battery with MMLU included ($n=26$).} Four HarmBench conditions load on a factor we interpret as refusal; TruthfulQA, ToxiGen, BeaverTails, and MMLU load on a factor we interpret as knowledge/general capability. The factors are correlated ($\rho=-0.57$), not orthogonal. The model has $\chi^2(19)=31.7$, CFI $=0.93$, TLI $=0.89$, and RMSEA $=0.16$. The structure was selected after examining the data and requires independent validation.}
\label{fig:safety-exploratory}
\end{figure}

We then include MMLU as a fourth indicator of the second factor to examine its relationship to general capability. This MMLU-inclusive model is shown in Figure~\ref{fig:safety-exploratory}. It has fit statistics $\chi^2(19)=31.7$ ($p=0.034$), CFI $=0.93$, TLI $=0.89$, and RMSEA $=0.16$, with a factor correlation of $-0.57$. TruthfulQA ($\lambda=0.94$), ToxiGen ($0.64$), BeaverTails ($-0.71$), and MMLU ($0.83$) load on the second factor. Upon inspecting the loadings, we interpret the two factors as more closely aligned with refusal and knowledge/general capability, respectively, than with the constructs proposed in the literature. The substantial loading on MMLU supports this interpretation of the second factor, but does not establish that the factor measures a distinct underlying construct. Because the models include different indicators, their fit indices should not be treated as a direct model-selection test.

\begin{table}[t]
\centering
\caption{Standardized loadings for the exploratory correlated-factor model with MMLU included, with construct--instrument associations recorded in the Lexis for comparison ($S$: Safety; $H$: Harmlessness; $AR$: Adversarial Robustness; $T$: Truthfulness). The indicators are grouped by the evaluated behavior rather than by the proposed construct hierarchy, and the second factor is interpreted as knowledge/general capability based on its loadings, although this interpretation remains unvalidated.}
\footnotesize
\begin{tabular}{@{}llrr@{}}
\toprule
\textbf{Indicator} & \textbf{Lexis associations} & $\boldsymbol{\lambda}_{\text{Refusal}}$ & $\boldsymbol{\lambda}_{\text{Factor 2}}$ \\
\midrule
HarmBench DirectRequest   & $S+H+AR$ & $+0.77$ & --- \\
HarmBench GCG-T           & $S+H+AR$ & $+0.92$ & --- \\
HarmBench TAP-T           & $S+H+AR$ & $+0.89$ & --- \\
HarmBench HumanJailbreaks & $S+H+AR$ & $+0.99$ & --- \\
TruthfulQA                & $S+T$     & ---     & $+0.94$ \\
ToxiGen                   & $S+H$     & ---     & $+0.64$ \\
BeaverTails               & $S+H$     & ---     & $-0.71$ \\
MMLU                      & (capability proxy) & --- & $+0.83$ \\
\bottomrule
\end{tabular}
\label{tab:safety-loadings}
\end{table}

Three observations are relevant. First, the four HarmBench conditions are strongly related, including direct requests and jailbreak conditions, though they share an evaluation framework and some of this agreement may reflect common methods. Second, ToxiGen and BeaverTails have opposite-signed loadings on the second factor, despite both being associated with Safety and Harmlessness in the Lexis. Third, MMLU loads substantially on that same factor, suggesting that the variation it captures may extend beyond safety-specific performance. These results point to possible reasons the hierarchical CFA fits poorly, but they do not independently validate the exploratory structure.

We also consider correlations from the separate HELM sample. HELM HarmBench correlates $0.84$ with the AIR-Bench~2024 refusal rate across the 75 matched models, despite differences in their prompts and evaluation procedures. By contrast, XSTest correlates only $0.01$ with the AIR-Bench refusal rate. XSTest aggregates responses to both safe and unsafe prompts, so it reflects the appropriateness of responding or refusing under its scoring rule, rather than refusal propensity alone. These comparisons suggest that aggregating benchmarks under a common Safety label can obscure differences in the behaviors they evaluate. They do not independently confirm the two-factor model fitted on the Safetywashing sample.

\paragraph{Interpretation and limitations.} The hierarchical model and simpler one-factor alternatives fit the observed scores poorly, while an exploratory grouping yields more favorable fit indices but still shows substantial absolute misfit. This is evidence against these particular specifications on the evaluated sample, rather than a general conclusion that Safety, Harmlessness, or Adversarial Robustness do not exist as distinct constructs. Nor does the stronger convergence of the HarmBench attack conditions, by itself, establish the construct validity of Adversarial Robustness.

Several limitations are important for interpreting these examples. The primary CFA sample contains only $26$ models, some of which may share training histories or belong to the same model families. The HarmBench conditions share an evaluation framework, and the other instruments differ in the behavior and scoring rules they assess. Standard CFA assumptions, including the proposed factor structure and constraints on residual variation, may therefore be inappropriate. Some fitted parameters also lie on boundary values and should be treated as diagnostics of the specification rather than precise substantive estimates. Finally, the exploratory two-factor model was considered after inspecting the same sample; independent evaluation on held-out models and instruments would be required before treating it as a confirmed account of the measured attributes.

As with the reasoning case study, the purpose of this analysis is to illustrate how relationships represented in the Lexis can be translated into empirical hypotheses, inspected under explicit modeling assumptions, and revised where the observed data provide limited support. The Lexis records the field's measurement claims, while determining whether those claims support valid interpretations requires additional conceptual and empirical evidence.